\pdfoutput=1
\documentclass[10pt,twocolumn,letterpaper]{article}

\usepackage[pagenumbers]{preprint}

\usepackage{microtype}

\usepackage{xspace}
\newcommand{\ours}{SomaWAM\xspace}

\usepackage{multirow}
\usepackage{makecell}
\usepackage{colortbl}
\definecolor{groupgray}{HTML}{E9EBED}
\definecolor{shade}{HTML}{E9EFF8}
\usepackage{pifont}
\usepackage{titletoc}
\usepackage{xcolor}
\usepackage{listings}

\definecolor{codeblueframe}{RGB}{45,85,145}
\definecolor{codepurple}{RGB}{85,25,115}
\definecolor{codeblue}{RGB}{0,55,145}
\definecolor{codeteal}{RGB}{0,75,85}
\definecolor{codegray}{RGB}{65,65,70}
\definecolor{codetext}{RGB}{10,10,10}

\lstdefinelanguage{RelationCode}{
    sensitive=true,
    morekeywords=[1]{def},
    morekeywords=[2]{touch},
    morekeywords=[3]{scene},
    morekeywords=[4]{lower_body,upper_body}
}

\lstdefinestyle{relationcode}{
    language=RelationCode,
    basicstyle=\ttfamily\fontsize{6.8}{8.2}\selectfont\color{codetext},
    keywordstyle=[1]\color{codepurple}\bfseries,
    keywordstyle=[2]\color{codeblue},
    keywordstyle=[3]\color{codepurple}\bfseries,
    keywordstyle=[4]\color{codeblue},
    emph={none,floor,box,bench,grasp,support,push,kneeling,squat},
    emphstyle=\color{codeteal},
    commentstyle=\color{codegray}\itshape,
    backgroundcolor=\color{white},
    frame=single,
    rulecolor=\color{codeblueframe},
    framerule=0.5pt,
    framesep=2pt,
    columns=fullflexible,
    keepspaces=true,
    showstringspaces=false,
    breaklines=false,
    numbers=none,
    tabsize=4,
    aboveskip=0pt,
    belowskip=0pt,
    xleftmargin=0pt,
    xrightmargin=0pt
}

\definecolor{accent}{HTML}{315D9C}
\usepackage[pagebackref,breaklinks,colorlinks,allcolors=accent]{hyperref}

\usepackage{listings}
\usepackage{xcolor}

\definecolor{funcblue}{RGB}{48,83,145}
\definecolor{varteal}{RGB}{35,125,125}
\definecolor{oporange}{RGB}{195,115,48}
\definecolor{valpurple}{RGB}{130,95,155}
\definecolor{nonegray}{RGB}{145,150,158}
\definecolor{codegray}{RGB}{75,82,92}
\definecolor{coderule}{RGB}{180,195,215}

\lstdefinestyle{relationcode}{
  basicstyle=\ttfamily\fontsize{6.5}{7.5}\selectfont\color{codegray},
  backgroundcolor=\color{white},
  frame=single,
  rulecolor=\color{coderule},
  framerule=0.6pt,
  framesep=3pt,
  xleftmargin=0pt,
  xrightmargin=0pt,
  linewidth=\linewidth,
  aboveskip=0pt,
  belowskip=0pt,
  columns=fullflexible,
  keepspaces=true,
  showstringspaces=false,
  breaklines=true,
  breakatwhitespace=false,
  lineskip=0pt,
  literate=
    {def}{{\textcolor{funcblue}{\bfseries def}}}{3}
    {lower_body}{{\textcolor{funcblue}{\bfseries lower\_body}}}{10}
    {upper_body}{{\textcolor{funcblue}{\bfseries upper\_body}}}{10}
    {touch}{{\textcolor{oporange}{touch}}}{5}
    {grasp}{{\textcolor{oporange}{grasp}}}{5}
    {push}{{\textcolor{oporange}{push}}}{4}
    {support}{{\textcolor{valpurple}{support}}}{7}
    {floor}{{\textcolor{valpurple}{floor}}}{5}
    {box}{{\textcolor{valpurple}{box}}}{3}
    {bench}{{\textcolor{valpurple}{bench}}}{5}
    {none}{{\textcolor{nonegray}{none}}}{4}
    {kneeling}{{\textcolor{valpurple}{kneeling}}}{8}
    {squat}{{\textcolor{valpurple}{squat}}}{5}
    {posture}{{\textcolor{varteal}{posture}}}{7}
    {pelvis}{{\textcolor{varteal}{pelvis}}}{6}
    {l_knee}{{\textcolor{varteal}{l\_knee}}}{6}
    {r_knee}{{\textcolor{varteal}{r\_knee}}}{6}
    {l_foot}{{\textcolor{varteal}{l\_foot}}}{6}
    {r_foot}{{\textcolor{varteal}{r\_foot}}}{6}
    {torso}{{\textcolor{varteal}{torso}}}{5}
    {head}{{\textcolor{varteal}{head}}}{4}
    {l_shoulder}{{\textcolor{varteal}{l\_shoulder}}}{10}
    {r_shoulder}{{\textcolor{varteal}{r\_shoulder}}}{10}
    {l_elbow}{{\textcolor{varteal}{l\_elbow}}}{8}
    {r_elbow}{{\textcolor{varteal}{r\_elbow}}}{8}
    {l_hand}{{\textcolor{varteal}{l\_hand}}}{6}
    {r_hand}{{\textcolor{varteal}{r\_hand}}}{6}
    {scene}{{\textcolor{funcblue}{\bfseries scene}}}{5}
}

\title{SomaWAM: Learning How the Body Meets the World}

\author{
Yinxi Wang$^{*}$\hspace{0.78em}Yiming Zhang$^{*}$\hspace{0.78em}Jiaming Liu$^{*}$\hspace{0.78em}Hao Chen$^{*}$\hspace{0.78em}Zeping Xi\hspace{0.78em}Zean Xi\hspace{0.78em}Yankai Shu \\
Peiyuan Zhi\hspace{0.78em}Zihan Yang\hspace{0.78em}Chenyang Gu\hspace{0.78em}Sixiang Chen\hspace{0.78em}Huajie Tan\hspace{0.78em}Shanghang Zhang\textsuperscript{\ding{41}} \\[4pt]
\textbf{Peking University} \\[2pt]
{\normalsize Project page: \url{https://wang-yinxi.github.io/SomaWAM/}}
}

\begin{document}
\twocolumn[{%
\renewcommand\twocolumn[1][]{#1}%
\maketitle
\begin{center}
  \centering
  \vspace{-2.5mm}
  \captionsetup{type=figure}
  \includegraphics[width=0.98\textwidth]{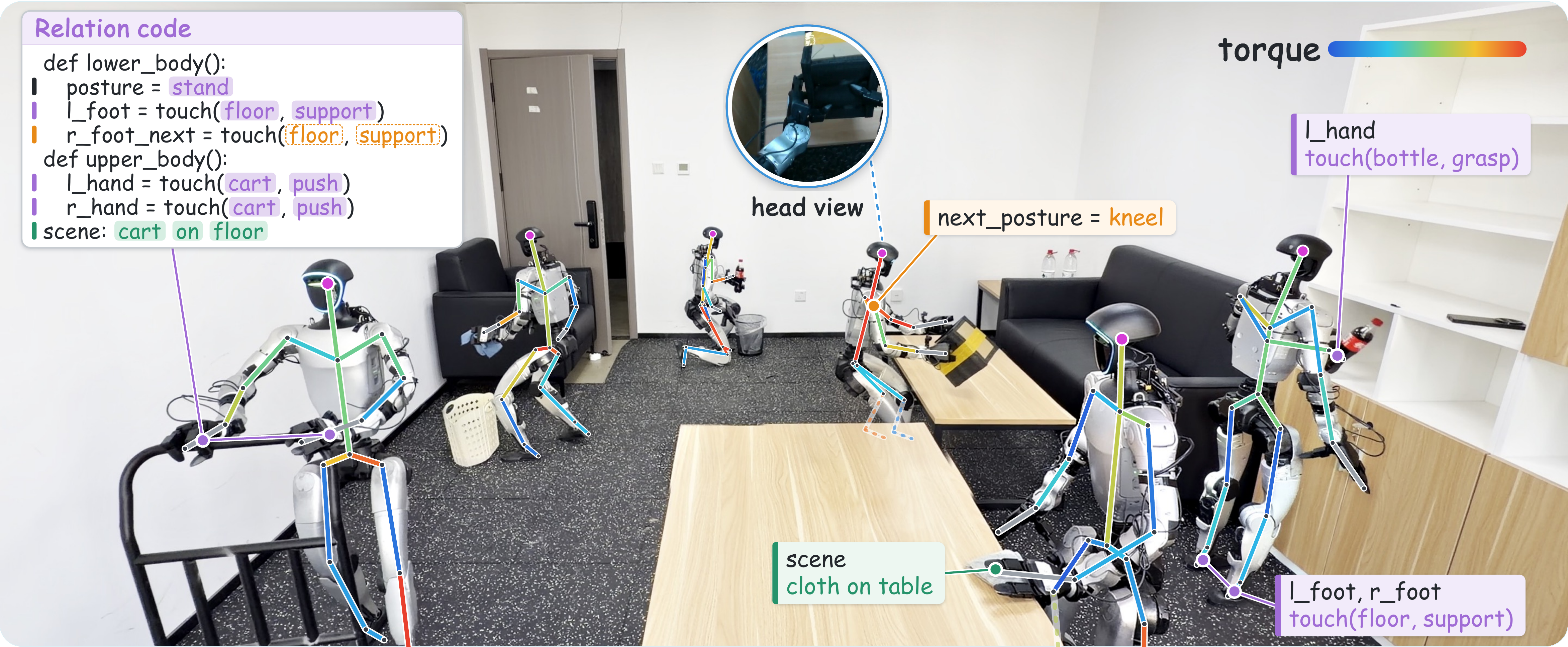}
  \vspace{-0.25cm}
  \captionof{figure}{\textbf{Overview.}
  \ours controls a Unitree G1 to perform six real-world tasks in a shared room: pushing a cart, tidying clothes, throwing trash, carrying a box, wiping a table, and retrieving a bottle from a cabinet. \ours jointly predicts future egocentric video and multi-view skeletal maps, where skeletal geometry captures whole-body pose and bone colors encode joint torques. Building on these body representations, notebook-style relation code explicitly organizes posture, body-part contacts (e.g., hand--object grasp and foot--floor support), and scene relations, providing structured physical interaction context for whole-body action generation.
  }
  \vspace{0.8mm}
  \label{fig:teaser}
\end{center}%
}]
\begingroup
\renewcommand{\thefootnote}{\ensuremath{*}}
\footnotetext{Equal contribution\qquad \textsuperscript{\ding{41}}Corresponding author}
\endgroup
\begin{abstract}
Humanoid loco-manipulation requires understanding whole-body motion and physical interactions with the environment.
Recent World Action Models (WAMs) have shown promise in this domain by jointly predicting future video and action, yet their egocentric representations only partially capture whole-body dynamics and leave body--environment relationships implicit. 
We introduce \textbf{\ours}, a body-grounded WAM that extends joint video–action prediction with awareness of the robot’s own actuation, enabling it to explicitly model its physical interactions with the environment to guide action generation.
Specifically, we first augment video prediction with multi-view 2D skeletal maps that capture whole-body motion and encode joint torques through color. These compact, video-compatible representations expose body dynamics and contact-related actuation cues that are otherwise obscured from the egocentric view. 
Building on these representations, a coding expert abstracts body-part dynamics into structured, interpretable relation code. This code specifies the interacting body parts and environmental entities, their interaction types, and how these interactions evolve over time.
We integrate these video, body representations, relation code, and actions within a unified Mixture-of-Transformers architecture to support coordinated whole-body loco-manipulation.
\ours achieves a 96.7\% average success rate on SIMPLE benchmark, surpassing the strongest learned baseline and GPT-6 Astra with access to demonstrations by 21.5 and 12.1 percentage points, respectively. 
Across six real-world tasks on a Unitree G1 humanoid robot, \ours outperforms the strongest baseline by 21.3 points in average progress score, demonstrating robust control. On the Carry Box task, it further demonstrates generalization across background and objects variations.

\end{abstract}

\vspace{-5mm}
\section{Introduction}
\label{sec:intro}

Humanoid loco-manipulation requires robots to coordinate locomotion, balance, and manipulation through continuous physical interaction with their surroundings.
Advances in whole-body control have enabled increasingly complex humanoid motions and teleoperation~\cite{he2024learning,he2024omnih2o,fu2024humanplus,ji2026exbody2,ben2025homie,ze2025twist,luo2026sonic}.
Vision-language-action (VLA) models bring pretrained perceptual and semantic knowledge to robot control~\cite{liu2025hybridvla,kim2024openvla,liu2026last0,black2025pi05}, and have also been applied to humanoid whole-body control~\cite{xue2025leverb,ding2025humanoidvla,jiang2026wholebodyvla,nvidia2026gr00tn17,wei2026psi0}.
More recently, World Action Models (WAMs) jointly predict future video and actions~\cite{wu2024unleashing,li2025unified,ye2026world,hu2025video}, providing a predictive account of how the scene evolves as the robot acts. This capability offers a promising basis for coordinating whole-body behavior in humanoid loco-manipulation.

However, joint video--action prediction still leaves two gaps in modeling the physical interactions of humanoid robots.
First, onboard visual observations, whether from egocentric or robot-mounted cameras, provide only partial views of the body and do not directly expose the actuation underlying its motion.
Proprioceptive states, controller commands, and motion latents can complement these observations~\cite{zheng2026motionwam,li2026omega0,li2026wholebodywam}, but they do not necessarily provide a unified, visually grounded prediction of whole-body kinematics alongside future scene dynamics.
Second, body--environment relationships remain implicit: predicting future video and whole-body motion does not explicitly specify which body parts interact with which environmental entities, how they interact, or how these relationships evolve over time.
For example, pushing a cart requires the hands to maintain contact with and exert force on the cart, while the feet alternate support on the floor as the robot walks.
Predicting body motion alone therefore does not capture the relational structure underlying whole-body physical interactions.

To address these gaps, we introduce \textbf{\ours}, a body-grounded WAM that builds on joint video--action prediction by explicitly modeling body dynamics and body--environment relationships.
Our key insight is to ground action generation in predictions of how the robot's body moves and is actuated, together with structured descriptions of how it interacts with its surroundings.
We represent future body states as multi-view 2D skeletal maps and predict them jointly with scene video: skeletal geometry encodes body pose, while bone colors encode joint torques.
These video-compatible maps expose body configurations that are difficult to infer from onboard views and make whole-body kinematics and contact-related actuation cues explicit prediction targets alongside scene dynamics.
To connect these body dynamics with their physical context, we introduce a coding expert that abstracts body-part dynamics and environmental context into structured, notebook-style relation code.
The code identifies interacting body parts and environmental entities, specifies their interaction types, and describes how those interactions evolve over time.
These structured descriptions provide explicit interaction context for action generation.
We integrate video, skeletal maps, relation code, and actions within a unified Mixture-of-Transformers (MoT) architecture.
Within this architecture, the world expert models future scene dynamics, body motion, and joint torques, while the coding expert represents interactions between body parts and environmental entities.
Through the attention mechanism, the action expert uses information from both experts to generate whole-body actions for control.

We evaluate \ours~on the SIMPLE benchmark~\cite{wei2026simple} and a humanoid Unitree G1 robot.
Across six simulation tasks and three domain-randomization levels, \ours~achieves a 96.7\% average success rate, outperforming the strongest learned baseline $\Psi_0$~\cite{wei2026psi0} by 21.5 percentage points and a GPT-6 Astra baseline provided with demonstrations by 12.1 percentage points.
Beyond simulation, experiments across six real-world tasks (Figure \ref{fig:teaser}) show that \ours outperforms the strongest baseline, Fast-WAM, by 21.3 percentage points in average progress score.
We further evaluate generalization on Carry Box under background and object variations, where SomaWAM (77.1\%) outperforms Fast-WAM (56.7\%) by 20.4 percentage points.
These results highlight the potential of explicitly modeling both body dynamics and body--environment relationships for robust humanoid control.
We make three main contributions:

\begin{itemize}
    \item We introduce \textbf{\ours}, a body-grounded WAM that augments video prediction with multi-view skeletal maps encoding body pose and joint torques, making whole-body motion and actuation explicit in world dynamics modeling.

    \item We propose a coding expert that expresses body--environment interactions and their temporal evolution as structured relation code, integrated with video, body representations, and actions into a unified MoT architecture.

    \item We demonstrate strong task performance on SIMPLE benchmark and robust whole-body loco-manipulation across six real-world tasks on Unitree G1 robot, including generalization to unseen background and objects.
\end{itemize}

\section{Related Work}
\label{sec:related}

\textbf{VLA and World Models for Robot Control.}
Vision-language-action (VLA) models adapt pretrained vision-language backbones to robot control, transferring visual and semantic knowledge to action prediction~\cite{zitkovich2023rt2,kim2024openvla,black2025pi0,black2025pi05,nvidia2025gr00t}.
Related policies introduce intermediate reasoning through text, subgoal images, latent tokens, or physical words to guide action generation~\cite{zawalski2024robotic,zhao2025cotvla,liu2026last0,chen2026lastr1,liu2026lasthd,liu2026physical,zhang2026last05,chen2026representnav}.
World modeling further supports control through video-based planning~\cite{du2023learning}, joint prediction of future video and actions~\cite{wu2024unleashing,cheang2024gr2,li2025unified,zhu2025unified}, and policies built on pretrained video generators~\cite{hu2025video,pai2026mimicvideo,liao2026genie,kim2026cosmos,ye2026world}.
However, egocentric video prediction captures only visible body motion, limiting its ability to model whole-body motion and joint actuation for humanoid control.

\textbf{Humanoid Loco-Manipulation.}
Learning-based whole-body controllers enable humanoids to track human motions and provide command interfaces for teleoperation and data collection~\cite{he2024learning,he2024omnih2o,fu2024humanplus,ji2026exbody2,ben2025homie,li2025amo,ze2025twist,ze2026twist2,chen2025gmt,liao2026beyondmimic}.
SONIC~\cite{luo2026sonic} provides the token-based control interface used in our real-world experiments.
Building on whole-body control, autonomous humanoid policies include hierarchical models that generate latent commands~\cite{xue2025leverb,ding2025humanoidvla,jiang2026wholebodyvla} and foundation models trained on robot and human-video datasets~\cite{gear2025gr00tn16,nvidia2026gr00tn17,wei2026psi0}.
Recent humanoid WAMs integrate world modeling into whole-body control: MotionWAM~\cite{zheng2026motionwam} leverages video-model features, $\omega$-0~\cite{li2026omega0} jointly predicts latents and future observations, WholeBodyWAM~\cite{li2026wholebodywam} adapts pretrained world-action priors through WBC-grounded coordination, and WholeBodyWAM~\cite{zhang2026wholebodywam} learns a whole-body motion prior from large-scale heterogeneous motion data.
While these methods model whole-body motion and coordination, SomaWAM additionally propose torque-aware skeletal prediction and structured relation code to model body actuation and body–environment interactions.
For these WAMs, we evaluate methods with publicly available code in experiments and provide a fine-grained analysis of methods without released code in Appendix~J.

\section{Method}
\label{sec:method}

\begin{figure*}[t]
  \centering
   \vspace{-0.3cm}
  \includegraphics[width=0.99\textwidth]{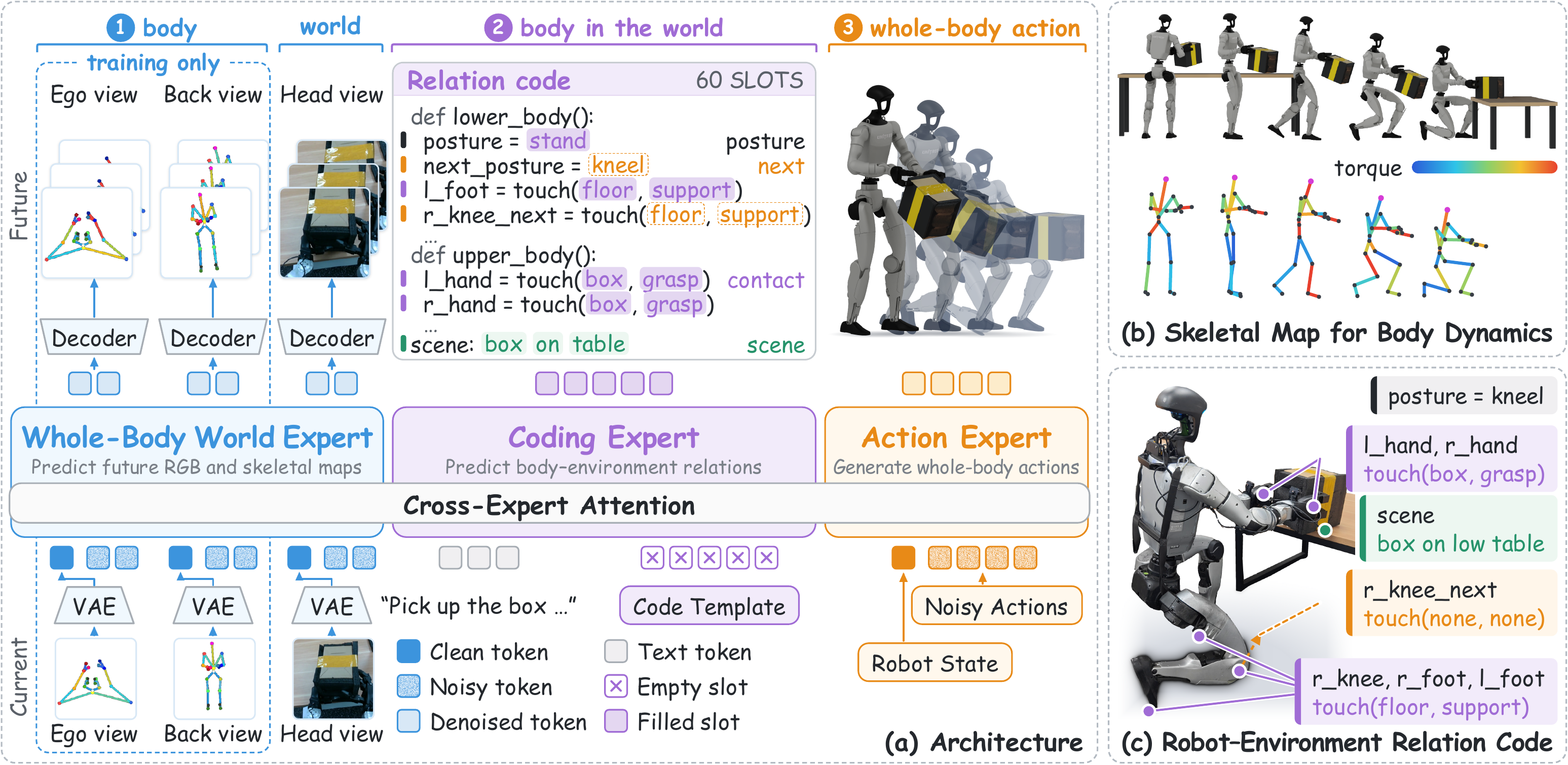}
  \vspace{-0.3cm}
  \caption{\textbf{\ours Framework.}
(a) The whole-body world expert predicts future RGB frames and multi-view skeletal maps, while the coding expert predicts structured relation code for body--environment interactions.
Through cross-expert attention, the action expert integrates features from both experts with the robot state to denoise action chunks.
(b) Skeletal geometry encodes whole-body kinematics, while bone colors encode joint-torque magnitudes, providing complementary motion and actuation cues.
(c) The Robot--Environment Relation Code specifies the interacting body parts and environmental entities, their interaction types, and their temporal evolution.
}
 \vspace{-0.4cm}
  \label{fig:method}
\end{figure*}

\subsection{Preliminaries}
\label{sec:method_prelim}

\noindent\textbf{Problem Formulation.}
We study language-conditioned humanoid loco-manipulation.
At decision step $t$, the policy uses the current image $I_t$, proprioceptive state $\mathbf{s}_t$, instruction $\ell$, and a sparse image history $\mathcal{H}_t$ comprising four uniformly sampled past head-camera RGB frames to predict an $H$-step action chunk $A_t=(a_t,\dots,a_{t+H-1})$.
Each $a_t$ is a whole-body command whose parameterization depends on the control interface, as described in Sections~\ref{sec:exp_sim}.

\noindent\textbf{World Action Models.}
A world action model (WAM) couples action generation with prediction of future observations $V_t=(I_{t+1},\dots,I_{t+H-1})$.
We train video latents and normalized continuous actions with flow matching~\cite{lipman2023flow}.
Using a common noise-level convention, a clean target $x$ is perturbed as $x^s=(1-s)x+s\epsilon$, where $s\in[0,1]$ and $\epsilon\sim\mathcal{N}(0,\mathbf{I})$.
The model predicts the velocity along this interpolation:
$  \mathcal{L}_{\text{FM}}(x)
  =\mathbb{E}_{s,\epsilon}\!\left[
  w(s)\left\|u_\theta(x^s,s;c)-(\epsilon-x)\right\|_2^2\right],
  \label{eq:fm}
$
where $c$ denotes the conditioning inputs and $w(s)$ allows branch-specific timestep weighting.

\subsection{Model Architecture}
\label{sec:method_arch}

\ours~comprises three transformer experts with separate parameters: a whole-body world expert for predicting future scene dynamics and body-state representations, a coding expert for interaction descriptions, and an action expert for control.
The world and coding experts share attention to exchange predictive and relational features, while the action expert integrates features from both through cross-expert attention, forming a Mixture-of-Transformers (MoT) architecture~\cite{liang2025mixture}, as shown in Figure \ref{fig:method} (a).

\noindent\textbf{Whole-Body World Expert.}
The world expert jointly models future scene dynamics and the robot's whole-body kinematics and joint-torque magnitudes, using Wan2.2-TI2V-5B~\cite{wan2025wan} as its backbone.
A shared video VAE encodes three visual streams: head-view RGB and two skeletal-map videos from complementary views, each encoding whole-body kinematics through skeletal geometry and joint-torque magnitudes through bone colors (detailed in Section \ref{sec:method_body}).
The transformer receives language embeddings, clean observation latents, and noisy future latents.
The world expert retains Wan's native self-attention and positional embeddings for processing visual tokens.
Its layer-wise hidden states provide features for the other two experts through the attention mechanisms described below.

\noindent\textbf{Coding Expert.}
The coding expert predicts the Robot--Environment Relation Code, a structured representation of body--environment interactions, using Qwen3-VL-4B~\cite{bai2025qwen3vl} as its backbone.
Its direct inputs are $I_t$, $\ell$, and a fixed code template with sixty masked value slots (detailed in Section~\ref{sec:method_code}).
The projected world features are concatenated with Qwen's token representations along the token dimension and processed jointly through self-attention, with Qwen's positional embeddings applied to the queries and keys.
This allows the coding expert to incorporate world-model visual features when predicting body--environment relations.
The language-model head predicts all slot values in parallel, specifying interacting entities, interaction types, and their temporal evolution.
For action conditioning, the template is filled with annotated slot values during training and predicted slot values during inference.
The completed code is then re-encoded together with the image and instruction to produce layer-wise features that provide explicit context to the action expert.

\noindent\textbf{Action Expert.}
The action expert generates whole-body control signals with a 0.58B diffusion transformer.
Its input sequence contains an MLP-encoded state token from $\mathbf{s}_t$ and $H$ noisy action tokens with timestep and position embeddings.
To incorporate predictive and relational information, the action expert independently projects the layer-wise hidden states of the world and coding experts into lower-dimensional keys and values, which its action queries jointly attend to through cross-expert attention:
\begin{equation}
  \mathbf{O}^{a}=\operatorname{softmax}\!\left(
  \frac{\mathbf{Q}^{a}[\mathbf{K}^{w};\mathbf{K}^{c}]^{\top}}{\sqrt{d_a}}
  \right)[\mathbf{V}^{w};\mathbf{V}^{c}],
  \label{eq:expert_attention}
\end{equation}
where $w$, $c$, and $a$ denote the world, coding, and action experts, respectively, $[\cdot;\cdot]$ concatenates tokens, and $d_a = 1024$ the action expert's dimension.
These cross-attention blocks alternate with self-attention within the action stream.
An output MLP predicts a flow velocity at each action position.
Further implementation details are provided in Appendix~A.1.

\subsection{Modeling Body Dynamics with Skeletal Maps}
\label{sec:method_body}
Onboard video provides only partial views of the robot's body and does not directly reveal joint actuation.
As shown in Figure \ref{fig:method} (b), we augment scene prediction with skeletal maps that jointly represent whole-body kinematics and torque-derived actuation cues: skeletal geometry encodes body pose, while bone colors encode joint-torque magnitudes.
Predicting these maps alongside RGB video provides the world expert with explicit targets for both body motion and torque-related cues, establishing a physical basis for modeling the robot's interactions with the environment.

\noindent\textbf{Skeletal Representation.}
We use forward kinematics to obtain 21 keypoints from the robot state and connect them with a fixed skeletal topology.
This sparse skeletal representation offers a compact, video-compatible encoding of whole-body geometry, avoiding the complexity of denser mesh or full-link representations while preserving body configurations.
To reduce the depth ambiguity of a single 2D projection, we project the 3D keypoints onto two virtual views: an ego view looking downward from the head and a back view from behind the pelvis.
Alternative body representations and view variants are compared in Section~\ref{sec:exp_ablation}.

\noindent\textbf{Torque Encoding.}
Joint-torque magnitudes complement skeletal geometry by providing actuation cues relevant to manipulation and support.
For each joint $j$ with torque $\tau_j$ and torque limit $L_j$, we compute the normalized torque magnitude as $c_j = \min\!\left(\frac{|\tau_j|}{\rho L_j}, 1\right)$, with $\rho = 0.35$.
We color each bone according to the largest $c_j$ normalized torque magnitude among its associated joints, using a blue-to-red scale.
Per-joint torque limits remain fixed across frames and tasks, ensuring a consistent normalization over time.

We construct the maps offline from recorded robot states, including those in the public pretraining data.
For simulated demonstrations, we replay the controller and record the applied actuator torques; for real-world demonstrations, we log estimated joint torques.
Bones without torque readings, including the real robot's end-effector and all pretraining data, are rendered gray.
Thus, skeletal geometry is consistently represented across datasets, while torque information is encoded only when joint-torque measurements are available. Further details on skeletal-map construction and torque encoding are provided in Appendix~B.

\noindent\textbf{Joint Prediction of Scene and Body Dynamics.}
The skeletal-map videos $V_t^{\mathrm{ego}},V_t^{\mathrm{back}}$ share timestamps with the future RGB video $V_t^{\mathrm{rgb}}$, aligning whole-body kinematics and joint-torque magnitudes with the corresponding scene observations.
A shared video VAE encodes all three streams into latent sequences.
Conditioned on the instruction and clean observation latents, the world expert predicts flow velocities for the noisy future latents using the objective $\mathcal{L}_{\text{FM}}$.
The denoised latents are decoded into future RGB frames and skeletal maps, whose geometry represents anticipated whole-body kinematics and whose bone colors encode anticipated joint-torque magnitudes.

To jointly model scene and body dynamics while preserving the spatial structure of each view, we organize the RGB video and two skeletal-map videos as separate entries along the batch dimension, all processed by the same world expert.
Compared with tiling the views into a single image, this keeps each view on its own spatial grid and avoids treating unrelated regions from different views as spatial neighbors.
Learned view embeddings, introduced through adaptive layer normalization (AdaLN), identify the RGB, ego skeletal, and back skeletal streams.
While most transformer blocks process each view independently, we enable periodic cross-view interaction by temporarily concatenating their token sequences for joint attention in every third block.
The tokens are then split back into their respective streams.
We provide a computational efficiency analysis of this schedule in Appendix~A.2.

\begin{figure}[t]
\centering
\vspace*{2.9pt}%
\begin{minipage}{\dimexpr\columnwidth-7.2pt\relax}%
\begin{lstlisting}[style=relationcode]
# current -> next
def lower_body():
    posture = kneeling -> squat
    pelvis = touch(none, none) -> touch(none, none)
    l_knee = touch(none, none) -> touch(none, none)
    r_knee = touch(floor, support) -> touch(floor, support)
    l_foot = touch(floor, support) -> touch(none, none)
    r_foot = touch(floor, support) -> touch(none, none)

def upper_body():
    torso = touch(none, none) -> touch(none, none)
    head = touch(none, none) -> touch(none, none)
    l_shoulder = touch(none, none) -> touch(none, none)
    r_shoulder = touch(none, none) -> touch(none, none)
    l_elbow = touch(none, none) -> touch(none, none)
    r_elbow = touch(none, none) -> touch(none, none)
    l_hand = touch(box, grasp) -> touch(box, push)
    r_hand = touch(box, push) -> touch(box, grasp)

scene: box on bench; none none none
\end{lstlisting}
\end{minipage}%
\vspace{-0.2cm}
\caption{\textbf{An example of Robot--Environment Relation Code.}
Arrows denote transitions from current to anticipated states.}
\vspace{-0.5cm}
\label{fig:relation_code}
\end{figure}

\subsection{Robot--Environment Relation Code}
\label{sec:method_code}

Skeletal maps represent whole-body kinematics and torque-derived actuation cues, while coordinated loco-manipulation also requires understanding how individual body parts interact with their surroundings.
For example, carrying a box involves both hand--box grasping and foot--floor support, which serve different roles in completing the task.
As shown in Figure~\ref{fig:method} (c), we encode these relationships and their anticipated changes in the relation code, providing explicit interaction context for action generation.
The relation code is a structured, descriptive representation rather than an executable control program.

\noindent\textbf{Code Structure.}
As shown in Figure~\ref{fig:relation_code}, we use a fixed code template with 60 slots, organized into three components.
\emph{Posture} uses two slots for the current and next posture, such as \texttt{stand} or \texttt{kneeling}.
\emph{Body contacts} use 52 slots: for each of 13 body parts, we specify the contacted entity and interaction mode for both the current and next contact episodes.
We select these 13 body parts to cover the robot regions that may physically interact with the environment during loco-manipulation. 
Appendix~C details the mapping between the 13 body parts and the 21 skeletal keypoints, and summarizes the interaction modes and scene relations represented in our training annotations.
For example, \texttt{r\_hand = touch(box, grasp)} describes manipulation, while \texttt{r\_foot = touch(floor, support)} describes support using the same format.
Current fields capture the posture and contact configuration at the current decision step, while \texttt{\_next} fields encode their next anticipated states (e.g., kneeling to standing), which may occur beyond the next video frame.
\emph{Scene relations} use six slots for two object--relation--object triplets, such as \texttt{box on table}, describing the current arrangement of environmental entities.
Unlike posture and body-contact fields, scene relations encode only the current state and do not include next-state predictions.
Each slot contains a single token at a fixed position in the template.
This keeps each field's meaning consistent across observations and supports parallel prediction of all 60 slots, while keeping the relationships readable.

\noindent\textbf{Code Annotation.}
We generate code annotations offline from recorded demonstrations using GPT-6 Astra~\cite{openai2026gpt6astra}.
First, we use robot states to identify time intervals that may contain contacts, such as hand closure or knee support.
We provide these candidate intervals to the annotator together with the task instruction, sampled RGB frames, and corresponding skeletal maps.
The annotator identifies interacting body parts, entities, and interaction modes, including additional contacts visible in the images.
We then encode these annotations at each decision step as current posture, body contacts, and scene relations, together with the next anticipated posture and contact for each body part.
The procedure requires only recorded images and robot states, making it applicable to simulated, real-world, and our 796-hour humanoid pretraining corpus.
These annotations supervise the coding expert described in Section \ref{sec:method_arch}, teaching it to predict current and upcoming interactions that guide whole-body action generation.
The complete template and annotation details are provided in Appendix~C.

\begin{table*}[t]
  \centering
  \vspace{-0.2cm}
  \caption{\textbf{Comparison on SIMPLE.}
  Success rates (\%) across three domain-randomization levels (L0/L1/L2) and overall average.
  All policies are evaluated over 100 trials per level; Overall reports the mean $\pm$ std over five groups of 20 trials.}
  \vspace{-0.3cm}
  \label{tab:sim}

  \footnotesize
  \renewcommand{\arraystretch}{0.96}
  \setlength{\tabcolsep}{3pt}
  \setlength{\aboverulesep}{0.15ex}
  \setlength{\belowrulesep}{0.15ex}

  \begin{tabular*}{\textwidth}{@{\extracolsep{\fill}}lccccccc@{}}
    \toprule
    \textbf{Method}
    & \textbf{XMovePick} & \textbf{BendPick} & \textbf{Handover}
    & \textbf{Mobile P\&P} & \textbf{Grasp}
    & \textbf{XMoveBend Pick} & \textbf{Overall} \\
    \midrule

    \rowcolor{shade}
    \multicolumn{8}{c}{\textit{Imitation learning}} \\
    DP~\cite{chi2023diffusion}
      & 44/49/17 & 93/84/57 & 50/32/58 & 10/18/4 & 96/86/86 & 0/0/0 & 43.6$\pm$1.5 \\
    H-RDT~\cite{bi2026h}
      & 63/66/57 & 35/25/32 & 7/16/11 & 0/0/0 & 46/41/53 & 0/0/0 & 25.1$\pm$1.7 \\
    \midrule

    \rowcolor{shade}
    \multicolumn{8}{c}{\textit{Vision-language-action models}} \\
    $\pi_{0.5}$~\cite{black2025pi05}
      & 37/56/71 & 92/92/78 & 82/81/95 & 25/23/30 & 98/98/76 & 0/0/0 & 57.4$\pm$1.2 \\
    GR00T N1.7~\cite{nvidia2026gr00tn17}
      & 96/\textbf{100}/\textbf{100} & 91/76/79 & 40/56/66 & 43/37/24 & 91/84/67 & 89/77/86 & 72.3$\pm$2.1 \\
    InternVLA-M1~\cite{chen2025internvlam1}
      & 51/79/78 & 55/63/40 & 0/2/0 & 11/27/20 & 57/54/51 & 41/42/57 & 40.4$\pm$3.0 \\
    $\Psi_0$~\cite{wei2026psi0}
      & 89/89/92 & 80/75/73 & 61/64/75 & 36/57/41 & 89/97/82 & 83/82/89 & 75.2$\pm$1.9 \\
    \midrule

    \rowcolor{shade}
    \multicolumn{8}{c}{\textit{World action models}} \\
    DreamZero~\cite{ye2026world}
      & 91/91/78 & 99/93/82 & 77/66/93 & 28/35/19 & 98/96/58 & 54/40/46 & 69.1$\pm$1.8 \\
    Fast-WAM~\cite{yuan2026fastwam}
      & 74/87/98 & 76/62/67 & 95/89/97 & 14/11/12 & 88/95/68 & 44/39/33 & 63.8$\pm$1.8 \\
    $\omega$-0~\cite{li2026omega0}
      & 43/75/54 & 71/63/34 & 13/1/10 & 14/0/0 & 88/95/79 & 69/73/72 & 47.4$\pm$1.7 \\
    \midrule

    \rowcolor{shade}
    \multicolumn{8}{c}{\textit{Code as policies}} \\
    GPT-6 Astra (zero-shot)
      & 35/47/37 & 33/39/38 & 3/12/8 & 29/25/25 & 57/62/69 & 41/33/43 & 35.3$\pm$2.2 \\
    GPT-6 Astra (ICL on demos)
      & 84/84/64 & \textbf{100}/\textbf{100}/96 & \textbf{98}/76/94 & 76/79/52 & \textbf{100}/\textbf{100}/\textbf{100} & 74/66/79 & 84.6$\pm$1.0 \\
    \midrule

    \textbf{\ours (ours)}
      & \textbf{100}/\textbf{100}/\textbf{100}
      & \textbf{100}/95/\textbf{97}
      & 97/\textbf{100}/\textbf{99}
      & \textbf{96}/\textbf{94}/\textbf{77}
      & \textbf{100}/\textbf{100}/90
      & \textbf{99}/\textbf{97}/\textbf{100}
      & \textbf{96.7}$\pm$0.3 \\
    \bottomrule
    \vspace{-0.5cm}
  \end{tabular*}
\end{table*}

\subsection{Training and Inference}
\label{sec:method_train}

\noindent\textbf{Training Objectives.}
We train the three experts with complementary objectives.
The world loss $\mathcal{L}_{\text{world}}$ applies flow matching to the future RGB and skeletal-map latents, supervising scene dynamics, whole-body kinematics, and joint-torque magnitudes.
The code loss $\mathcal{L}_{\text{code}}$ is the mean cross-entropy over the 60 slot tokens, and the action loss $\mathcal{L}_{\text{act}}$ applies flow matching to the predicted action chunk.
The total objective is
$\mathcal{L}_{\text{total}} = \mathcal{L}_{\text{act}} + \lambda_{\text{world}}\mathcal{L}_{\text{world}} + \lambda_{\text{code}}\mathcal{L}_{\text{code}}$,
where $\lambda_{\text{world}}=0.2$ and $\lambda_{\text{code}}=0.5$ balance the supervision from dynamics prediction and relation code.
We first pretrain on public humanoid demonstrations and then fine-tune on demonstrations of the target tasks, optimizing the same objective $\mathcal{L}_{\text{total}}$ throughout both stages.
Details of the datasets used for pretraining are provided in Appendix~D.

\noindent\textbf{Training-time Forward Passes.}
During training, the world expert performs two separate forward passes for dynamics prediction and visual feature extraction.
The first pass jointly predicts future RGB frames and both skeletal-map streams, with gradients propagated through the world expert.
The second pass processes RGB observations solely to extract layer-wise visual features for the coding and action experts.
These features are detached from downstream gradients, preventing the code and action losses from updating the world expert.
This design uses skeletal-map prediction as explicit body-dynamics supervision while providing RGB-derived features for downstream code and action generation.

\noindent\textbf{Inference.}
At each decision step, the world expert performs an RGB-only forward pass conditioned on $I_t$, the sparse RGB history $\mathcal{H}_t$, and $\ell$, predicting future RGB frames and extracting layer-wise hidden states.
No skeletal maps are generated at inference, avoiding the additional computational overhead.
The action expert attends to the independently projected world and coding features and, conditioned on $\mathbf{s}_t$, transforms Gaussian noise into $A_t$ through four Euler steps.

\begin{figure*}[t]
  \centering
  \vspace{-0.2cm}
  \includegraphics[width=0.98\textwidth]{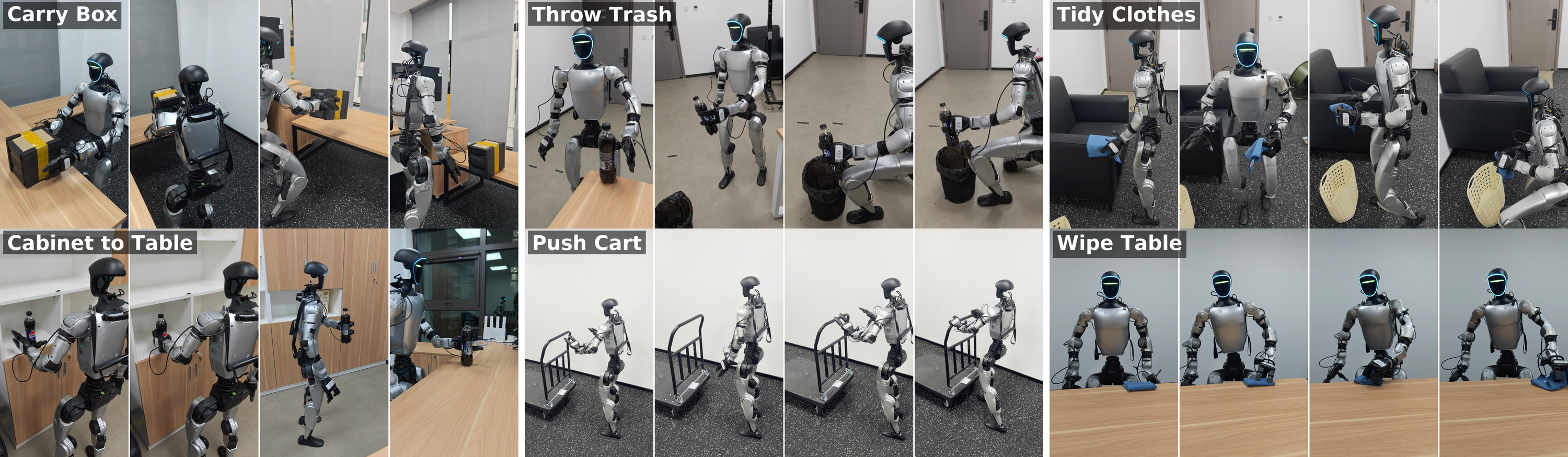}
  \vspace{-0.2cm}
  \caption{\textbf{Real-world visualization} (Left-to-right). Additional visualizations are provided in the supplementary video and Appendix~I.}
  \label{fig:real}
   \vspace{-0.35cm}
\end{figure*}

\section{Experiments}
\label{sec:exp}

\subsection{Simulation Experiments}
\label{sec:exp_sim}

\noindent\textbf{Settings.}
We evaluate \ours~on six Unitree G1 tasks from SIMPLE~\cite{wei2026simple}, covering grasping, handover, bending, and mobile manipulation.
All learned policies use head-camera RGB observations at a resolution of $224\times224$. GPT-6 Astra receives $640\times360$ RGB observations and a 32-dimensional robot state, with its ICL variant additionally accessing the training demonstrations and scene metadata.
Following the benchmark protocol, we fine-tune a separate policy for each task on 100 official demonstrations for 40 epochs.
Evaluation considers three domain-randomization levels: L0 varies distractors and backgrounds, L1 varies materials and lighting, and L2 varies initial object and robot poses.
Each policy is evaluated over 100 trials per task per level.
The action space consists of 32 upper-body targets and four locomotion commands (action chunk $H=16$).
Following the official SIMPLE setting, these are executed by AMO~\cite{li2025amo} on BendPick and Grasp and by the GR00T decoupled whole-body controller~\cite{gear2025gr00tn16} on the other four tasks.

We compare \ours~against imitation policies (DP \cite{chi2023diffusion} and H-RDT \cite{bi2026h}), VLAs ($\pi_{0.5}$ \cite{black2025pi05}, GR00T N1.7 \cite{nvidia2026gr00tn17}, InternVLA-M1 \cite{chen2025internvlam1}, and $\Psi_0$ \cite{wei2026psi0}), and WAMs (DreamZero \cite{ye2026world}, Fast-WAM \cite{yuan2026fastwam}, and $\omega$-0 \cite{li2026omega0}).
We use publicly reported results on SIMPLE for DP, H-RDT, $\pi_{0.5}$, InternVLA-M1, and $\Psi_0$, while training the remaining baselines on the same demonstrations as \ours~following their original settings.
We further compare with GPT-6 Astra as a code-as-policy agent~\cite{liang2023code}, evaluated in both zero-shot and in-context learning (ICL) settings.
The zero-shot agent directly generates control commands from current observations and robot states, while the ICL variant can additionally analyze the training demonstrations and scene metadata.
More training details are provided in Appendices~A.3, ~E.2, and ~E.3.

\noindent\textbf{Results.}
As shown in \cref{tab:sim}, \ours~achieves the highest overall success rate of 96.7\%, outperforming the strongest learned baseline, $\Psi_0$ (75.2\%), by 21.5 percentage points.
It maintains strong performance across all three randomization levels, achieving 98.7\%, 97.7\%, and 93.8\% on L0, L1, and L2, respectively.
\ours~achieves the largest task-level improvement on Mobile P\&P, reaching 89.0\% compared with 44.7\% for $\Psi_0$, highlighting its advantage in coordinated mobile manipulation.
GPT-6 Astra improves substantially from 35.3\% in zero-shot evaluation to 84.6\% with ICL.
Despite access to raw demonstrations, ICL achieves only 73.1\% on the three tasks involving locomotion, compared with 95.9\% for \ours.
These results demonstrate the advantage of explicitly modeling body motion and body--environment relations for robust whole-body manipulation.

\begin{table}[t]
  \centering
    \caption{\textbf{Real-world scores (\%) and Carry Box generalization.}
Scores are reported as mean $\pm$ std over three runs of 20 trials each.
}
  \vspace{-0.3cm}
  \label{tab:real}
  \footnotesize
  \renewcommand{\arraystretch}{0.98}
  \setlength{\tabcolsep}{1pt}
  \setlength{\aboverulesep}{0.15ex}
  \setlength{\belowrulesep}{0.15ex}
  \begin{tabular*}{\columnwidth}{@{\extracolsep{\fill}}lccccc@{}}
    \toprule
    \textbf{Task} & \textbf{Fast-WAM} & $\boldsymbol{\pi_{0.5}}$ & \textbf{GR00T N1.7} & $\boldsymbol{\Psi_0}$ & \textbf{Ours} \\
    \midrule
    \rowcolor{shade}
    \multicolumn{6}{c}{\textit{In-distribution}} \\
    Push Cart          & 43.3 & 25.3 & 56.0 & 33.3 & \textbf{65.3} \\
    Cabinet to Table   & 32.0 & 21.3 & 22.7 & 35.3 & \textbf{63.3} \\
    Throw Trash        & 79.3 & 82.0 & 80.0 & 79.3 & \textbf{90.0} \\
    Carry Box          & 81.3 & 62.7 & 84.0 & 57.3 & \textbf{94.7} \\
    Wipe Table         & 67.3 & 93.3 & 38.0 & 40.0 & \textbf{95.3} \\
    Tidy Clothes       & 26.7 & 35.3 & 40.0 & 18.7 & \textbf{49.3} \\
    \cmidrule(lr){1-6}
    Average \& std            & 55.0$\pm$3.4 & 53.3$\pm$1.7 & 53.5$\pm$2.6 & 44.0$\pm$2.7 & \textbf{76.3}$\pm$2.9 \\
    \midrule
    \rowcolor{shade}
    \multicolumn{6}{c}{\textit{Generalization on Carry Box}} \\
    Background              & 76.0 & 50.0 & 79.3 & 50.7 & \textbf{90.7} \\
    Object color       & 62.0 & 48.0 & 40.0 & 49.3 & \textbf{79.3} \\
    Object shape       & 32.0 & 20.7 & 21.3 & 35.3 & \textbf{61.3} \\
    \cmidrule(lr){1-6}
    Average \& std               & 56.7$\pm$2.0 & 39.6$\pm$2.4 & 46.9$\pm$2.2 & 45.1$\pm$3.4 & \textbf{77.1}$\pm$1.8 \\
    \bottomrule
  \end{tabular*}
  \\[1.2mm]
  \includegraphics[width=\columnwidth]{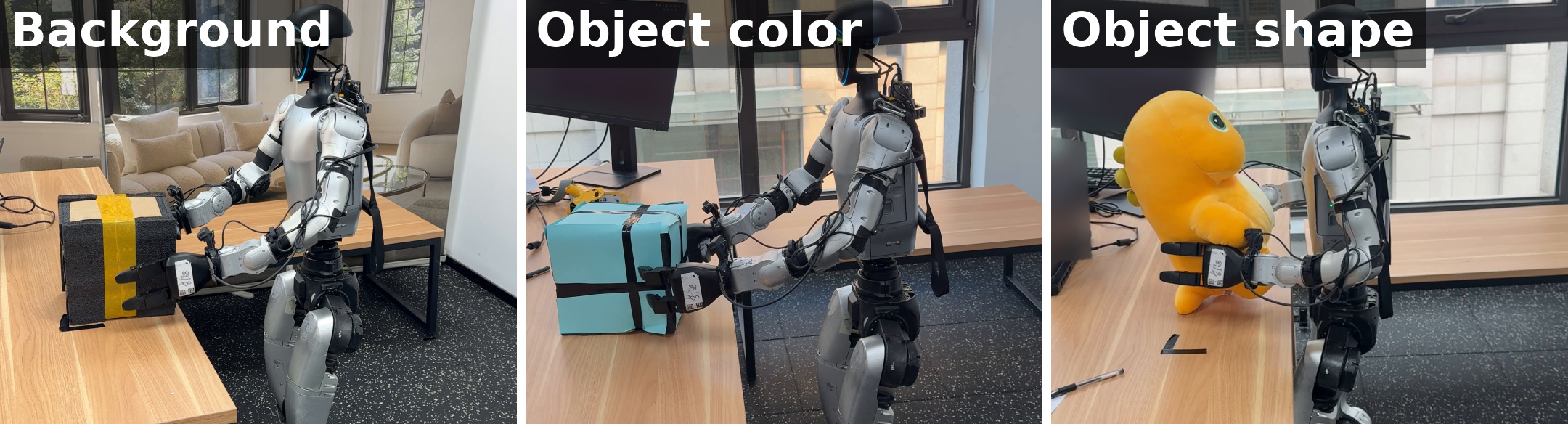}
  \vspace{-0.6cm}
\end{table}

\subsection{Real-World Experiments}
\label{sec:exp_real}

\noindent\textbf{Settings.}
We deploy \ours~on a Unitree G1 humanoid robot equipped with two Dex3-1 three-fingered hands and a head-mounted RGB camera at a resolution of $224\times224$, using SONIC v1.1~\cite{luo2026sonic} as the whole-body controller.
We collect 150 demonstrations per task through SONIC teleoperation for six household tasks (\cref{fig:real}): \ding{172} \emph{Push Cart}, which requires grasping and pushing a cart forward; \ding{173} \emph{Cabinet to Table}, which involves retrieving a bottle from a cabinet, turning, walking forward, and placing it on a table; \ding{174} \emph{Throw Trash}, which requires picking up trash from a table, turning, kneeling, and disposing of it; \ding{175} \emph{Carry Box}, which involves lifting a box from a table, turning, walking forward, and placing it on a lower surface; \ding{176} \emph{Wipe Table}, which requires picking up a cloth and wiping the table; and \ding{177} \emph{Tidy Clothes}, which involves picking up dirty clothes from a sofa, turning, walking forward, kneeling, and placing them into a laundry basket.
\ours~is fine-tuned for 40 epochs on each task.
We compare with $\pi_{0.5}$~\cite{black2025pi05}, GR00T N1.7~\cite{nvidia2026gr00tn17}, $\Psi_0$~\cite{wei2026psi0}, and Fast-WAM, all fine-tuned on the same task demonstrations with the same action space.

Each task is decomposed into $N$ equally weighted atomic subtasks, with each completed subtask contributing $100/N$ percentage points to the trial's progress score.
For each task or evaluation condition, we conduct three runs of 20 trials each, reporting the mean and standard deviation of the stage-based progress scores across runs.
For generalization, we evaluate the Carry Box policy under three variations: \ding{172} \emph{Background:} a living-room scene replaces the original background visible through the window, \ding{173} \emph{Object color:} a blue box changes the object's color, and \ding{174} \emph{Object shape:} a doll replaces the box to change its shape.
With four Euler steps, an eager implementation of \ours takes 286.2\,ms per action chunk on an RTX 4090.
Removing redundant work, caching reusable results, fusing kernels, and parallelizing independent computation reduce this to 113.7\,ms with identical outputs (Appendix~A.4), well within the 320\,ms in which the robot executes 16 actions at 50\,Hz.
Detailed subtask completion scores, demonstration collection, and evaluation are provided in Appendix~F.

\noindent\textbf{Main Results.}
\ours~achieves the highest progress score on all six tasks, averaging 76.3\%, compared with 55.0\% for the strongest baseline, Fast-WAM, yielding a gain of 21.3 percentage points (\cref{tab:real}).
The largest gains are on Cabinet to Table (63.3\%, +28.0 pp) and Carry Box (94.7\%, +10.7 pp).
These results demonstrate the effectiveness of \ours~across diverse whole-body tasks involving walking, turning, bending, kneeling, carrying, and manipulation.

\noindent\textbf{Generalization Analysis.}
Across the three variations, \ours~achieves an average progress score of 77.1\%, outperforming the strongest baseline (56.7\%) by 20.4 percentage points.
\ours~also achieves the highest scores under background and object-color variations, demonstrating the effectiveness of modeling body dynamics and body--environment relationships under changing visual contexts.

\begin{table}[t]
  \centering
  \caption{\textbf{Ablations on SIMPLE.}
  Success rates (\%) averaged over six tasks at each level; Overall averages L0/L1/L2.
  $+$ denotes cumulative additions, while indented rows modify the full model.
  $\Delta$ denotes the difference from the full model in percentage points.}
  \vspace{-0.3cm}
  \label{tab:ablation}
  \footnotesize
  \renewcommand{\arraystretch}{0.98}
  \setlength{\tabcolsep}{1pt}
  \setlength{\aboverulesep}{0.15ex}
  \setlength{\belowrulesep}{0.15ex}
  \begin{tabular*}{\columnwidth}{@{\extracolsep{\fill}}lccccc@{}}
    \toprule
    \textbf{Variant} & \textbf{L0} & \textbf{L1} & \textbf{L2} & \textbf{Overall} & $\boldsymbol{\Delta}$ \\
    \midrule
    \rowcolor{shade}
    \multicolumn{6}{c}{\textit{World prediction and body representation}} \\
    \ding{172}\,w/o world model
      & 73.2 & 72.3 & 77.0 & 74.2 & $-$22.5 \\
    \ding{173}\,$+$ world model (RGB)
      & 87.8 & 90.3 & 81.7 & 86.6 & $-$10.1 \\
    \ding{174}\,$+$ skeletal maps (no torque)
      & 91.7 & 93.7 & 88.9 & 91.4 & $-$5.3 \\
    \ding{175}\,$+$ torque coloring (\textbf{\ours})
      & 98.7 & 97.7 & 93.8 & 96.7 & -- \\
    \quad\ding{176}\,no future prediction
      & 91.8 & 92.3 & 89.0 & 91.0 & $-$5.7 \\
    \quad\ding{177}\,scalar pose \& torque
      & 90.2 & 91.8 & 89.4 & 90.5 & $-$6.3 \\
    \quad\ding{178}\,SMPL-24 proxy
      & 95.3 & 94.8 & 91.4 & 93.8 & $-$2.9 \\
    \quad\ding{179}\,44 full-link tree
      & 88.4 & 94.2 & 89.2 & 90.6 & $-$6.1 \\
    \midrule
    \rowcolor{shade}
    \multicolumn{6}{c}{\textit{Skeletal views and integration}} \\
    \ding{172}\,image-level concatenation
      & 79.3 & 73.7 & 76.8 & 76.6 & $-$20.1 \\
    \ding{173}\,ego view only
      & 92.5 & 89.0 & 82.3 & 87.9 & $-$8.8 \\
    \ding{174}\,back view only
      & 91.3 & 89.8 & 82.3 & 87.8 & $-$8.9 \\
    \ding{175}\,action attends to skeletal maps
      & 94.8 & 94.7 & 91.7 & 93.7 & $-$3.0 \\
    \ding{176}\,batch-level stacking (\textbf{\ours})
      & 98.7 & 97.7 & 93.8 & 96.7 & -- \\
    \midrule
    \rowcolor{shade}
    \multicolumn{6}{c}{\textit{Relation-code components and format}} \\
    \ding{172}\,w/o relation code
      & 88.7 & 90.5 & 80.5 & 86.6 & $-$10.1 \\
    \ding{173}\,$+$ posture
      & 92.4 & 93.4 & 83.8 & 89.9 & $-$6.8 \\
    \ding{174}\,$+$ scene relations
      & 94.0 & 94.2 & 93.6 & 93.9 & $-$2.8 \\
    \ding{175}\,$+$ body contacts (\textbf{\ours})
      & 98.7 & 97.7 & 93.8 & 96.7 & -- \\
    \quad\ding{176}\,natural-language relations
      & 93.0 & 92.8 & 91.0 & 92.3 & $-$4.4 \\
    \bottomrule
  \end{tabular*}
   \vspace{-0.3cm}
\end{table}

\subsection{Ablation Study}
\label{sec:exp_ablation}

We ablate three design choices on SIMPLE using the same fine-tuning protocol (\cref{tab:ablation}).
Skipping pretraining on the 796-hour humanoid corpus lowers the overall success rate from 96.7\% to 93.1\%, with the largest drop on Grasp at L2 (from 90\% to 62\%).
Real-world component ablations use Carry Box; additional ablations and prediction-quality analysis are provided in Appendices~G and~H.

\noindent\textbf{Prediction Targets and Body Representation.}
We evaluate eight settings to examine the effects of world prediction targets and body representations.
As shown in Table~\ref{tab:ablation}, \ding{172} \emph{w/o world model} removes the world model entirely; \ding{173} \emph{$+$ world model (RGB)} predicts only future RGB video, without skeletal maps; \ding{174} \emph{$+$ skeletal maps (no torque)} additionally predicts two-view skeletal maps encoding body geometry but without torque information; and \ding{175} \emph{$+$ torque coloring} incorporates joint-torque magnitudes into the skeletal-map prediction targets, yielding the full SomaWAM model.
Starting from the full model, we further evaluate four variants: \ding{176} \emph{no future prediction} extracts world-model features from current observations without predicting future states; \ding{177} \emph{scalar pose \& torque} predicts future pose and torque vectors instead of skeletal maps, with a pose representation similar to that in WholeBodyWAM~\cite{zhang2026wholebodywam}; and \ding{178} \emph{SMPL-24 proxy} and \ding{179} \emph{44 full-link tree} replace our 21-keypoint skeleton with an SMPL-24 proxy and the G1's complete 44-link kinematic tree, respectively.
Adding RGB future prediction improves success by 12.4 percentage points over removing the world model. Skeletal-map prediction brings a further 4.8-point gain, while torque coloring adds another 5.3 points, reaching 96.7\%.
Compared with the full model, removing future prediction, using scalar pose and torque, replacing the skeleton with SMPL-24, and using the 44-link tree reduce success by 5.7, 6.3, 2.9, and 6.1 points, respectively.
On real-world Carry Box, removing both future RGB video and skeletal-map prediction reduces the progress score from 94.7\% to 64.7\%, a 30.0-point drop.
These results highlight the importance of predicting whole-body dynamics through structured skeletal representations with explicit joint torque.

\noindent\textbf{Skeletal Views and Integration.}
We evaluate five settings to examine how skeletal views are integrated into world-action modeling.
Specifically, \ding{172} \emph{image-level concatenation} tiles RGB and both skeletal views onto a shared spatial grid; \ding{173} \emph{ego view only} and \ding{174} \emph{back view only} retain a single skeletal view; and \ding{175} \emph{action attends to skeletal maps} additionally generates future skeletal maps at inference and provides their features to the action expert.
Image-level concatenation reduces success by 20.1 percentage points, while retaining only the ego or back view leads to drops of 8.8 and 8.9 points, respectively.
Generating skeletal maps at inference and conditioning the action expert on their features reduces success by 3.0 points while requiring an additional model forward pass, which raises inference latency 2.1$\times$, from 113.7 to 237.9\,ms, under the same runtime optimizations.
On real-world Carry Box, removing skeletal-map prediction reduces the progress score from 94.7\% to 81.3\%.
Together, these results demonstrate the effectiveness of integrating complementary skeletal views through batch-level stacking and using skeletal prediction as training-time supervision, without requiring skeletal-map generation at inference.

\noindent\textbf{Relation-Code Components and Format.}
We evaluate five settings to examine the contributions of relation-code components and representation formats.
Specifically, \ding{172} \emph{w/o relation code} removes relation-code generation; \ding{173} \emph{$+$ posture} introduces current and next body postures; \ding{174} \emph{$+$ scene relations} additionally encodes object--object relation triplets; and \ding{175} \emph{$+$ body contacts} further incorporates current and anticipated body-part contact entities and modes (SomaWAM).
Finally, \ding{176} \emph{natural-language relations} replaces the structured relation code with generated natural-language descriptions of the same relations.
Adding posture, scene relations, and body contacts progressively improves success by 3.3, 4.0, and 2.8 percentage points, respectively.
Replacing structured code with natural-language relations reduces success by 4.4 points and increases inference latency from 113.7\,ms to 1.75\,s.
On real-world Carry Box, removing relation-code part reduces the progress score from 94.7\% to 80.7\%, a 14.0-point drop.
These results demonstrate the importance of explicitly modeling posture transitions, scene relations, and body--environment contacts, as well as the effectiveness and efficiency of structured relation code for whole-body action generation.
Further ablations, including conditioning on the relation-code structure without predicting slot values or shuffling the relations, are provided in Appendix~G.

\section{Conclusion and Limitations}
We present SomaWAM, a novel body-grounded WAM that explicitly models whole-body dynamics and body--environment relationships for humanoid loco-manipulation. By integrating torque-aware multi-view skeletal prediction and structured robot-environment relation code with action generation, SomaWAM achieves 96.7\% success on SIMPLE and outperforms the strongest baseline by 21.3 percentage points across six real-world tasks.
For limitations, our current skeletal representation does not encode end-effector torques in real-world experiments. Future work will incorporate end-effector torque information to better capture physical interactions in dexterous manipulation.

\section*{LLM Usage Statement}
Our use of AI tools (ChatGPT) was \textbf{minimal} and restricted \emph{solely} to language polishing, i.e., grammar, spelling, punctuation, and minor edits to wording and style. No original meaning was altered by these tools, and they did \textbf{not} contribute any new ideas, claims, content, data, code, figures, analyses, or results. The authors themselves produced and verified all technical contributions and writing decisions, and at no point were confidential or proprietary data disclosed to AI services.

{
    \small
    \bibliographystyle{ieeenat_fullname}
    \bibliography{main}
}

\clearpage
\setcounter{page}{1}
\onecolumn
\begin{center}
  \Large\textbf{\thetitle}\\
  \vspace{0.5em}Supplementary Material\\
  \vspace{1.0em}
\end{center}
\makeatletter
\def\preprintsect#1{\preprintsection[#1]{\texorpdfstring{\hskip -1em.~}{}#1}}
\def\preprintsubsect#1{\preprintsubsection[#1]{\texorpdfstring{\hskip -1em.~}{}#1}}
\makeatother
\begingroup
\hypersetup{linkcolor=black}
\titlecontents{ssection}[1.7em]{\addvspace{0.5em}\bfseries}{\contentslabel{1.7em}}{\hspace*{-1.7em}}{\hfill\contentspage}
\titlecontents{ssubsection}[4.2em]{\addvspace{0.5pt}}{\contentslabel{2.5em}}{\hspace*{-2.5em}}{\titlerule*[0.8em]{.}\hspace{1.4em}\contentspage}
\noindent{\large\textsc{Appendix Contents}}\par
\vspace{0.3em}
\startcontents[supp]
\printcontents[supp]{s}{1}[2]{}
\endgroup
\clearpage
\twocolumn
\setcounter{section}{0}
\renewcommand{\thesection}{\Alph{section}}
\renewcommand{\theHsection}{supp.\Alph{section}}

\section{Additional Implementation Details}
\label{sec:supp_impl}
This section details the architecture of \ours (Sec.~3.2 of the main paper), its multi-view attention schedule, its training and inference, and the runtime optimizations behind the latency reported in Sec.~4.2 of the main paper.

\subsection{Model Architecture}
\label{sec:supp_arch}

\noindent\textbf{Experts.}
\cref{tab:supp_arch} summarizes the architectures and training configurations of the three experts, including their backbones, number of blocks, hidden sizes, trainable and frozen components, and peak learning rates.
The world expert is the full 30-block DiT of Wan2.2-TI2V-5B~\cite{wan2025wan} with its video VAE, and the coding expert is the full Qwen3-VL-4B~\cite{bai2025qwen3vl}; both retain the positional embeddings of their backbones.
The action expert is a 0.58B diffusion transformer with 36 blocks and hidden size $d_a = 1024$.
Its input sequence holds one state token, encoded from $\mathbf{s}_t$ by an MLP, and $H = 16$ noisy action tokens with timestep and position embeddings, and an output MLP predicts the flow velocity at each action position.
The state and output MLPs each have two linear layers with a ReLU and a hidden size of 1024.

\noindent\textbf{World--Coding Interaction.}
The world and coding experts are integrated through layer-wise shared attention.
Inspired by the layer-wise feature alignment in StarVLA-$\pi$~\cite{community2026starvla}, we establish correspondences between their layers despite their different depths (30 and 36 blocks).
Specifically, each coding layer receives features from a uniformly selected world block, ensuring that features from all world blocks are incorporated across the coding expert.
Since their hidden sizes also differ (3072 and 2560, respectively), we apply a learned linear projection to reduce the world features to 2560 dimensions.
The projected features are concatenated with Qwen's token representations along the token dimension and jointly processed through the attention mechanism.

\noindent\textbf{Cross-Expert Attention.}
The action expert integrates predictive and relational information from the world and coding experts through cross-expert attention.
Following the same layer-wise correspondence strategy, odd blocks of the action expert are cross-expert attention blocks (\cref{eq:expert_attention} of the main paper), and even blocks apply self-attention within the action stream.
The $j$-th of the 18 cross-expert blocks reads the hidden states of coding layer $2j-1$ and of world block $1 + \mathrm{round}\big(29(j-1)/17\big)$, which selects 18 world-expert blocks distributed across its full depth.
These hidden states are layer-normalized and linearly projected to $d_a$, and then to keys and values with 16 heads of dimension 64.
The keys and values of both experts are concatenated along the token dimension, and the action queries attend to them with a single softmax, so that the action expert weighs predictive and relational features jointly.

\begin{table}[h]
  \centering
  \caption{\textbf{Expert architectures and training settings.}
  Backbone models, numbers of transformer blocks, hidden dimensions, trainable and frozen modules, and peak learning rates (LR) for the three experts. ``18 cross'' indicates that 18 of the action expert's 36 blocks use cross-expert attention. LM and vision denote the coding expert's language backbone and vision encoder, respectively.
  }
  \label{tab:supp_arch}
  \footnotesize
  \setlength{\tabcolsep}{3pt}
  \begin{tabular*}{\columnwidth}{@{\extracolsep{\fill}}lccc@{}}
    \toprule
    & \textbf{World} & \textbf{Coding} & \textbf{Action} \\
    \midrule
    Backbone         & Wan2.2-TI2V-5B & Qwen3-VL-4B & DiT (0.58B) \\
    Blocks           & 30             & 36          & 36 (18 cross) \\
    Hidden size      & 3072           & 2560        & 1024 \\
    Trainable          & DiT            & LM, vision  & all \\
    Frozen           & VAE, T5        & --          & -- \\
    Peak LR          & $10^{-5}$      & $10^{-5}$   & $10^{-4}$ \\
    \bottomrule
  \end{tabular*}
\end{table}

\begin{figure*}[t]
  \centering
  \includegraphics[width=0.64\textwidth]{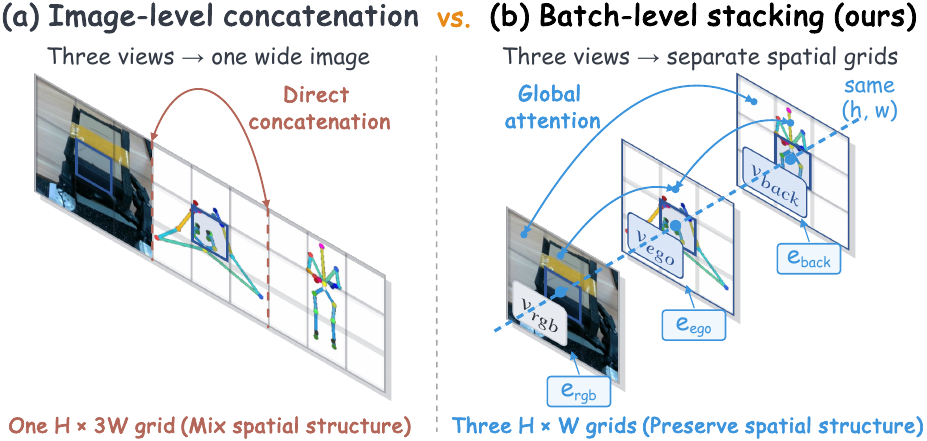}
  \caption{\textbf{Integrating RGB and skeletal views.}
  (a) Image-level concatenation places different views on a single spatial grid.
  (b) Batch-level stacking preserves each view's spatial grid, distinguishes views through learnable view embeddings $e_{\text{rgb}}$, $e_{\text{ego}}$, $e_{\text{back}}$, and enables cross-view interaction through joint attention.}
  \label{fig:supp_stacking}
\end{figure*}

\begin{table}[h]
  \centering
  \caption{\textbf{Cross-view attention schedule on SIMPLE.}
  Overall success rate (\%) over the six tasks, attention FLOPs of the world expert relative to joint attention in every block, time of a full training step (s), and peak memory per GPU (GiB).}
  \label{tab:supp_attn}
  \footnotesize
  \setlength{\tabcolsep}{3pt}
  \begin{tabular*}{\columnwidth}{@{\extracolsep{\fill}}lcccc@{}}
    \toprule
    \textbf{Joint attn.} & \textbf{Overall} & \textbf{Attn.\ FLOPs} & \textbf{Step} & \textbf{Mem.} \\
    \midrule
    Every 3rd block (ours) & 96.7 & 0.56$\times$ & 6.296 & 67.75 \\
    Every block               & 93.6 & 1$\times$    & 6.976 & 67.75 \\
    \bottomrule
  \end{tabular*}
\end{table}

\subsection{Multi-View Stacking and Attention Schedule}
\label{sec:supp_attn}

During the training-time prediction pass, the world expert jointly predicts future RGB video and head- and back-view skeletal-map videos.
The shared video VAE encodes the three streams into latent sequences, which are stacked along the batch dimension to preserve a separate spatial grid for each stream.
Conditioned on clean observation latents and the language instruction, the world expert predicts flow velocities for the noisy future latents of all three streams.
Language conditioning follows Wan's native text cross-attention mechanism.
Each stream is identified by a learned view embedding applied through AdaLN.
Every third transformer block concatenates the three token sequences for joint attention and then splits them back into separate streams; the remaining blocks apply attention independently within each stream.
This schedule retains the pretrained video backbone's single-stream attention in most blocks while enabling periodic cross-view interaction between scene and body representations.

\cref{fig:supp_stacking} compares \emph{batch-level stacking} (\ding{176}) with \emph{image-level concatenation} (\ding{172}) in the \emph{Skeletal views and integration} group of Table~3 in the main paper.
Batch-level stacking achieves an overall success rate of 96.7\% on SIMPLE, compared with 76.6\% for image-level concatenation, an improvement of 20.1 percentage points.

\noindent\textbf{Joint-Attention Frequency.}
Applying joint attention every third block enables periodic cross-view interaction while limiting the computational cost of multi-view prediction.
We evaluate this choice against joint attention in every block after downstream fine-tuning on SIMPLE.
With $N$ tokens per stream, a per-view block processes three separate sequences of $N$ tokens ($3N^2$ query--key pairs), whereas a joint block processes one sequence of $3N$ tokens ($9N^2$).
Our schedule uses two per-view blocks for every joint block, averaging $(2 \times 3N^2 + 9N^2)/3 = 5N^2$ query--key pairs per block.
The quadratic self-attention FLOPs of the multi-view prediction pass are therefore approximately 56\% of those required by joint attention in every block.

\cref{tab:supp_attn} summarizes downstream performance and training costs.
Our schedule achieves an overall success rate of 96.7\% across the six SIMPLE tasks, compared with 93.6\% for joint attention in every block, while using only 56\% of its quadratic self-attention FLOPs.
Under the fine-tuning configuration (batch size 40 on 8 H100 GPUs), applying joint attention in every block increases the full training-step time from 6.296 to 6.976\,s ($+$10.8\%), while peak memory remains unchanged at 67.75\,GiB per GPU.
The attention schedule affects only the multi-view prediction pass during training; both settings share the same RGB-only inference path (Sec.~3.5 of the main paper) and therefore have identical inference latency.
Joint attention in every block thus lowers the overall success rate by 3.1 percentage points while increasing training cost.
We therefore adopt joint attention every third block, which achieves higher success at a lower training cost.

\subsection{Training and Inference}
\label{sec:supp_train}
\noindent\textbf{Training Configuration.}
\cref{tab:supp_train} summarizes the configurations for pretraining and task-specific fine-tuning.
We pretrain on 796 hours of humanoid demonstrations (\cref{sec:supp_data}) for one epoch with a batch size of 768, using 24 H100 GPUs over 12 days.
We then fine-tune a separate policy for each downstream task on 100 SIMPLE demonstrations or 150 real-world demonstrations.
Each policy is fine-tuned for 40 epochs with a batch size of 40 on 8 H100 GPUs.

Both stages optimize $\mathcal{L}_{\text{total}}$ (Sec.~3.5 of the main paper) with loss weights $\lambda_{\text{world}} = 0.2$ and $\lambda_{\text{code}} = 0.5$.
We use AdamW with $\beta_1 = 0.9$, $\beta_2 = 0.95$, $\epsilon = 10^{-8}$.
The peak learning rate is $10^{-5}$ for the world and coding experts and $10^{-4}$ for the action expert, including the layers that project world and coding features into its keys and values.
Both stages use a 500-step linear warmup followed by cosine decay to 10\% of the respective peak learning rates.

\noindent\textbf{Training-time Forward Passes.}
Each training step runs the world expert twice: a prediction pass over the RGB and both skeletal-map streams, through which the world loss is backpropagated, and an RGB-only feature pass whose features are detached before they reach the coding and action experts.
The world DiT is therefore updated only by the world loss.
As summarized in \cref{tab:supp_arch}, we train all parameters of the world DiT, the coding expert (language backbone and vision encoder), and the action expert, while keeping the world expert's video VAE and T5 text encoder frozen.

\noindent\textbf{Inference.}
At inference, the world expert runs only the RGB pass, the coding expert runs twice (slot prediction, then re-encoding of the filled template), and the action expert transforms Gaussian noise into an action chunk through four Euler steps.

\noindent\textbf{Asynchronous Inference.}
For real-world deployment, policy inference runs asynchronously with action execution. The policy predicts chunks of 16 actions, which the robot executes at 50\,Hz. We initiate a new inference call every eight control steps (160\,ms), creating an eight-step overlap between consecutive chunks. During each overlap, actions from the older chunk take precedence. Once that chunk is exhausted, execution switches to the time-aligned remaining actions of the next chunk. This schedule allows SONIC tokens to be issued continuously during inference, without interpolation or ensemble across chunks.

\begin{table}[h]
  \centering
  \caption{\textbf{Training configuration.}
   Data volume, training epochs, batch size, hardware, loss weights, and learning-rate schedule for pretraining and task-specific fine-tuning. Demonstration counts are reported per task.
  }
  \label{tab:supp_train}
  \footnotesize
  \setlength{\tabcolsep}{3pt}
  \begin{tabular*}{\columnwidth}{@{\extracolsep{\fill}}lcc@{}}
    \toprule
    & \textbf{Pretraining} & \textbf{Fine-tuning (per task)} \\
    \midrule
    Data volume          & 796\,h (\cref{sec:supp_data}) & 100 (SIMPLE) / 150 (real) demos \\
    Training epochs         & 1 epoch                       & 40 epochs \\
    Batch size     & 768                           & 40 \\
    Hardware       & 24 H100, 12 days              & 8 H100 \\
    Loss weights   & \multicolumn{2}{c}{$\lambda_{\text{world}} = 0.2$, $\lambda_{\text{code}} = 0.5$} \\
    LR schedule       & \multicolumn{2}{c}{500 warmup steps, cosine decay to $0.1\times$ peak} \\
    \bottomrule
  \end{tabular*}
\end{table}

\subsection{Inference Efficiency and Runtime Optimization}
\label{sec:supp_infer}
All runtime configurations follow the inference procedure described in Sec.~3.5 of the main paper: one RGB-only forward pass through the world expert, two forward passes through the coding expert, and four Euler integration steps of the action expert.
We measure model inference latency over 400 requests per configuration on a single NVIDIA RTX 4090 GPU with a batch size of one.
Starting from an eager implementation at 3.5\,Hz, we apply the following runtime optimizations.
These optimizations preserve the trained model parameters, input observations and instructions, attention formulation, and sampling configuration. For matched inputs and initial noise, the final action chunks are element-wise identical to those of the eager implementation across all 400 measured requests.
\cref{tab:supp_latency} reports cumulative latency reductions in application order. The descriptions below group related optimizations.

\noindent\textbf{Removing Unused and Repeated Work.}
The eager implementation performs auxiliary output computations that are not consumed by the policy, computes full-vocabulary logits, and encodes the same image separately for the two coding-expert passes. We remove unused output computations, reuse the image-encoder features across both passes, and compute logits only for the admissible tokens at each slot, using the same vocabulary constraints as the eager implementation. Together, these changes reduce median latency from 286.2 to 262.0\,ms (Row~1).

\noindent\textbf{Caching Invariant Computation.}
For a fixed instruction and input layout, timestep tensors, positional metadata, text-condition projections, and the BF16 copies of the weights do not change across requests, and earlier frames recur in the RGB history.
We cache request-invariant tensors after the first request. Image-dependent features are reused only when the encoder inputs, preprocessing, and any temporal context are identical. New observations are always encoded.
This step yields the largest incremental reduction in the cumulative sequence, lowering median latency by 72.9\,ms (Row~2).

\noindent\textbf{CUDA Graphs.}
The action expert, the coding expert, and the world expert are captured as CUDA Graphs, and new inputs are copied into static buffers before replay.
Reducing Python dispatch and kernel-launch overhead lowers median latency from 189.1 to 173.3\,ms (Row~3).

\noindent\textbf{Parallel Execution.}
The coding and world experts run on separate CUDA streams, and the history frames are VAE-encoded concurrently, saving 18.0\,ms (Row~4).
Parallel CPU preparation of the RGB inputs and streaming each world-expert layer to the downstream experts as soon as it finishes save another 5.6\,ms (Row~8).

\noindent\textbf{Fused Kernels.}
We pack the query, key, and value projections, fuse rotary embeddings, normalization and modulation, the VAE convolutions, and the gate and up projections with their activations, and tune the GEMMs, keeping the original precision and rounding (Row~5, $-$25.5\,ms).
Specialized attention kernels for the action and world experts save another 5.1\,ms (Row~7).

\noindent\textbf{Reuse within a Request.}
The first Euler step of the action expert is pipelined with the second coding-expert pass, which reuses the unchanged prefix of the first, and the coding and world context of the action expert is built once for all four Euler steps (Row~6, $-$5.4\,ms).

With all optimizations enabled, median latency decreases from 286.2 to 113.7\,ms, yielding a 2.52-fold speedup, while P95 latency decreases from 290.2 to 116.7\,ms. The optimized median latency corresponds to a reciprocal latency of 8.8\,Hz. In real-world deployment, inference is launched every eight control steps (160\,ms), while each 16-action chunk spans 320\,ms at a control rate of 50\,Hz. Both the median and P95 inference latencies are below the 160\,ms launch interval.

\begin{table}[t]
  \centering
  \caption{\textbf{Model inference latency.} Median and 95th-percentile (P95) latency over 400 requests per configuration, with runtime optimizations applied cumulatively. Each row includes all preceding optimizations. Frequency is computed from the median latency.}
  \label{tab:supp_latency}
  \footnotesize
  \setlength{\tabcolsep}{2pt}
  \begin{tabular*}{\columnwidth}{@{\extracolsep{\fill}}clccc@{}}
    \toprule
    \textbf{Row} & \textbf{Implementation} & \makecell[c]{\textbf{Median}\\\textbf{(ms)}} & \makecell[c]{\textbf{P95}\\\textbf{(ms)}} & \makecell[c]{\textbf{Freq.}\\\textbf{(Hz)}} \\
    \midrule
      & Eager implementation                 & 286.2 & 290.2 & 3.5 \\
    1 & $+$ Unused and repeated work removed & 262.0 & 264.8 & 3.8 \\
    2 & $+$ Invariant computation cached     & 189.1 & 197.4 & 5.3 \\
    3 & $+$ CUDA Graphs                      & 173.3 & 182.0 & 5.8 \\
    4 & $+$ Parallel experts and VAE frames  & 155.3 & 160.2 & 6.4 \\
    5 & $+$ Fused kernels, tuned GEMMs       & 129.8 & 132.9 & 7.7 \\
    6 & $+$ Reuse within a request           & 124.4 & 128.0 & 8.0 \\
    7 & $+$ Specialized attention kernels    & 119.3 & 122.3 & 8.4 \\
    8 & \makecell[l]{$+$ Parallel RGB preparation,\\\phantom{$+$} layerwise streaming} & 113.7 & 116.7 & 8.8 \\
    \bottomrule
  \end{tabular*}
\end{table}

\section{Modeling Body Dynamics with Skeletal Maps}
\label{sec:supp_skel}
Sec.~3.3 of the main paper introduces skeletal maps that jointly represent whole-body kinematics and joint-torque magnitudes.
This section provides additional details on their construction.
We first describe the skeletal topology, the two virtual views, and the rendering procedure (\cref{sec:supp_kp}).
We then describe how joint torques are measured and encoded in the bone colors (\cref{sec:supp_torque}).

\subsection{Skeletal Representation and Rendering}
\label{sec:supp_kp}
\noindent\textbf{Skeletal Topology.}
We represent the robot body with 21 keypoints connected by 20 bones in a fixed skeletal topology rooted at the pelvis.
\cref{tab:supp_kp} lists the keypoints and the G1 links to which they are attached.
The trunk connects the pelvis, torso, and head.
Each arm connects the torso to the shoulder, elbow, and wrist, and two bones extend from the wrist to the hand tip and the thumb.
Each leg connects the pelvis to the hip, knee, ankle, and toe.
The keypoints are obtained from the joint positions in the robot state through forward kinematics of the G1 model.
Because this computation requires only joint positions, the same skeleton is obtained in simulation, on the real robot, and in the pretraining data.

\noindent\textbf{Virtual Cameras.}
To reduce the depth ambiguity of a single 2D projection, we project the 3D keypoints onto two virtual views: an ego view looking downward from the head and a back view from behind the pelvis.
Both views use a pinhole camera with a $110^\circ$ horizontal field of view and a $640\times360$ image plane.
The ego camera is attached to the torso link, 43.0\,cm above and 5.8\,cm in front of its origin and about 1\,cm above the head keypoint.
It faces forward with a $47.6^\circ$ downward pitch and rotates with the torso.
The back camera is positioned 0.85\,m behind the pelvis and 0.90\,m above the ground, facing forward with a $12^\circ$ downward pitch.
It follows the horizontal position and heading of the robot, but keeps a fixed height and does not tilt with the pelvis.
As a result, vertical body motion remains visible in the image; for example, squatting shifts the skeleton downward.

\noindent\textbf{Rendering.}
Each projected skeleton is rendered on a black $224\times224$ canvas, matching the resolution of the RGB stream.
The projection is scaled and centered with a fixed transform for each task and view.
Bones are drawn as anti-aliased lines 4\,px wide and colored by their normalized torque magnitudes (\cref{sec:supp_torque}).
Keypoints are drawn as filled circles with a radius of 4\,px, and the pelvis is drawn last with a radius of 3\,px.
Each keypoint has a fixed color, which also allows it to be localized in generated maps (\cref{sec:supp_predmetrics}).

\begin{table}[h]
  \centering
  \caption{\textbf{Skeletal keypoints.} Keypoint groups, the G1 links they are attached to, and the number of keypoints in each group, counting both sides for arm and leg keypoints.}
  \label{tab:supp_kp}
  \footnotesize
  \setlength{\tabcolsep}{3pt}
  \begin{tabular*}{\columnwidth}{@{\extracolsep{\fill}}llc@{}}
    \toprule
    \textbf{Keypoint} & \textbf{G1 body} & \textbf{Count} \\
    \midrule
    Pelvis, torso, head        & pelvis, torso link, head                    & 3 \\
    Shoulder, elbow, wrist     & shoulder-roll, elbow, wrist-yaw links      & 6 \\
    Hand tip, thumb            & first middle-finger, second thumb links     & 4 \\
    Hip, knee                  & hip-roll, knee links                        & 4 \\
    Ankle, toe                 & ankle-roll link (toe at a fixed offset)     & 4 \\
    \midrule
    Total                      &                                             & 21 \\
    \bottomrule
  \end{tabular*}
\end{table}

\subsection{Torque Encoding}
\label{sec:supp_torque}
Joint-torque magnitudes complement skeletal geometry by providing actuation cues relevant to manipulation and support.
We describe how the torques are measured and how they are mapped to bone colors.

\noindent\textbf{Torque Measurements.}
Joint torques are obtained for every demonstration frame, through simulator replay in simulation and from the robot's torque estimates in the real world.
For simulated demonstrations, we replay each demonstration with its controller in MuJoCo and record the applied actuator torques at all 43 joints, aligned with the observation frames.
These torques are recorded after actuator limits are applied, rather than as commanded targets.
For real-world demonstrations, we log the estimated joint torques of the 29 body joints.
The 14 hand joints of the real robot provide no torque readings, so their bones are rendered gray rather than assigned zero torque.

\noindent\textbf{Bone Coloring.}
We color each bone according to the largest normalized torque magnitude $c_j$ among its associated joints, which are the joints at the distal end of the bone (\cref{tab:supp_bones}).
The bones leading to the head and the toe have no joint at their distal ends, so they are associated with the waist and ankle joints, respectively.
These associations cover all 43 joints and are shared by both views.
For the normalization in Sec.~3.3 of the main paper, we set the torque limit $L_j$ to the actuator torque limit of joint $j$ in the robot model.
The same limits are used on the real robot, so that a given torque maps to the same color in simulation and in the real world.
With $\rho = 0.35$, a bone reaches the red end of the blue-to-red scale once one of its joints reaches 35\% of its torque limit, \eg 8.75\,N$\cdot$m for a joint with a 25\,N$\cdot$m limit.
Bone colors encode torque magnitudes only; they indicate neither torque direction nor external contact forces.

\begin{figure*}[t]
  \centering
  \includegraphics[width=0.84\textwidth]{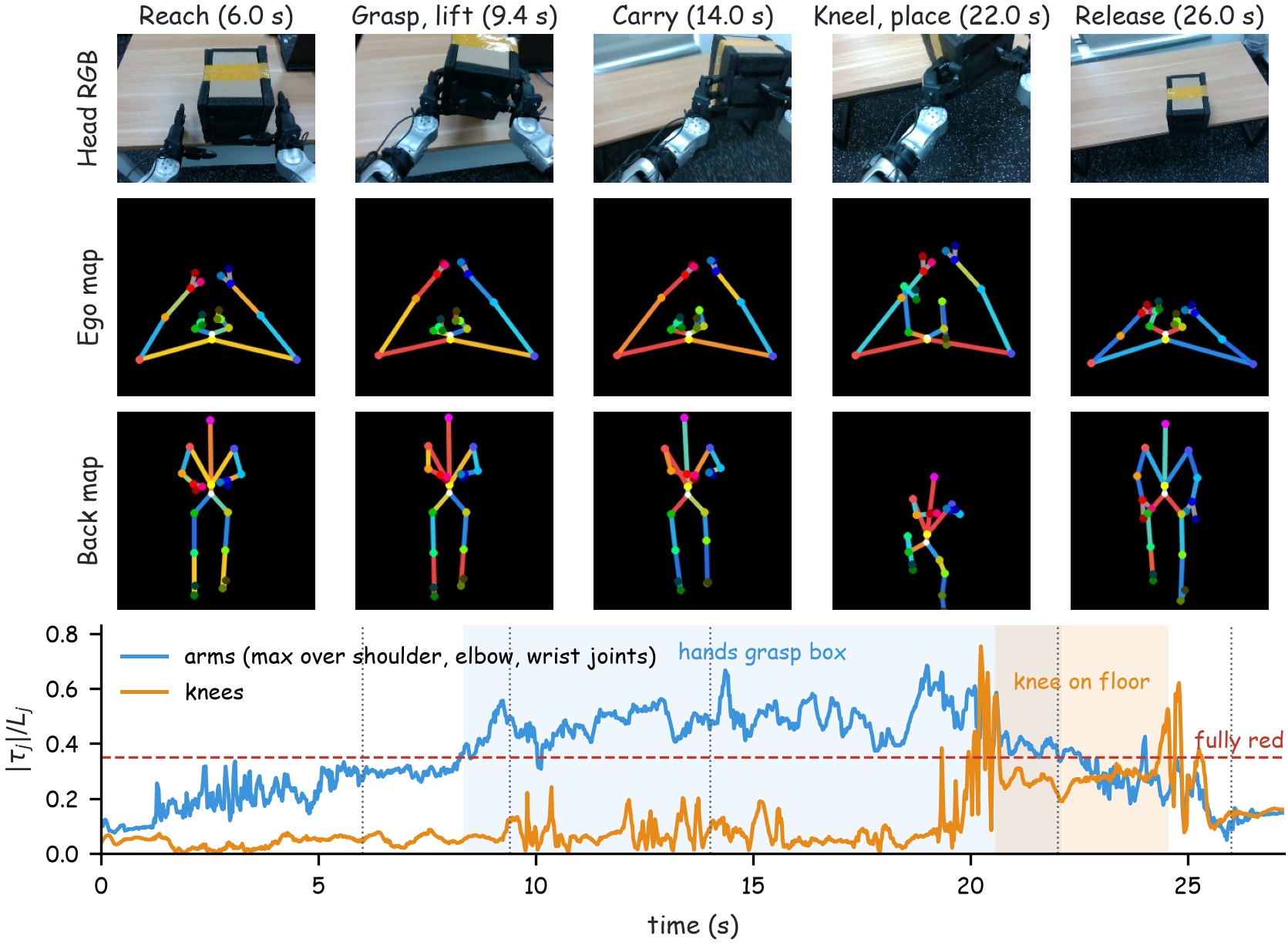}
  \caption{\textbf{Torque coloring on a Carry Box training demonstration.} Head RGB images and the two skeletal maps at five moments (dotted lines), and the normalized torque magnitude $|\tau_j|/L_j$ of the arm and knee joints over time. Shaded regions mark the annotated hand--box grasp and knee--floor support. Bones reach the red end of the scale at 0.35.}
  \label{fig:supp_torque}
\end{figure*}

\noindent\textbf{Bone Colors and Contact.}
As shown in \cref{fig:supp_torque}, bone colors follow the annotated contacts of a Carry Box training demonstration.
When the hands grasp the box, the average normalized arm torque increases from 0.22 to 0.48, and the arm bones turn orange and red.
When the right knee supports the robot on the floor, its normalized torque increases from 0.06 to 0.29.
This example illustrates that bone colors highlight load-bearing body parts, including the knees, which are not visible from the head camera.

\begin{table}[h]
  \centering
  \caption{\textbf{Joints associated with each bone.} Each bone is colored according to the largest normalized torque magnitude among its associated joints. Arm and leg bones exist on both sides and use the joints of their own side; numbers in parentheses give joint counts.}
  \label{tab:supp_bones}
  \footnotesize
  \setlength{\tabcolsep}{3pt}
  \begin{tabular*}{\columnwidth}{@{\extracolsep{\fill}}ll@{}}
    \toprule
    \textbf{Bone} & \textbf{Joints} \\
    \midrule
    Pelvis--torso, torso--head  & waist yaw, roll, pitch \\
    Torso--shoulder             & shoulder pitch, roll, yaw \\
    Shoulder--elbow             & elbow \\
    Elbow--wrist                & wrist roll, pitch, yaw \\
    Wrist--hand tip             & index and middle finger (2 each) \\
    Wrist--thumb                & thumb (3) \\
    Pelvis--hip                 & hip pitch, roll, yaw \\
    Hip--knee                   & knee \\
    Knee--ankle, ankle--toe     & ankle pitch, roll \\
    \bottomrule
  \end{tabular*}
\end{table}

\section{Robot--Environment Relation Code}
\label{sec:supp_code}
Sec.~3.4 of the main paper introduces the relation code, which encodes body--environment relations and their anticipated changes in a fixed template.
This section provides the complete template and annotation details.
We first describe the code structure (\cref{sec:supp_template}) and the mapping between the 13 body parts and the 21 skeletal keypoints (\cref{sec:supp_parts}).
We then define the vocabularies of postures, interaction modes, entities, and scene relations (\cref{sec:supp_vocab}).
Finally, we detail the annotation pipeline, including the inputs and outputs of the annotator (\cref{sec:supp_annot}).

\subsection{Code Structure}
\label{sec:supp_template}
To keep the meaning of each slot consistent across observations and to support parallel prediction of all 60 slots, we use a fixed code template.
The template contains 324 tokens, comprising 60 slot values and 264 fixed tokens.
\cref{tab:supp_slots} summarizes the slots, each of which contains a single token from the vocabulary of the coding expert.
To keep the template length constant, the slots of a body part without contact are filled with \texttt{none}, \eg
\texttt{head = touch(none, none); head\_next = touch(none, none)}.
A hand that is currently free and will grasp a box next is written as
\texttt{l\_hand = touch(none, none); l\_hand\_next = touch(box, grasp)}.
An empty scene relation is written as \texttt{none none none}.
Each \texttt{\_next} slot encodes the next anticipated state of the corresponding posture or contact, \ie, the value after its next change, which may occur many frames later rather than at the next frame.
For readability, \cref{fig:relation_code} of the main paper omits empty slots, whereas \cref{fig:supp_code_tidy} shows the complete template at five keyframes of a real-world demonstration.

\begin{table}[h]
  \centering
  \caption{\textbf{Relation-code slots.} Slot groups and the number of slots in each. Each body part has object and mode slots for its current and next contact, and each scene relation is an object--relation--object triplet.}
  \label{tab:supp_slots}
  \footnotesize
  \setlength{\tabcolsep}{3pt}
  \begin{tabular*}{\columnwidth}{@{\extracolsep{\fill}}lc@{}}
    \toprule
    \textbf{Group} & \textbf{Slots} \\
    \midrule
    Posture: current, next                                         & 2 \\
    Contact: 13 body parts $\times$ current, next $\times$ object, mode & 52 \\
    Scene relations: 2 $\times$ object, relation, object           & 6 \\
    \midrule
    Total                                                          & 60 \\
    \bottomrule
  \end{tabular*}
\end{table}

\subsection{Body Parts and Keypoints}
\label{sec:supp_parts}
The 13 body parts of the relation code cover the robot regions that may physically interact with the environment during loco-manipulation.
To relate the relation code to the skeletal maps, we map each body part to a subset of the 21 skeletal keypoints (\cref{tab:supp_parts}), so that each body part corresponds to a region of the maps.
The pelvis includes both hips, each hand covers the wrist and the two finger keypoints, and each foot covers the ankle and the toe.
These body parts are labeled on the skeletal maps provided to the annotator (\cref{sec:supp_annot}).

\begin{table}[h]
  \centering
  \caption{\textbf{Body parts and keypoints.} Skeletal keypoints assigned to each body part of the relation code; parts marked $\times 2$ exist on both sides.}
  \label{tab:supp_parts}
  \footnotesize
  \setlength{\tabcolsep}{3pt}
  \begin{tabular*}{\columnwidth}{@{\extracolsep{\fill}}ll@{}}
    \toprule
    \textbf{Body part} & \textbf{Keypoints} \\
    \midrule
    \texttt{pelvis}                & pelvis, left and right hip \\
    \texttt{torso}                 & torso \\
    \texttt{head}                  & head \\
    \texttt{shoulder} $\times 2$   & shoulder \\
    \texttt{elbow} $\times 2$      & elbow \\
    \texttt{hand} $\times 2$       & wrist, hand tip, thumb \\
    \texttt{knee} $\times 2$       & knee \\
    \texttt{foot} $\times 2$       & ankle, toe \\
    \bottomrule
  \end{tabular*}
\end{table}

\subsection{Vocabularies}
\label{sec:supp_vocab}
The relation code uses closed vocabularies for postures, interaction modes, and scene relations, and an open vocabulary for contacted entities.
We adopt the eight posture categories of SONIC~\cite{luo2026sonic}: \texttt{stand}, \texttt{walk}, \texttt{run}, \texttt{jump}, \texttt{squat}, \texttt{kneeling}, \texttt{lie}, and \texttt{crawl}.
To separate similar postures, a forward bend at the waist with nearly straight legs is labeled \texttt{stand}.
\texttt{squat} lowers the pelvis by flexing the knees and hips while keeping the knees off the floor, whereas \texttt{kneeling} places one or both knees on the floor.
We define four interaction modes.
\texttt{support} indicates that the body part bears the robot's weight or that the robot leans on the object.
\texttt{grasp} indicates that the hand encloses and holds the object.
\texttt{push} indicates that the body part presses on the object without enclosing it.
\texttt{touch} indicates light contact without substantial force.
Body parts without contact use \texttt{none} as both object and mode (\cref{sec:supp_template}).
Contacted entities are single-token lowercase nouns named by the annotator, such as \texttt{box} or \texttt{table} (\cref{sec:supp_annot}).
Scene relations comprise \texttt{on}, for an object resting on another; \texttt{in}, for an object inside a container; and \texttt{held}, for an object held by the robot.

\subsection{Code Annotation}
\label{sec:supp_annot}
Sec.~3.4 of the main paper outlines the annotation procedure.
Here, we specify the inputs and outputs of the annotator, illustrate them with an example, and describe how the returned timeline is converted into relation code.

\noindent\textbf{Annotator Inputs.}
We generate code annotations offline from recorded demonstrations using GPT-6 Astra~\cite{openai2026gpt6astra}, which annotates each demonstration as a whole.
Because the procedure requires only recorded images, robot states, and task information, it applies to simulated, real-world, and pretraining data.
The annotator receives three inputs.
The first is a set of up to 40 keyframes, sampled every 32 frames and more densely around contact changes.
Each keyframe places the head RGB image, the ego-view skeletal map, and the back-view skeletal map side by side, with the 13 body parts of \cref{tab:supp_parts} labeled on the maps.
The second is a summary of the robot state, including foot support and knee--floor contact from forward kinematics, hand closure, finger torque load, pelvis height, and torso pitch.
The summary also lists candidate contact intervals, \ie, time intervals that may contain contacts, identified from these signals by rule-based heuristics.
The third is the task instruction together with the commands of the demonstration, such as walking speed and turning.
The annotator cannot access contact lists, contact forces, or object poses from the simulator, so that simulated and real-world demonstrations are annotated from the same types of information.
On the real robot, the fingers provide no torque readings, so hand contacts are inferred from hand closure, hand commands, and the images.

\noindent\textbf{Annotator Outputs.}
The annotator returns a timeline of postures, contacts, and object locations over the whole demonstration.
It names every object involved, including the floor, with a single lowercase noun; for example, \emph{cracker box} becomes \texttt{box}.
It also specifies the surface under each foot over time, excluding the swing phases of walking.
For each candidate contact, the annotator either assigns an object and an interaction mode or rejects the candidate, \eg when a hand closes on nothing.
It further identifies additional contacts visible in the images that the candidates miss, such as a hand pushing without closing or a knee resting on the floor.
Finally, it specifies the location of each moved object over time (\texttt{on} or \texttt{in} another object, or \texttt{held} by the robot) and the posture over time, each with a short justification.
Before answering, we instruct the annotator to verify that every candidate is labeled, that no body part has overlapping contacts, and that every name refers to a listed object.

\begin{figure*}[t]
  \centering
  \includegraphics[width=0.86\textwidth]{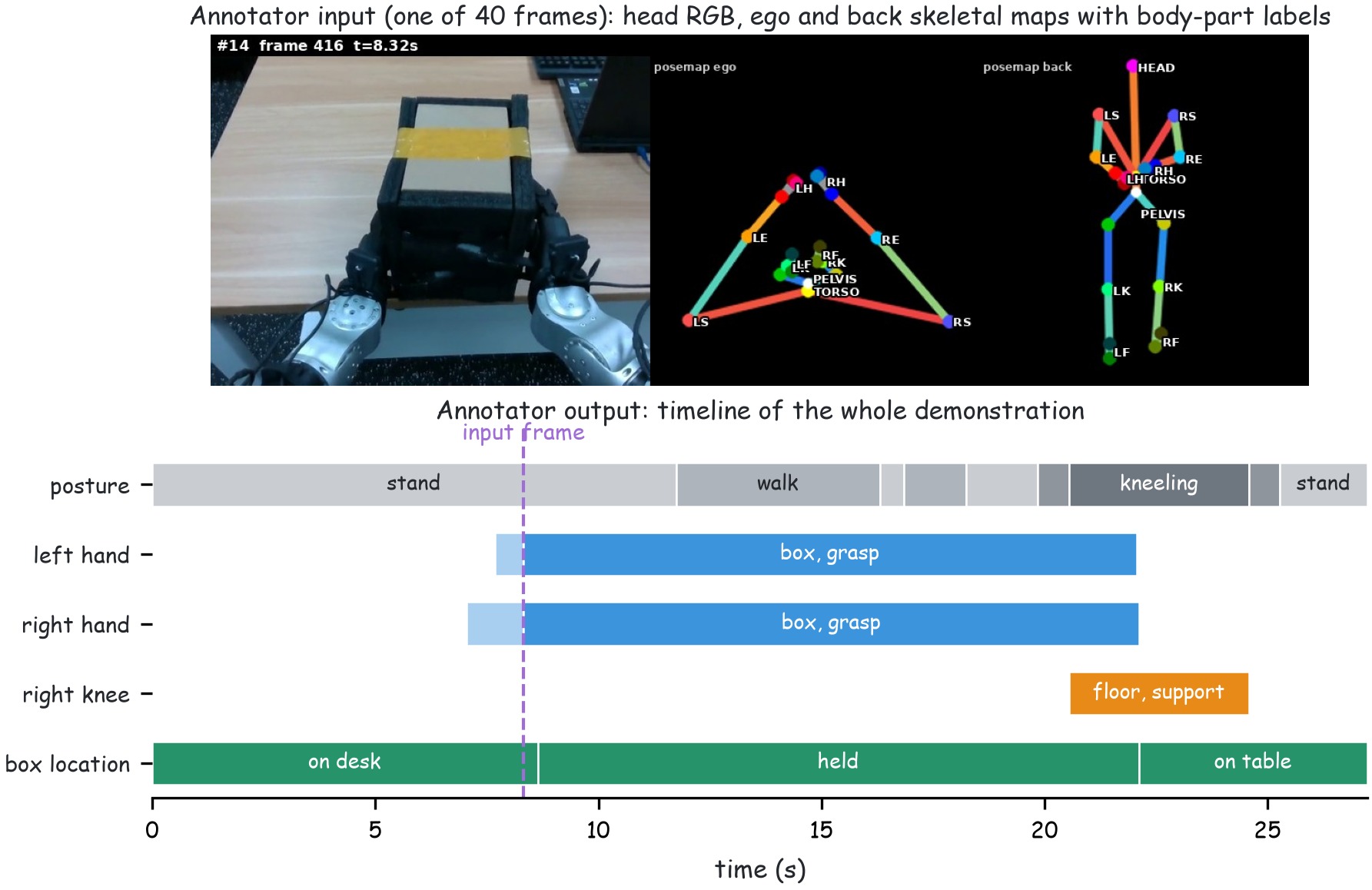}
  \caption{\textbf{Annotation of a Carry Box demonstration.} Top: one of the 40 keyframes provided to GPT-6 Astra, showing the head RGB image and the two skeletal maps with body-part labels. Bottom: the returned timeline of posture, hand and knee contacts, and box location. Light blue marks touch before the hands close; short posture segments are left unlabeled.}
  \label{fig:supp_annot}
\end{figure*}

\noindent\textbf{Annotation Example.}
\cref{fig:supp_annot} shows one of the 40 input keyframes of a Carry Box training demonstration together with the returned timeline.
In this example, the annotator labels both candidate hand intervals as box grasps and adds the touch phases before the hands close.
It also marks the right knee as supporting the robot on the floor during kneeling, and tracks the box from the desk to the hands and then onto the table.

\noindent\textbf{From Timeline to Relation Code.}
We then encode the timeline at each decision step as the current posture, body contacts, and scene relations, together with the next anticipated posture and contact for each body part (\cref{sec:supp_template}).
Scene relations are read from the current object locations and therefore encode only the current state.

\section{Pretraining Datasets}
\label{sec:supp_data}
As described in Sec.~3.5 of the main paper, \ours~is first pretrained on public humanoid demonstrations and then fine-tuned on demonstrations of the target tasks.
This section provides additional details on the pretraining data, a 796-hour corpus of humanoid demonstrations from six public datasets.
\cref{tab:supp_data} summarizes these sources, including their admitted hours, frame rates, and sampling shares.
The two largest sources, HIW-500 and Unitree G1 teleoperation, together contribute 634.7 hours and 79.8\% of the training windows.
The duration of each source is computed from its admitted frames and frame rate, with overlapping training windows counted once.
We do not deduplicate across sources.
Because these datasets provide no joint-torque readings, all bones in their skeletal maps are rendered gray (\cref{sec:supp_torque}).
Their relation code is annotated with the same procedure as our demonstrations (\cref{sec:supp_annot}), so pretraining and fine-tuning use the same template and vocabularies.

\begin{table}[h]
  \centering
  \caption{\textbf{Pretraining data.}
  Admitted hours, frame rate (FPS), and sampling share of each source. Training windows are sampled uniformly, so each source's share follows its number of valid windows.}
  \label{tab:supp_data}
  \footnotesize
  \setlength{\tabcolsep}{3pt}
  \begin{tabular*}{\columnwidth}{@{\extracolsep{\fill}}lccc@{}}
    \toprule
    \textbf{Source} & \textbf{Hours} & \textbf{FPS} & \textbf{Share (\%)} \\
    \midrule
    HIW-500~\cite{bitrobot2026hiw500}                    & 371.9 & 30 & 46.8 \\
    Unitree G1 teleoperation~\cite{unitree2025g1teleop}  & 262.8 & 30 & 33.0 \\
    UnifoLM-WBT~\cite{unitree2026unifolmwbt}             & 113.7 & 30 & 14.3 \\
    Humanoid Everyday~\cite{zhao2025humanoideveryday}    & 29.6  & 30 & 3.7 \\
    OpenHLM~\cite{hu2026openhlm}                         & 16.4  & 30 & 2.1 \\
    GR00T Teleop G1~\cite{nvidia2025gr00tteleopg1}       & 1.4   & 20 & 0.1 \\
    \midrule
    Total                                                & 795.9 & -- & 100.0 \\
    \bottomrule
  \end{tabular*}
\end{table}

\begin{figure*}[t]
  \centering
  \includegraphics[width=\textwidth]{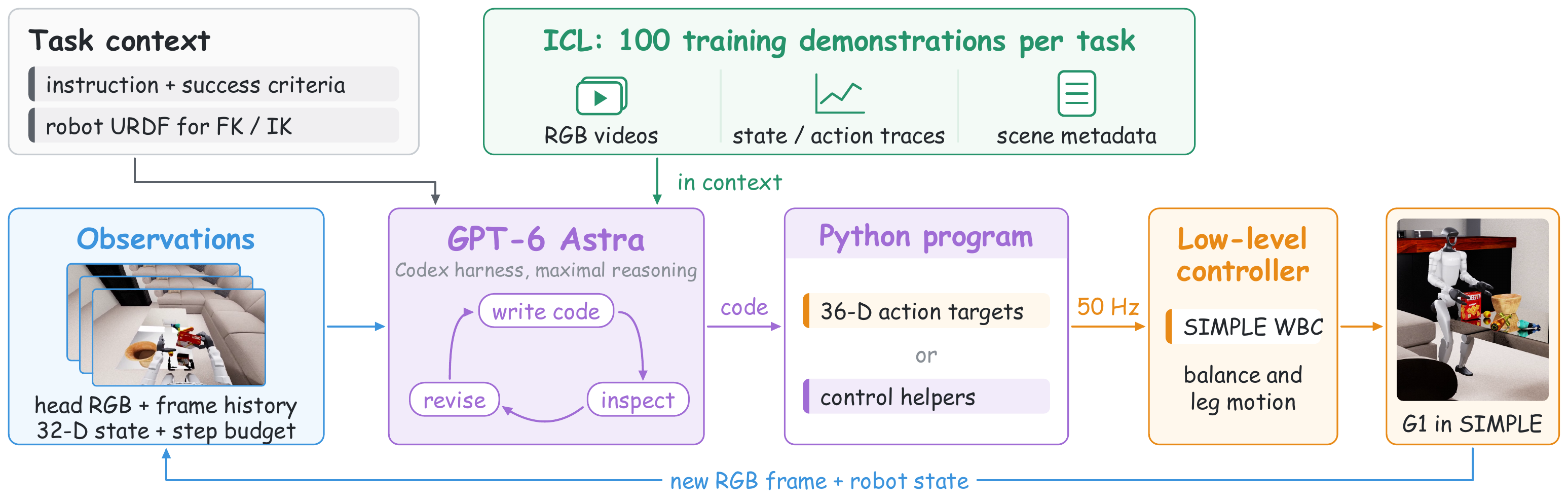}
  \caption{\textbf{GPT-6 Astra baseline with in-context demonstrations.} With access to 100 training demonstrations, the agent generates and executes Python programs in the Codex harness. These programs send action targets to the SIMPLE-provided whole-body controller for robot execution at 50\,Hz.}
  \label{fig:gpt6}
\end{figure*}

\section{Additional Details of Simulation Experiments}
\label{sec:supp_sim}
This section provides additional details on the simulation experiments in Sec.~4.1 of the main paper. We first describe the SIMPLE tasks, domain-randomization levels, observation and action spaces, and low-level controllers. We then clarify the sources of the baseline results and the training and evaluation protocols used for the reproduced baselines. Finally, we detail the GPT-6 Astra code-as-policy baseline, including its available observations, action interface, interaction procedure, access to demonstrations for ICL, and evaluation protocol.

\subsection{Tasks and Randomization Levels}
\label{sec:supp_simtasks}
We use six Unitree G1 tasks of SIMPLE~\cite{wei2026simple}: XMovePick, BendPick, Handover, Mobile P\&P, Grasp, and XMoveBendPick, each with 100 official demonstrations.
L0 varies distractors and backgrounds, L1 varies materials and lighting, and L2 varies the initial poses of the objects and the robot.
Learned policies observe the head-camera RGB image at $224\times224$ and the robot state, and output chunks of 16 actions, each with 32 upper-body targets and four locomotion commands.
Following the official setting, these actions are executed by AMO~\cite{li2025amo} on BendPick and Grasp and by the GR00T decoupled whole-body controller~\cite{gear2025gr00tn16} on the other four tasks.
Task goals and episode lengths follow the official SIMPLE definitions, and task success is evaluated using the official success criteria provided by the SIMPLE simulator. 

\subsection{Learning-based Baselines}
\label{sec:supp_baselines}
Table~1 of the main paper compares \ours with imitation policies, VLAs, and WAMs; here we describe how each result is obtained.
For DP~\cite{chi2023diffusion}, H-RDT~\cite{bi2026h}, $\pi_{0.5}$~\cite{black2025pi05}, InternVLA-M1~\cite{chen2025internvlam1}, and $\Psi_0$~\cite{wei2026psi0}, we use the publicly reported results on SIMPLE.
We fine-tune GR00T N1.7~\cite{nvidia2026gr00tn17}, DreamZero~\cite{ye2026world}, Fast-WAM~\cite{yuan2026fastwam}, and $\omega$-0~\cite{li2026omega0} on the same 100 demonstrations per task as \ours, following the full fine-tuning recipe provided in each method's official code release, including initialization, training schedule, batch size, and action-chunk length.
These reproduced baselines and \ours are evaluated using the official SIMPLE simulator and evaluation protocol, with 100 trials per task per randomization level. The standard deviation of Overall is computed across five groups of 20 trials.
Three additional humanoid WAMs~\cite{zheng2026motionwam,li2026wholebodywam,zhang2026wholebodywam} are not included in our SIMPLE evaluation because their code is not publicly available. Appendix~\ref{sec:supp_wam} provides a detailed comparison of their model designs.

\begin{figure*}[t]
  \centering
  \includegraphics[width=0.74\textwidth]{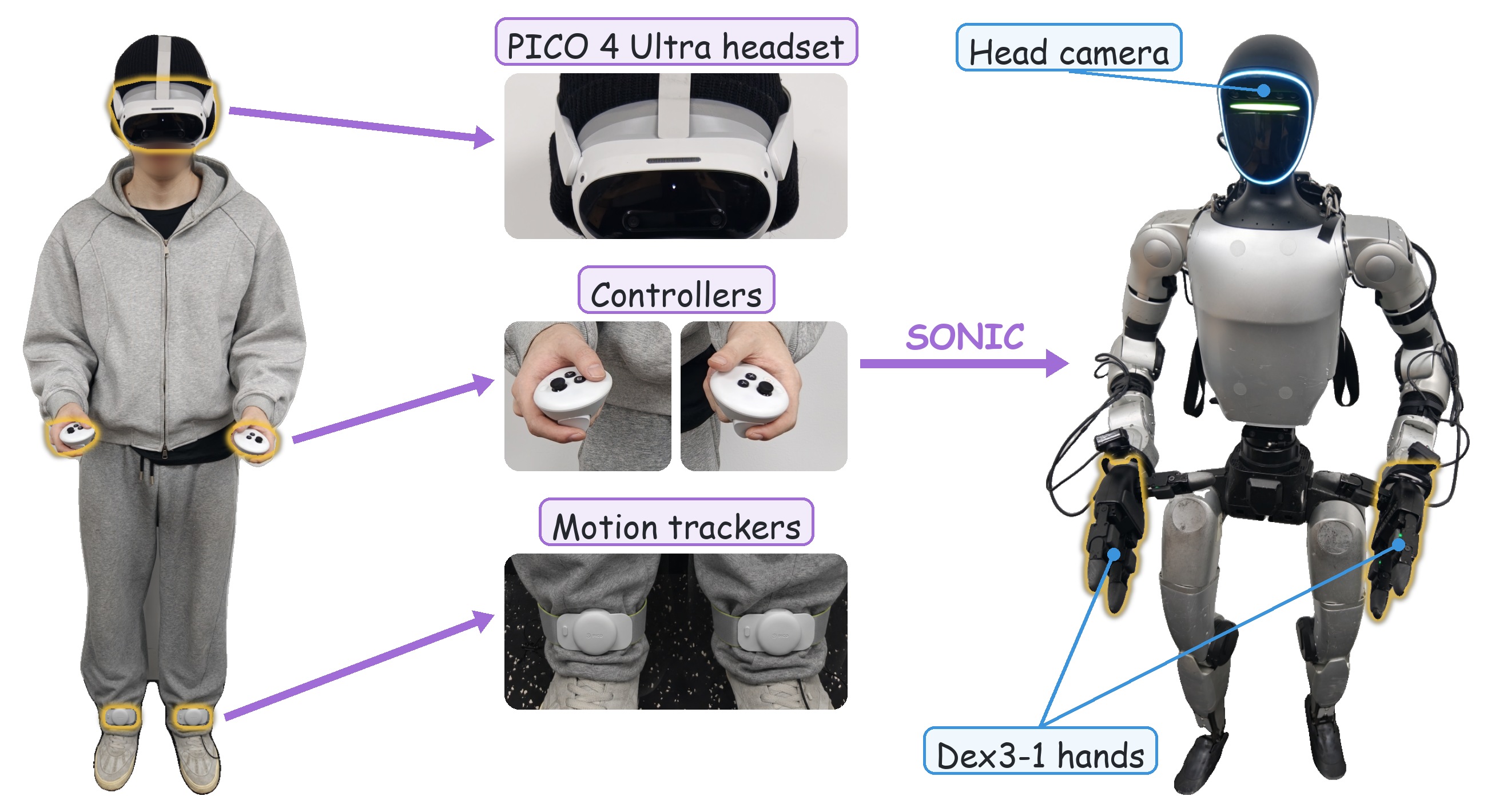}
  \caption{\textbf{Real-world teleoperation and platform.} The operator wears a PICO 4 Ultra headset, two controllers, and two motion trackers on the ankles; SONIC maps the captured whole-body motion to the Unitree G1, whose head camera provides the RGB input of all policies and whose two Dex3-1 hands execute the hand commands.}
  \label{fig:supp_platform}
\end{figure*}
\subsection{Code-as-Policy Baseline}
\label{sec:supp_codeaspolicy}
In addition to the learning-based baselines, we evaluate GPT-6 Astra as a code-as-policy agent. As shown in \cref{fig:gpt6}, it runs with maximal reasoning effort in the Codex harness and controls the robot by generating and executing Python programs.

\noindent\textbf{Observations.}
The agent receives a $640\times360$ head-camera RGB image, together with the 32-dimensional robot state. It also has access to the task description and success criteria, the remaining control-step budget, and previously observed RGB frames from the current trial. The robot state comprises 28 hand and arm joint angles and four torso, waist, and height-command states, all obtained from the simulator. The robot's URDF model is also provided for forward and inverse kinematics. For a fair comparison, the agent cannot access ground-truth object poses, depth maps, segmentation masks, or internal evaluator states, and cannot invoke auxiliary perception models such as Depth Anything~\cite{yang2024depth} or SAM3D~\cite{chen2026sam}.

\noindent\textbf{Actions.}
A program either sends sequences of 36-dimensional action targets of any length, executed at 50\,Hz, or calls helpers that move the end effectors, hands, base, and body.
The end-effector helper converts targets through the robot's inverse kinematics. It does not read object poses and provides no grasping or collision avoidance.
Balance and leg motion are handled by the low-level controller.

\noindent\textbf{Interaction.}
Within a trial, the agent can execute code, inspect the resulting image and state, and revise the code before executing it again, until the task ends or the control budget runs out.
Each trial starts a fresh agent session with no memory of earlier trials.

\noindent\textbf{ICL on Demonstrations.}
For ICL, the workspace additionally contains all 100 training demonstrations of the task, including the raw videos, the state and action trajectories, and the episode metadata.
The metadata include the initial positions and orientations of the objects in the training scenes.

\noindent\textbf{Evaluation.}
As for the learned policies, each randomization level is evaluated over 100 trials, and the standard deviation is taken over five groups of 20 trials.

\newcommand{\stagecell}[2]{\begin{tabular}[t]{@{}c@{}}\includegraphics[width=0.182\textwidth]{figures/supp_stages/#1.jpg}\\[-0.5pt]\parbox[t]{0.182\textwidth}{\centering #2}\end{tabular}}
\newcommand{\stagerow}[1]{\rotatebox{90}{\makebox[0.1365\textwidth][c]{\textbf{#1}}}}
\begin{figure*}[t]
  \centering
  \scriptsize
  \setlength{\tabcolsep}{1.5pt}
  \renewcommand{\arraystretch}{0.9}
  \begin{tabular}{@{}c@{\hspace{3pt}}ccccc@{}}
    \stagerow{Push Cart} &
      \stagecell{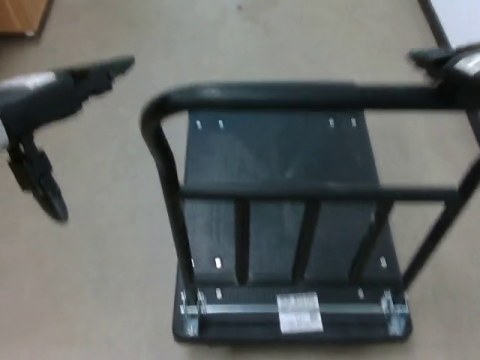}{(a) Walk to the cart} &
      \stagecell{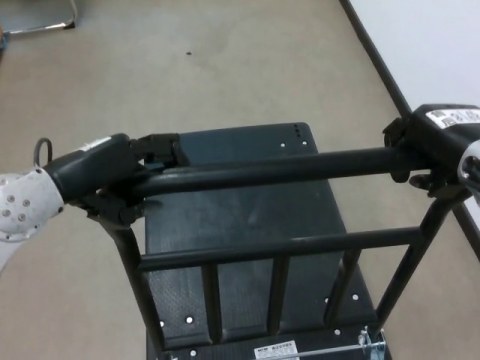}{(b) Grasp the handle} &
      \stagecell{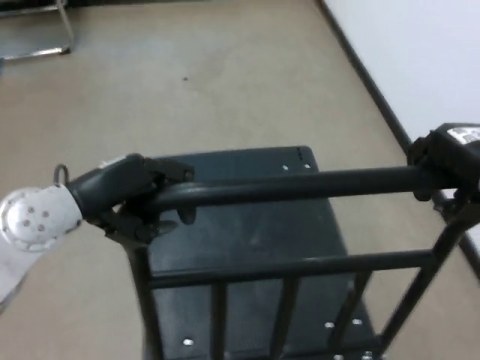}{(c) Start pushing the cart} &
      \stagecell{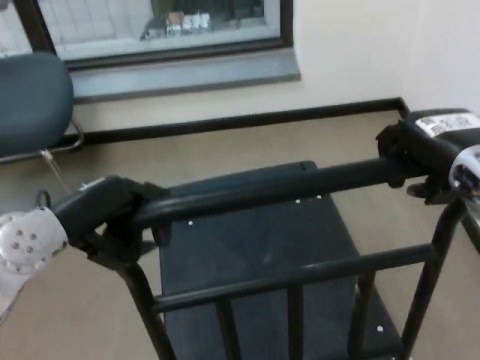}{(d) Push it to the target} &
      \stagecell{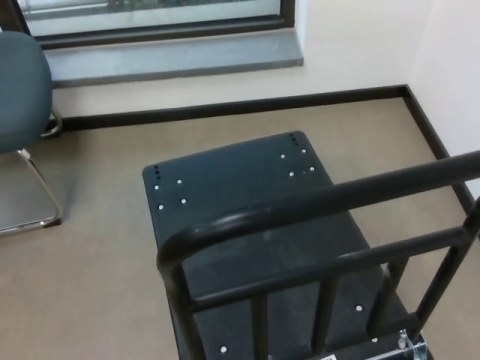}{(e) Release the handle} \\[2pt]
    \stagerow{Cabinet to Table} &
      \stagecell{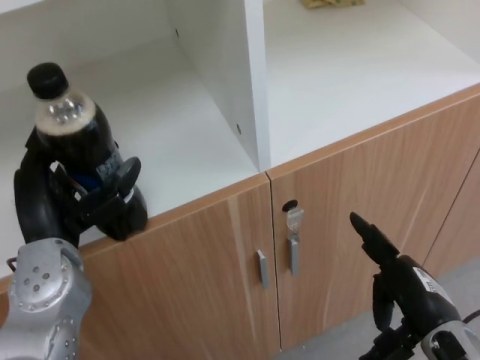}{(a) Grasp the bottle} &
      \stagecell{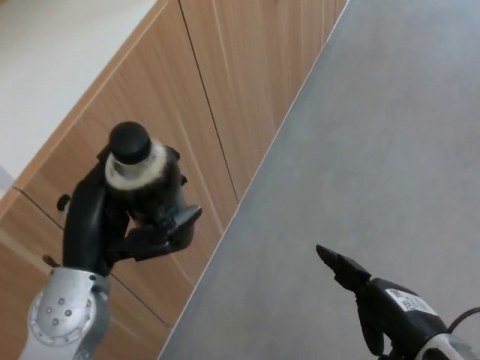}{(b) Take it out of the cabinet} &
      \stagecell{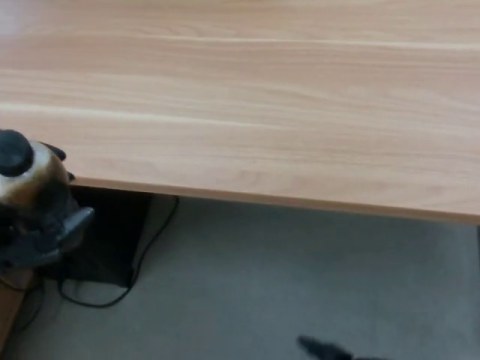}{(c) Turn toward the table} &
      \stagecell{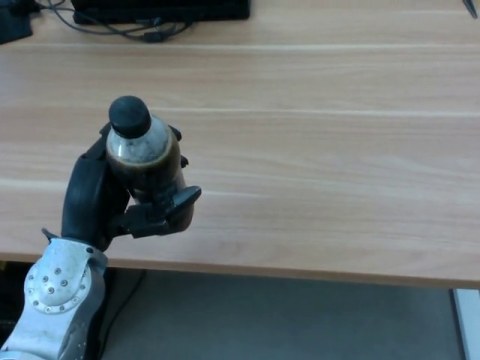}{(d) Walk to the table} &
      \stagecell{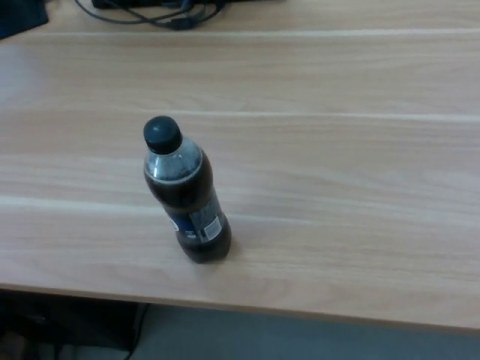}{(e) Place it on the table} \\[2pt]
    \stagerow{Throw Trash} &
      \stagecell{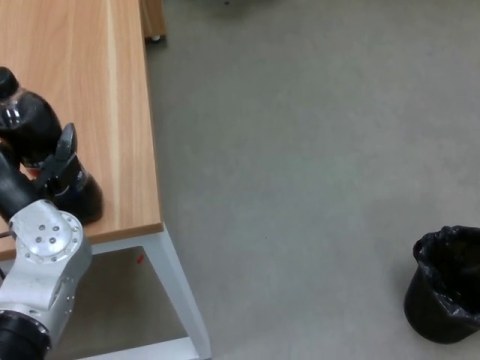}{(a) Grasp the trash} &
      \stagecell{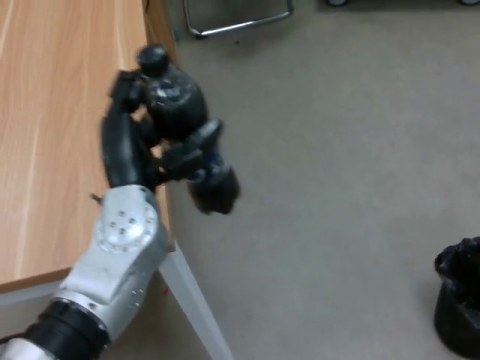}{(b) Lift it off the table} &
      \stagecell{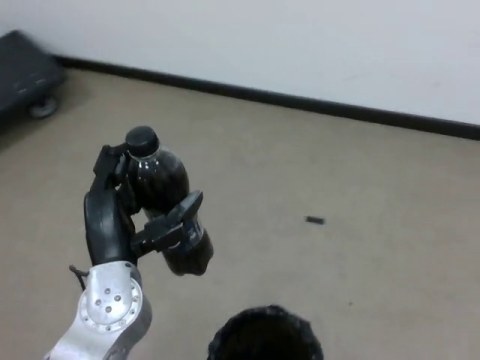}{(c) Turn toward the bin} &
      \stagecell{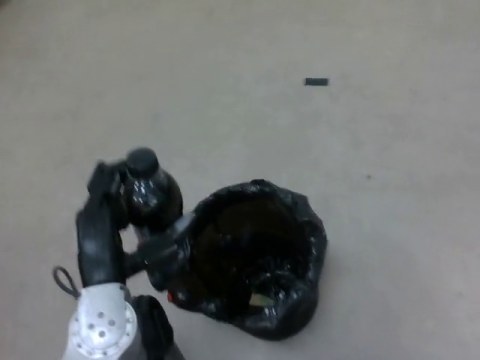}{(d) Kneel beside the bin} &
      \stagecell{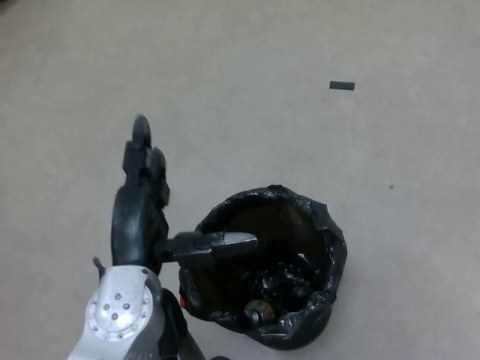}{(e) Drop it into the bin} \\[2pt]
    \stagerow{Carry Box} &
      \stagecell{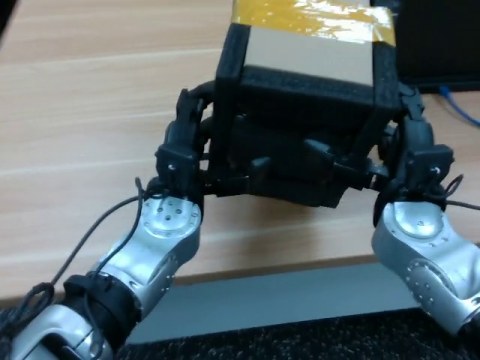}{(a) Grasp the box} &
      \stagecell{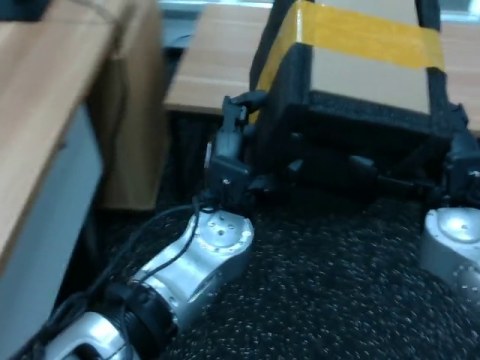}{(b) Lift it off the table} &
      \stagecell{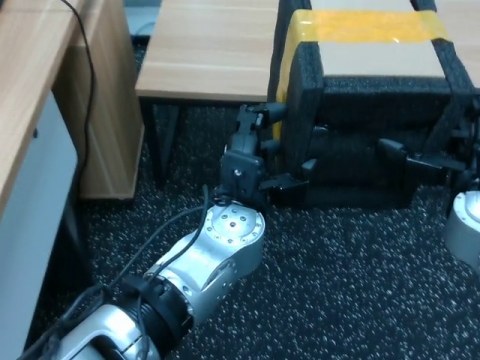}{(c) Turn toward the low table} &
      \stagecell{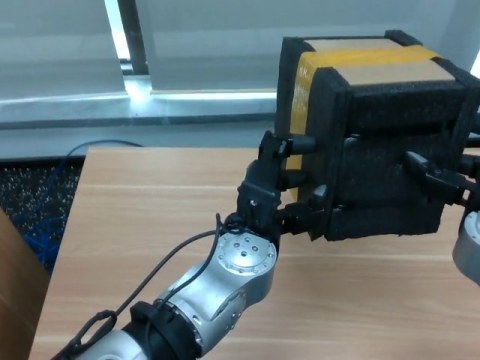}{(d) Walk to the low table} &
      \stagecell{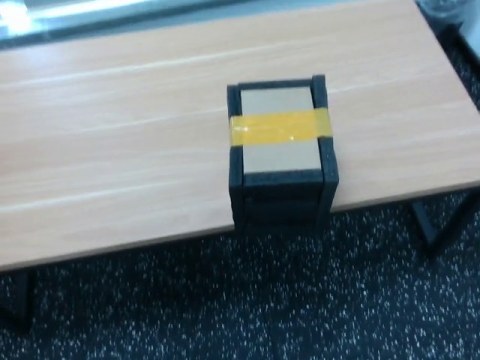}{(e) Kneel and place the box} \\[2pt]
    \stagerow{Wipe Table} &
      \stagecell{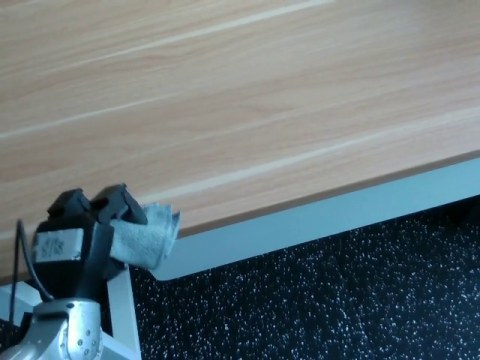}{(a) Grasp the cloth} &
      \stagecell{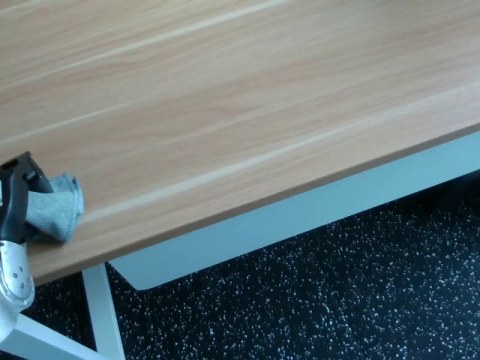}{(b) First wiping stroke} &
      \stagecell{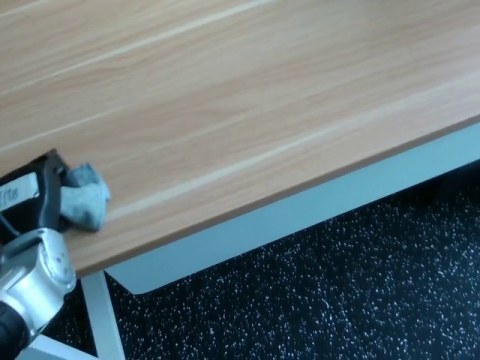}{(c) Second wiping stroke} &
      \stagecell{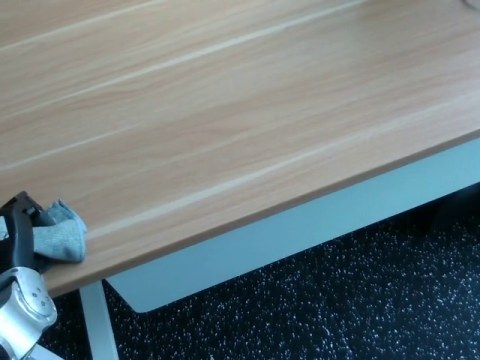}{(d) Third wiping stroke} &
      \stagecell{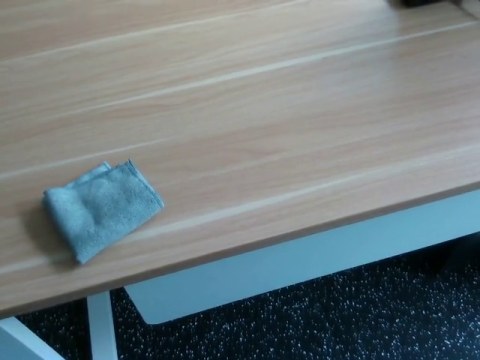}{(e) Put the cloth down} \\[2pt]
    \stagerow{Tidy Clothes} &
      \stagecell{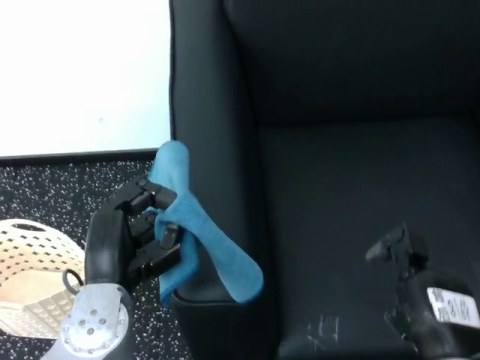}{(a) Pick up the clothes} &
      \stagecell{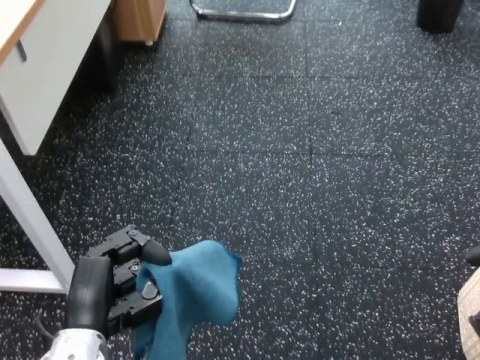}{(b) Turn toward the basket} &
      \stagecell{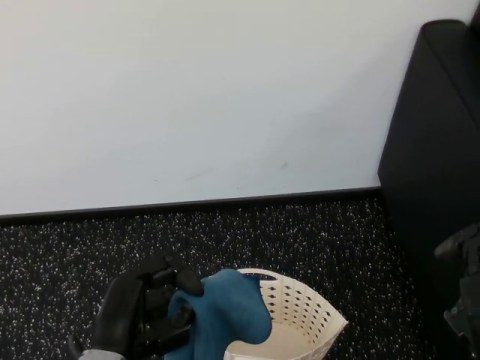}{(c) Walk to the basket} &
      \stagecell{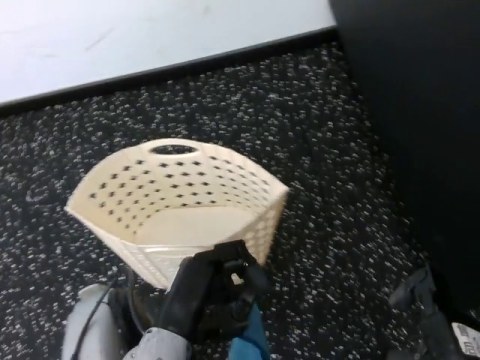}{(d) Kneel beside the basket} &
      \stagecell{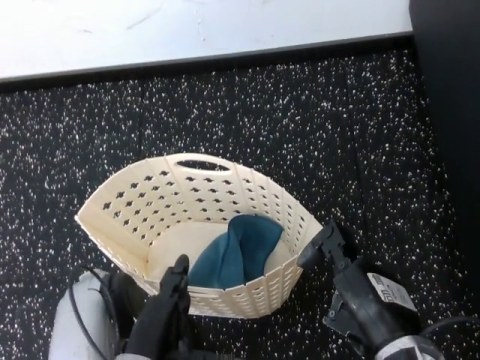}{(e) Put them in the basket} \\[2pt]
  \end{tabular}
  \caption{\textbf{Subtasks of the real-world tasks} on the ego view of one training demonstration per task.
  Each frame shows the moment a subtask is completed; each subtask earns 20\% of the progress score.}
  \label{fig:supp_stages}
\end{figure*}

\begin{table*}[t]
  \centering
  \caption{\textbf{Real-world progress scores of every run} (\%), as run~1\,/\,run~2\,/\,run~3 of 20 trials each; Table~2 of the main paper reports their mean and standard deviation.
  Each subtask is worth 20\%, so a score of 64 means that a trial completes 3.2 of the five subtasks on average.}
  \label{tab:supp_realruns}
  \footnotesize
  \setlength{\tabcolsep}{3pt}
  \begin{tabular*}{\textwidth}{@{\extracolsep{\fill}}lccccc@{}}
    \toprule
    \textbf{Task} & \textbf{Fast-WAM} & $\boldsymbol{\pi_{0.5}}$ & \textbf{GR00T N1.7} & $\boldsymbol{\Psi_0}$ & \textbf{Ours} \\
    \midrule
    \rowcolor{shade}
    \multicolumn{6}{c}{\textit{In-distribution}} \\
    Push Cart                & 44/40/46 & 26/24/26 & 58/58/52 & 32/30/38 & 64/64/68 \\
    Cabinet to Table         & 30/26/40 & 20/24/20 & 24/24/20 & 32/36/38 & 60/62/68 \\
    Throw Trash              & 76/80/82 & 84/80/82 & 80/80/80 & 80/78/80 & 92/92/86 \\
    Carry Box                & 82/80/82 & 64/64/60 & 84/86/82 & 60/58/54 & 96/94/94 \\
    Wipe Table               & 64/68/70 & 92/94/94 & 32/38/44 & 40/40/40 & 100/94/92 \\
    Tidy Clothes             & 26/24/30 & 34/36/36 & 40/42/38 & 16/16/24 & 48/52/48 \\
    \midrule
    \rowcolor{shade}
    \multicolumn{6}{c}{\textit{Generalization on Carry Box}} \\
    Background               & 74/76/78 & 48/50/52 & 78/84/76 & 48/50/54 & 92/90/90 \\
    Object color             & 62/64/60 & 46/48/50 & 40/40/40 & 46/48/54 & 80/80/78 \\
    Object shape             & 30/32/34 & 24/20/18 & 24/20/20 & 32/38/36 & 62/58/64 \\
    \bottomrule
  \end{tabular*}
\end{table*}
\section{Additional Real-World Experiments}
\label{sec:supp_real}
This section supplements the real-world experiments in Sec. 4.2 of the main paper. We first describe the hardware and data collection, followed by the evaluation protocol and progress-score computation. We then visualize real-world execution and the corresponding relation code, detail the baseline fine-tuning and generalization settings, and analyze representative failure cases.

\subsection{Hardware and Data Collection}
\label{sec:supp_hw}
\noindent\textbf{Robot.}
We use a Unitree G1 humanoid with two Dex3-1 three-fingered hands and a head-mounted RGB camera at a resolution of $224\times224$, with SONIC v1.1~\cite{luo2026sonic} as the whole-body controller.
Each action consists of a SONIC token that commands the whole-body controller and the joint targets of the two Dex3-1 hands (seven joints each).
Policies predict chunks of 16 actions, which the robot executes at 50\,Hz, and inference runs on a single RTX 4090 GPU (\cref{sec:supp_infer}).

\noindent\textbf{Data Collection.}
As shown in \cref{fig:supp_platform}, we collect 150 demonstrations per task through SONIC teleoperation, with the operator's whole-body motion captured by a PICO 4 Ultra headset, two controllers, and two motion trackers on the ankles.

\subsection{Evaluation Protocol and Progress Scores}
\label{sec:supp_tasks}
\noindent\textbf{Evaluation Protocol.}
For each task, we mark 20 distinct initial positions for the manipulated object and evaluate all methods at each position. We use matched initial configurations across methods and reset the environment after every trial.

\noindent\textbf{Progress Score.}
Each task comprises five equally weighted stages, and human evaluators assign each trial a progress score of \(20k\)\%, where \(k\) is the number of completed stages.
For each task, \cref{fig:supp_stages} illustrates these stages using egocentric keyframes, each paired with a textual description of the completed stage.

For each task and method, we conduct 60 trials in three runs of 20 trials each, with each run scored by its mean progress over the 20 trials.
Due to space constraints, Table~2 of the main paper reports only the mean scores and average standard deviations, while \cref{tab:supp_realruns} provides the three individual run scores for every task and method.

\subsection{Real-World Execution and Relation Code}
\label{sec:supp_realcode}
\cref{fig:supp_code_tidy} visualizes real-world execution and the corresponding evolution of relation code for Tidy Clothes, which combines grasping, locomotion, and kneeling.
Each row pairs an egocentric keyframe on the left with the full relation code on the right.
Arrows indicate current-to-next state transitions, and colored entries mark the slots whose next state differs from the current state.
The grasp of the left hand on the cloth persists through turning, walking, and kneeling, and is removed after placement, when the scene relation changes from \texttt{cloth held} to \texttt{cloth in basket}.
The posture slots describe the transition from walking to squatting and kneeling beside the basket, and the \texttt{\_next} slot of the right knee anticipates the floor support before the knee touches down.
These visualizations relate the observed task progression to changes in body posture, contact relations, and object states.

\definecolor{kfA}{HTML}{3C94DD}\definecolor{kfB}{HTML}{26936B}\definecolor{kfC}{HTML}{E88A17}\definecolor{kfD}{HTML}{A06CD5}\definecolor{kfE}{HTML}{D0607E}\definecolor{codegray}{HTML}{8A9097}
\newcommand{\codefont}{\fontfamily{lmtt}\fontseries{lc}\fontsize{7}{8.1}\selectfont\raggedright}
\newcommand{\kfimg}[5]{\begin{tabular}[c]{@{}c@{}}{\setlength{\fboxsep}{0pt}\setlength{\fboxrule}{1.4pt}\fcolorbox{#1}{white}{\includegraphics[width=0.17\textwidth]{figures/supp_stages/#2.jpg}}}\\[1pt]\parbox{0.17\textwidth}{\centering\scriptsize\textcolor{#1!80!black}{\textbf{#3}}\\\textcolor{codegray}{frame #4, #5\,s}}\end{tabular}}
\newcommand{\kfcode}[3]{{\setlength{\fboxsep}{4pt}\colorbox{#1!9}{\begin{minipage}[c]{0.305\textwidth}\codefont #2\end{minipage}\hspace{8pt}\begin{minipage}[c]{0.315\textwidth}\codefont #3\end{minipage}}}}
\begin{figure*}[t]
  \centering
  \setlength{\tabcolsep}{3pt}
  \begin{tabular}{@{}cl@{}}
    \kfimg{kfA}{tidy_clothes_a}{(a) Pick up the clothes}{280}{5.6} & \kfcode{kfA}{\textcolor{codegray}{\# current $\rightarrow$ next}\\def lower\_body():\\\hspace*{2.2ex}posture = stand $\rightarrow$ stand\\\hspace*{2.2ex}pelvis = touch(none, none) $\rightarrow$ touch(none, none)\\\hspace*{2.2ex}l\_knee = touch(none, none) $\rightarrow$ touch(none, none)\\\hspace*{2.2ex}r\_knee = touch(none, none) $\rightarrow$ touch(none, none)\\\hspace*{2.2ex}l\_foot = touch(floor, support) $\rightarrow$ touch(floor, support)\\\hspace*{2.2ex}r\_foot = touch(floor, support) $\rightarrow$ touch(floor, support)}{def upper\_body():\\\hspace*{2.2ex}torso = touch(none, none) $\rightarrow$ touch(none, none)\\\hspace*{2.2ex}head = touch(none, none) $\rightarrow$ touch(none, none)\\\hspace*{2.2ex}l\_shoulder = touch(none, none) $\rightarrow$ touch(none, none)\\\hspace*{2.2ex}r\_shoulder = touch(none, none) $\rightarrow$ touch(none, none)\\\hspace*{2.2ex}l\_elbow = touch(none, none) $\rightarrow$ touch(none, none)\\\hspace*{2.2ex}r\_elbow = touch(none, none) $\rightarrow$ touch(none, none)\\\hspace*{2.2ex}l\_hand = touch(cloth, grasp) $\rightarrow$ touch(cloth, grasp)\\\hspace*{2.2ex}r\_hand = touch(none, none) $\rightarrow$ touch(none, none)\\scene: cloth held none; none none none} \\[3pt]
    \kfimg{kfB}{tidy_clothes_b}{(b) Turn toward the basket}{430}{8.6} & \kfcode{kfB}{\textcolor{codegray}{\# current $\rightarrow$ next}\\def lower\_body():\\\textcolor{kfB!80!black}{\hspace*{2.2ex}posture = stand $\rightarrow$ walk}\\\hspace*{2.2ex}pelvis = touch(none, none) $\rightarrow$ touch(none, none)\\\hspace*{2.2ex}l\_knee = touch(none, none) $\rightarrow$ touch(none, none)\\\hspace*{2.2ex}r\_knee = touch(none, none) $\rightarrow$ touch(none, none)\\\hspace*{2.2ex}l\_foot = touch(floor, support) $\rightarrow$ touch(floor, support)\\\hspace*{2.2ex}r\_foot = touch(floor, support) $\rightarrow$ touch(floor, support)}{def upper\_body():\\\hspace*{2.2ex}torso = touch(none, none) $\rightarrow$ touch(none, none)\\\hspace*{2.2ex}head = touch(none, none) $\rightarrow$ touch(none, none)\\\hspace*{2.2ex}l\_shoulder = touch(none, none) $\rightarrow$ touch(none, none)\\\hspace*{2.2ex}r\_shoulder = touch(none, none) $\rightarrow$ touch(none, none)\\\hspace*{2.2ex}l\_elbow = touch(none, none) $\rightarrow$ touch(none, none)\\\hspace*{2.2ex}r\_elbow = touch(none, none) $\rightarrow$ touch(none, none)\\\hspace*{2.2ex}l\_hand = touch(cloth, grasp) $\rightarrow$ touch(cloth, grasp)\\\hspace*{2.2ex}r\_hand = touch(none, none) $\rightarrow$ touch(none, none)\\scene: cloth held none; none none none} \\[3pt]
    \kfimg{kfC}{tidy_clothes_c}{(c) Walk to the basket}{750}{15.0} & \kfcode{kfC}{\textcolor{codegray}{\# current $\rightarrow$ next}\\def lower\_body():\\\textcolor{kfC!80!black}{\hspace*{2.2ex}posture = walk $\rightarrow$ stand}\\\hspace*{2.2ex}pelvis = touch(none, none) $\rightarrow$ touch(none, none)\\\hspace*{2.2ex}l\_knee = touch(none, none) $\rightarrow$ touch(none, none)\\\hspace*{2.2ex}r\_knee = touch(none, none) $\rightarrow$ touch(none, none)\\\hspace*{2.2ex}l\_foot = touch(floor, support) $\rightarrow$ touch(floor, support)\\\hspace*{2.2ex}r\_foot = touch(floor, support) $\rightarrow$ touch(floor, support)}{def upper\_body():\\\hspace*{2.2ex}torso = touch(none, none) $\rightarrow$ touch(none, none)\\\hspace*{2.2ex}head = touch(none, none) $\rightarrow$ touch(none, none)\\\hspace*{2.2ex}l\_shoulder = touch(none, none) $\rightarrow$ touch(none, none)\\\hspace*{2.2ex}r\_shoulder = touch(none, none) $\rightarrow$ touch(none, none)\\\hspace*{2.2ex}l\_elbow = touch(none, none) $\rightarrow$ touch(none, none)\\\hspace*{2.2ex}r\_elbow = touch(none, none) $\rightarrow$ touch(none, none)\\\hspace*{2.2ex}l\_hand = touch(cloth, grasp) $\rightarrow$ touch(cloth, grasp)\\\hspace*{2.2ex}r\_hand = touch(none, none) $\rightarrow$ touch(none, none)\\scene: cloth held none; none none none} \\[3pt]
    \kfimg{kfD}{tidy_clothes_d}{(d) Kneel beside the basket}{990}{19.8} & \kfcode{kfD}{\textcolor{codegray}{\# current $\rightarrow$ next}\\def lower\_body():\\\textcolor{kfD!80!black}{\hspace*{2.2ex}posture = squat $\rightarrow$ kneeling}\\\hspace*{2.2ex}pelvis = touch(none, none) $\rightarrow$ touch(none, none)\\\hspace*{2.2ex}l\_knee = touch(none, none) $\rightarrow$ touch(none, none)\\\textcolor{kfD!80!black}{\hspace*{2.2ex}r\_knee = touch(none, none) $\rightarrow$ touch(floor, support)}\\\hspace*{2.2ex}l\_foot = touch(floor, support) $\rightarrow$ touch(floor, support)\\\hspace*{2.2ex}r\_foot = touch(floor, support) $\rightarrow$ touch(floor, support)}{def upper\_body():\\\hspace*{2.2ex}torso = touch(none, none) $\rightarrow$ touch(none, none)\\\hspace*{2.2ex}head = touch(none, none) $\rightarrow$ touch(none, none)\\\hspace*{2.2ex}l\_shoulder = touch(none, none) $\rightarrow$ touch(none, none)\\\hspace*{2.2ex}r\_shoulder = touch(none, none) $\rightarrow$ touch(none, none)\\\hspace*{2.2ex}l\_elbow = touch(none, none) $\rightarrow$ touch(none, none)\\\hspace*{2.2ex}r\_elbow = touch(none, none) $\rightarrow$ touch(none, none)\\\textcolor{kfD!80!black}{\hspace*{2.2ex}l\_hand = touch(cloth, grasp) $\rightarrow$ touch(none, none)}\\\hspace*{2.2ex}r\_hand = touch(none, none) $\rightarrow$ touch(none, none)\\scene: cloth held none; none none none} \\[3pt]
    \kfimg{kfE}{tidy_clothes_e}{(e) Put them in the basket}{1180}{23.6} & \kfcode{kfE}{\textcolor{codegray}{\# current $\rightarrow$ next}\\def lower\_body():\\\textcolor{kfE!80!black}{\hspace*{2.2ex}posture = kneeling $\rightarrow$ squat}\\\hspace*{2.2ex}pelvis = touch(none, none) $\rightarrow$ touch(none, none)\\\hspace*{2.2ex}l\_knee = touch(none, none) $\rightarrow$ touch(none, none)\\\textcolor{kfE!80!black}{\hspace*{2.2ex}r\_knee = touch(floor, support) $\rightarrow$ touch(none, none)}\\\hspace*{2.2ex}l\_foot = touch(floor, support) $\rightarrow$ touch(floor, support)\\\hspace*{2.2ex}r\_foot = touch(floor, support) $\rightarrow$ touch(floor, support)}{def upper\_body():\\\hspace*{2.2ex}torso = touch(none, none) $\rightarrow$ touch(none, none)\\\hspace*{2.2ex}head = touch(none, none) $\rightarrow$ touch(none, none)\\\hspace*{2.2ex}l\_shoulder = touch(none, none) $\rightarrow$ touch(none, none)\\\hspace*{2.2ex}r\_shoulder = touch(none, none) $\rightarrow$ touch(none, none)\\\hspace*{2.2ex}l\_elbow = touch(none, none) $\rightarrow$ touch(none, none)\\\hspace*{2.2ex}r\_elbow = touch(none, none) $\rightarrow$ touch(none, none)\\\hspace*{2.2ex}l\_hand = touch(none, none) $\rightarrow$ touch(none, none)\\\hspace*{2.2ex}r\_hand = touch(none, none) $\rightarrow$ touch(none, none)\\scene: cloth in basket; none none none} \\[3pt]
  \end{tabular}
  \caption{\textbf{Keyframes and relation code of Tidy Clothes.} Each keyframe of \cref{fig:supp_stages} with the full annotated relation code at that frame, in the format of Fig.~3 of the main paper. Lines whose next state differs from the current state are drawn in the color of the keyframe.}
  \label{fig:supp_code_tidy}
\end{figure*}

\subsection{Evaluation Protocol and Generalization}
\label{sec:supp_realeval}
\noindent\textbf{Evaluation Protocol.}
The baselines $\pi_{0.5}$~\cite{black2025pi05}, GR00T N1.7~\cite{nvidia2026gr00tn17}, $\Psi_0$~\cite{wei2026psi0}, and Fast-WAM~\cite{yuan2026fastwam} are fine-tuned on the same 150 demonstrations per task with the same action space, each with the full fine-tuning recipe of its original paper.
Every method is evaluated in three runs of 20 trials for each task and each generalization condition.

\noindent\textbf{Generalization.}
The generalization conditions reuse the Carry Box policies of all methods without further fine-tuning.
Each variation changes one factor while the remaining conditions are kept unchanged, and all methods are tested on the same configurations.
\emph{Background} replaces the original background visible through the window with a living-room scene, \emph{Object color} replaces the box with boxes of different colors, and \emph{Object shape} replaces the box with dolls.

\subsection{Failure Analysis}
\label{sec:supp_fail}

\cref{fig:supp_fail} shows the representative failures of \ours, recorded by an external camera.
They illustrate the challenges that remain despite the overall gains.

\noindent\textit{1) Placement at an Edge.}
In Carry Box, the robot grasps the box, turns, walks, and kneels, completing the first four subtasks, but it sets the box down with only part of its base on the low table, and the box tips over onto the floor.
The earlier skills succeed, which suggests that the failure comes from the release position: after a long whole-body sequence, a small offset between the kneeling position and the table decides whether the base is supported.

\noindent\textit{2) Release over the Rim.}
In Tidy Clothes, the robot carries the clothes to the basket and kneels, but releases them above the rim, and they land beside the basket. Lowering the hand into the basket before release could reduce the risk of the clothes falling outside.

Although our relation code captures body--environment relationships and facilitates reasoning about state transitions in long-horizon tasks, it does not explicitly encode spatial information.
We plan to incorporate spatial cues, including object--surface alignment and support geometry, in future work.

\newcommand{\failcell}[2]{\begin{tabular}[t]{@{}c@{}}\includegraphics[width=0.17\textwidth]{figures/supp_fail/#1.jpg}\\[-0.5pt]\parbox[t]{0.17\textwidth}{\centering #2}\end{tabular}}
\newcommand{\failrow}[1]{\rotatebox{90}{\makebox[0.2267\textwidth][c]{\textbf{#1}}}}
\begin{figure*}[t]
  \centering
  \scriptsize
  \setlength{\tabcolsep}{1.5pt}
  \renewcommand{\arraystretch}{0.9}
  \begin{tabular}{@{}c@{\hspace{3pt}}cccc@{}}
    \failrow{Carry Box} &
      \failcell{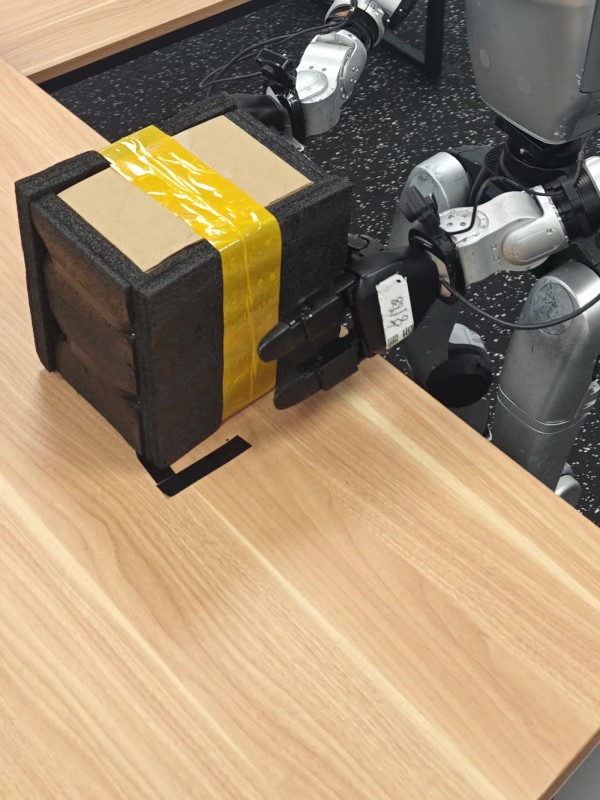}{(1) Grasp the box} &
      \failcell{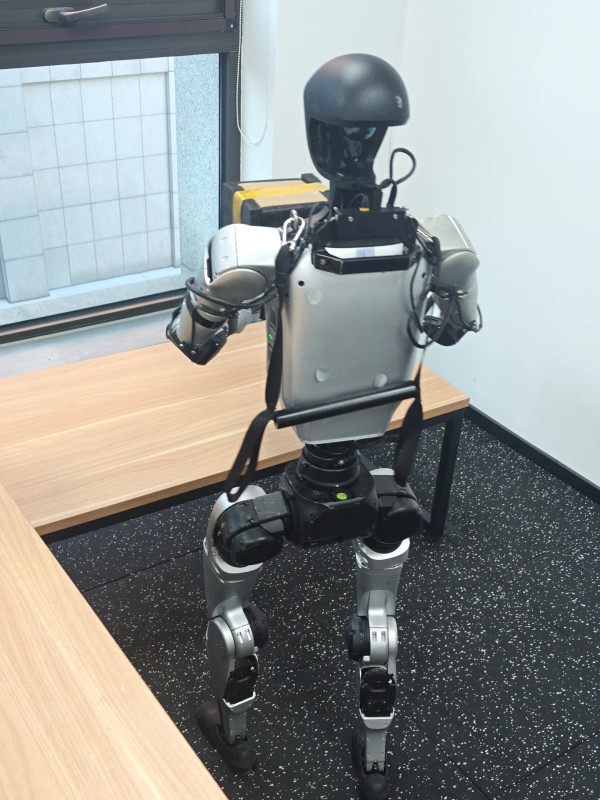}{(2) Turn and walk} &
      \failcell{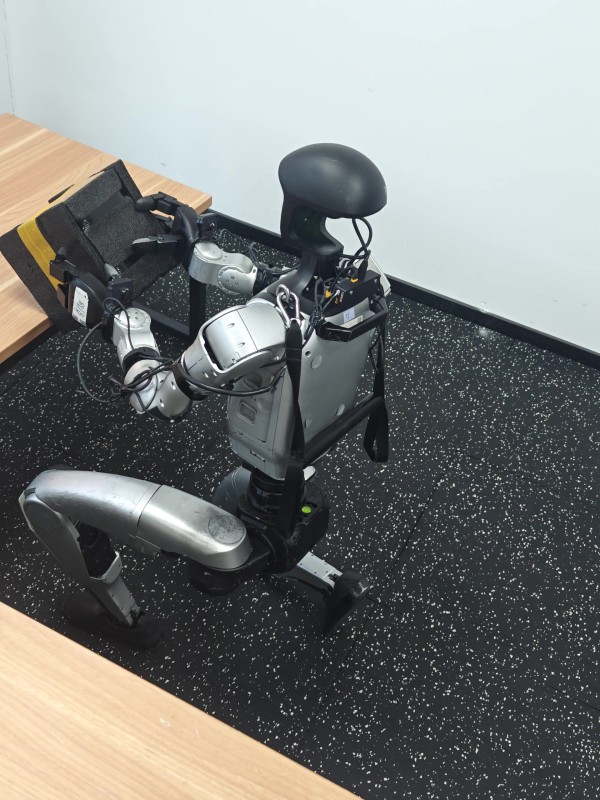}{(3) Kneel and place} &
      \failcell{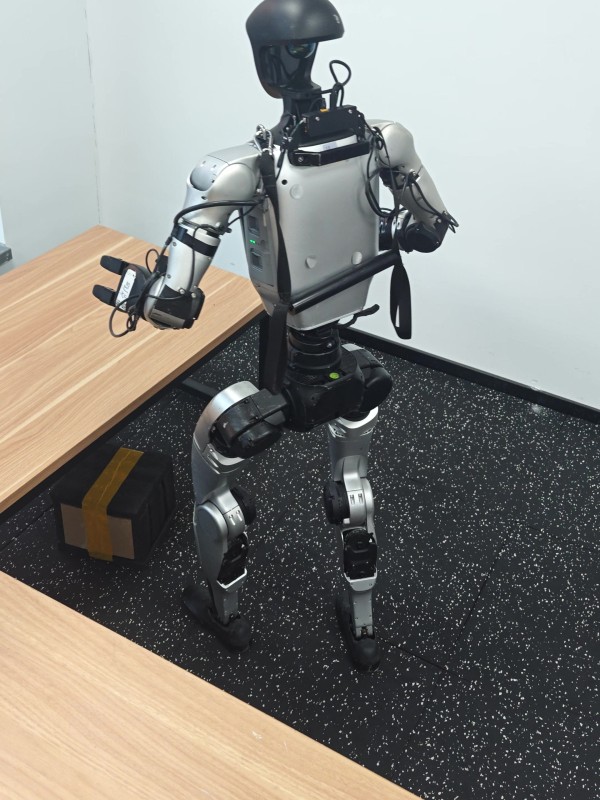}{(4) The box falls off} \\[2pt]
    \failrow{Tidy Clothes} &
      \failcell{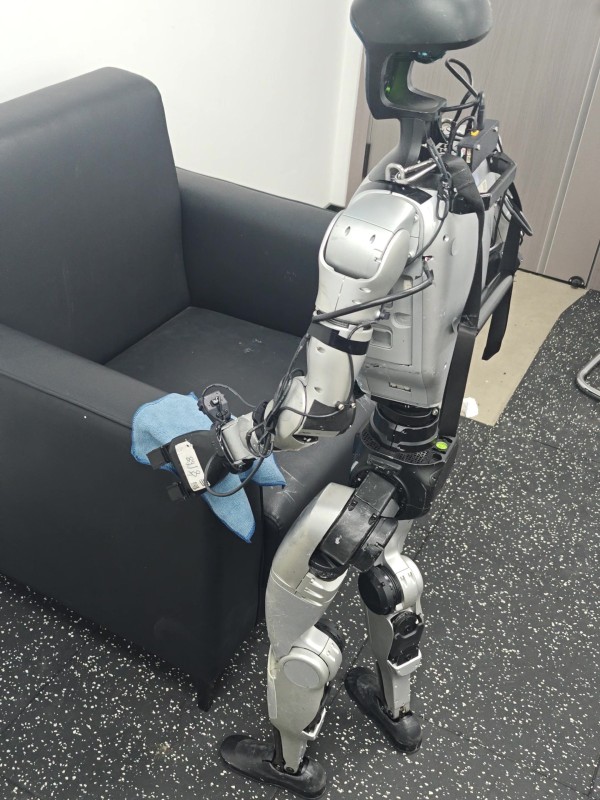}{(1) Pick up the clothes} &
      \failcell{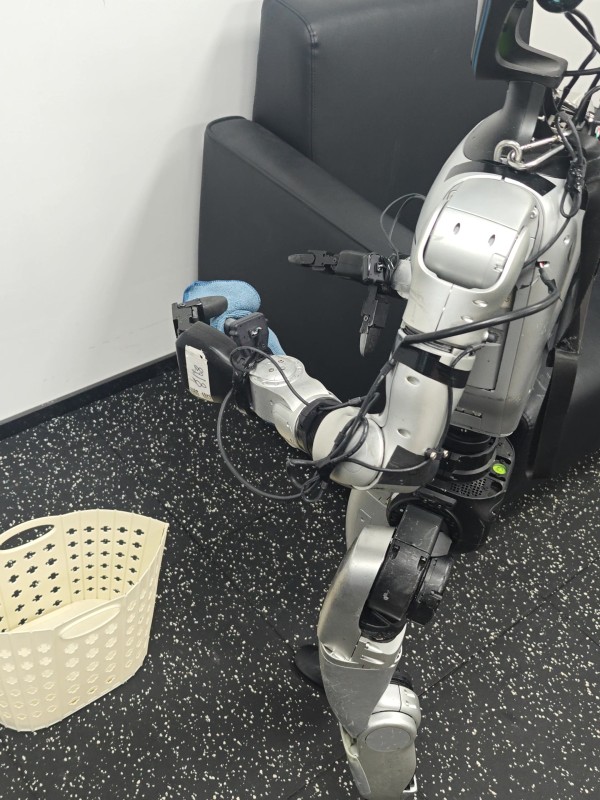}{(2) Walk to the basket} &
      \failcell{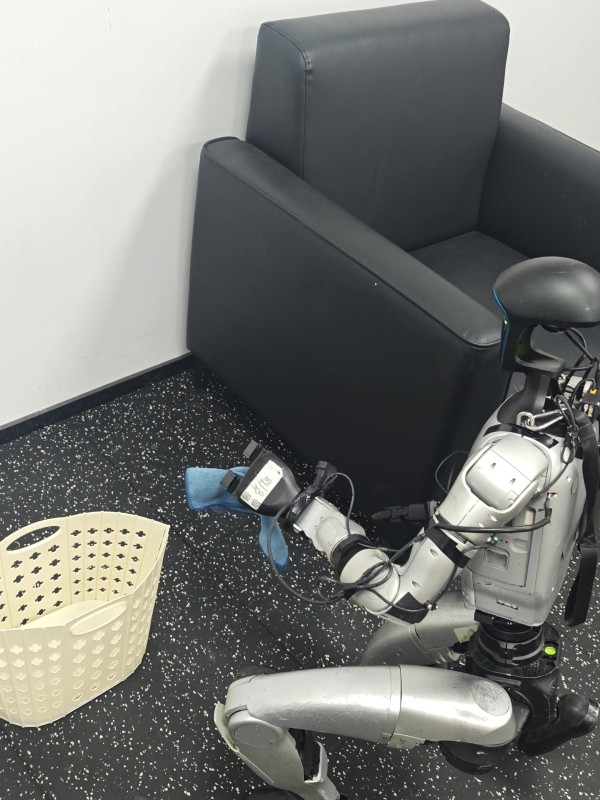}{(3) Kneel and release} &
      \failcell{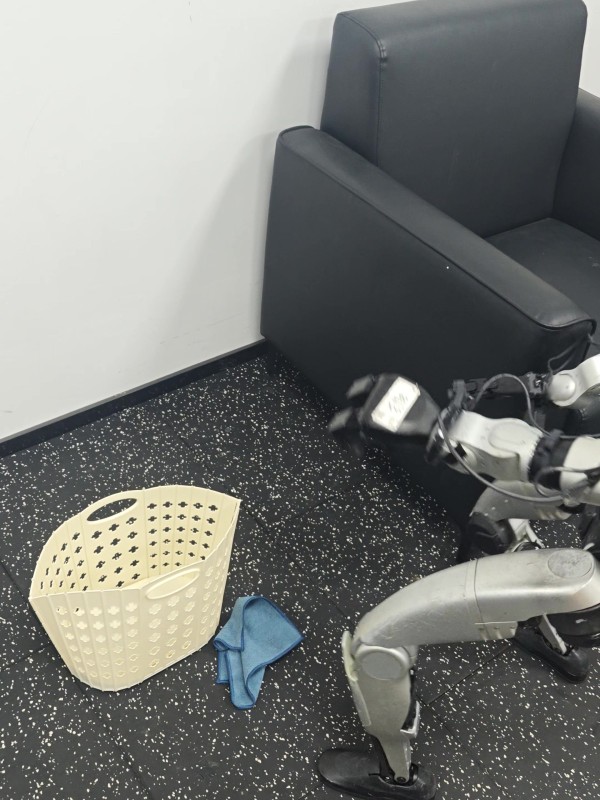}{(4) Clothes miss the basket} \\[2pt]
  \end{tabular}
  \caption{\textbf{Failure cases of \ours on the real robot.} Each row shows one failure, recorded by an external camera. Frames are ordered from left to right by execution progress.}
  \label{fig:supp_fail}
\end{figure*}

\section{Additional Ablation Studies}
\label{sec:supp_ablation}
This section extends the ablation studies in Sec.~4.3 of the main paper.
\cref{sec:supp_ablsettings} provides implementation details and reports standard deviations across runs for the real-world ablations.
We then present additional experiments examining skeletal view selection (\cref{sec:supp_views}), the number of skeletal keypoints (\cref{sec:supp_nkp}), relation-code slot prediction and entry ordering (\cref{sec:supp_ablcode}), and the contribution of humanoid pretraining (\cref{sec:supp_ablmore}).

\subsection{Settings for the Ablations in the Main Paper}
\label{sec:supp_ablsettings}
All ablation variants in Table~3 of the main paper are initialized from the same \ours checkpoint, pretrained with ego- and back-view skeletal maps containing 21 keypoints.
The ablation changes are introduced only during fine-tuning, and all variants follow \ours's fine-tuning and evaluation protocols (\cref{sec:supp_train,sec:supp_sim,sec:supp_real}).
Below, we provide additional implementation details.

\noindent\textbf{World Prediction and Body Representation.}
\emph{w/o world model} (\ding{172}) removes the world expert; the coding expert uses its Qwen backbone alone, and the action expert attends only to coding features.
\emph{$+$ world model (RGB)} (\ding{173}) restores the world expert with future RGB prediction, without skeletal-map prediction.
\emph{$+$ skeletal maps (no torque)} (\ding{174}) additionally predicts ego- and back-view skeletal maps with all bones rendered gray, as for data without torque readings.
\emph{$+$ torque coloring} (\ding{175}) encodes normalized joint-torque magnitudes in the bone colors, yielding the full \ours model.
\emph{No future prediction} (\ding{176}) follows Fast-WAM~\cite{yuan2026fastwam}: the world expert retains its prediction loss during training, but supplies the coding and action experts with features from a single forward pass over clean current-observation latents, without future latents.
\emph{Scalar pose \& torque} (\ding{177}) replaces skeletal-map prediction with future pose and torque vectors, using a pose representation similar to that of WholeBodyWAM~\cite{zhang2026wholebodywam}.
Inspired by Cosmos Policy~\cite{kim2026cosmos}, each vector is rescaled to $[-1,1]$ and repeated to fill a latent frame, which is predicted with the same flow-matching loss.
\emph{SMPL-24 proxy} (\ding{178}) maps a 24-joint SMPL-style skeleton onto the G1 bodies, whereas \emph{44 full-link tree} (\ding{179}) uses the G1's complete 44-link kinematic tree.

\noindent\textbf{Relation-Code Components and Format.}
\emph{w/o relation code} (\ding{172}) removes the coding expert, so the action expert attends only to world features.
\emph{$+$ posture} (\ding{173}) restores the coding expert with only the two current- and next-posture slots.
\emph{$+$ scene relations} (\ding{174}) adds six slots for two subject--relation--object triplets describing the current scene.
\emph{$+$ body contacts} (\ding{175}) adds 52 slots specifying the contacted entity and interaction mode for the current and next contact episodes of each of 13 body parts, completing \ours's 60-slot template.
\emph{Natural-language relations} (\ding{176}) replaces the template with descriptions of the same relations, generated autoregressively rather than through parallel slot prediction.

\noindent\textbf{Real-World Ablations.}
We evaluate the removal of skeletal-map prediction, relation code, and the world expert on Carry Box, using the same 150 demonstrations per variant and three runs of 20 trials.
Removing skeletal-map prediction retains the RGB world expert and corresponds to \emph{$+$ world model (RGB)} above.
\cref{tab:supp_ablreal} reports the mean progress scores of the ablations in Sec.~4.3, showing decreases of 13.4--30.0 percentage points relative to \ours.
The table also reports the standard deviations across three runs, which do not exceed 3.1 percentage points for any variant.

\begin{table}[h]
  \centering
  \caption{\textbf{Real-world ablations on Carry Box.}
  Progress scores (\%), mean $\pm$ std over three runs of 20 trials. $\Delta$ denotes the difference from \ours in percentage points.}
  \label{tab:supp_ablreal}
  \footnotesize
  \setlength{\tabcolsep}{3pt}
  \begin{tabular*}{\columnwidth}{@{\extracolsep{\fill}}lcc@{}}
    \toprule
    \textbf{Variant} & \textbf{Score} & $\boldsymbol{\Delta}$ \\
    \midrule
    \ours                  & 94.7$\pm$1.2 & -- \\
    w/o skeletal maps      & 81.3$\pm$1.2 & $-$13.4 \\
    w/o relation code      & 80.7$\pm$1.2 & $-$14.0 \\
    w/o world model        & 64.7$\pm$3.1 & $-$30.0 \\
    \bottomrule
  \end{tabular*}
\end{table}

\subsection{Effect of Skeletal View Selection}
\label{sec:supp_views}
\noindent\textbf{Experimental Setup.}
\ours renders the skeleton from an ego view, looking downward from the head toward the feet, and a back view, looking forward from behind the pelvis.
We replace each view with its opposite.
The \emph{front view} is obtained by rotating the back-view camera's orientation by $180^\circ$ around the vertical axis through the pelvis.
The camera is thus positioned 0.85\,m in front of the pelvis and 0.90\,m above the ground, facing the robot with a $12^\circ$ downward pitch.
For the \emph{foot view}, the camera is placed on the ground directly below the pelvis and points toward the head keypoint in each frame.
Its pitch adjusts to the robot's posture, while its yaw follows that of the pelvis.
The camera tracks the pelvis rather than an individual foot, avoiding oscillations caused by leg swing during walking.
Both use the $110^\circ$ field of view of \cref{sec:supp_kp}, and each new view takes the stream and view embedding of the view it replaces.
These experiments follow the settings of the \emph{Skeletal views and integration} ablations in Table~3 of the main paper.
We vary only the virtual viewpoints used for skeletal-map prediction, retaining egocentric RGB video prediction, relation-code generation, and action generation.
Here, \emph{ego} denotes the skeletal view rendered by a virtual camera at the robot's head, looking downward toward its body and feet.

\noindent\textbf{Results and Analysis.}
\cref{tab:supp_views} compares the different skeletal-view configurations.
All tested skeletal-view configurations outperform the baseline without skeletal maps, which achieves 86.6\% overall success.
Among the alternative pairs, ego $+$ front achieves 93.1\%, while foot $+$ back and foot $+$ front achieve 88.8\% and 88.4\%, respectively.
Although these pairs benefit from skeletal supervision, they remain below the 96.7\% achieved by ego $+$ back.
These results empirically support the head and back virtual views as the most effective pair among the configurations evaluated.

\begin{table}[h]
  \centering
  \caption{\textbf{Skeletal views on SIMPLE.}
  Success rates (\%) averaged over the six tasks; $\Delta$ denotes the difference in Overall from \ours, in percentage points.
  The listed views refer to skeletal-map streams; all configurations retain RGB video prediction, relation-code generation, and action generation.}
  \label{tab:supp_views}
  \footnotesize
  \setlength{\tabcolsep}{3pt}
  \begin{tabular*}{\columnwidth}{@{\extracolsep{\fill}}lccccc@{}}
    \toprule
    \textbf{Views} & \textbf{L0} & \textbf{L1} & \textbf{L2} & \textbf{Overall} & $\boldsymbol{\Delta}$ \\
    \midrule
    Ego $+$ back (\ours)    & 98.7 & 97.7 & 93.8 & 96.7 & -- \\
    w/o skeletal maps & 87.8 & 90.3 & 81.7 & 86.6 & $-$10.1 \\
    Ego only                & 92.5 & 89.0 & 82.3 & 87.9 & $-$8.8 \\
    Back only               & 91.3 & 89.8 & 82.3 & 87.8 & $-$8.9 \\
    \midrule
    Ego $+$ front           & 97.8 & 92.7 & 88.8 & 93.1 & $-$3.6 \\
    Foot $+$ back           & 89.5 & 91.0 & 85.8 & 88.8 & $-$7.9 \\
    Foot $+$ front          & 91.8 & 86.7 & 86.8 & 88.4 & $-$8.3 \\
    \bottomrule
  \end{tabular*}
\end{table}

\subsection{Effect of the Number of Skeletal Keypoints}
\label{sec:supp_nkp}
Following the view-selection experiments, we fix the ego and back views and examine how the number of skeletal keypoints affects downstream performance.

\noindent\textbf{Experimental Setup.}
We reduce the 21 keypoints of \cref{tab:supp_kp} to 16, 11, and 6, each chosen from the full skeleton.
The 16-keypoint skeleton removes the hand tips, the thumbs, and the torso, so that each hand ends at the wrist and the head and shoulders attach directly to the pelvis.
The 11-keypoint skeleton keeps the pelvis, torso, head, elbows, wrists, knees, and ankles (10 bones); without the shoulders and hips, the elbows attach to the torso and the knees to the pelvis.
The 6-keypoint skeleton keeps the pelvis, the head, the wrists, and the ankles, with five bones radiating from the pelvis.
Each remaining keypoint is connected to its nearest remaining ancestor in the kinematic tree.
A merged bone is colored by the largest normalized torque $c_j$ along the original path it replaces, and a removed end branch (hand tip, thumb, or toe) is merged into the last remaining bone on its side, so all 43 joints still color some bone, only at a coarser location.
The two views, the rendering, and the relation code, with all 13 body parts, are unchanged.

\noindent\textbf{Results and Analysis.}
\cref{tab:supp_nkp} reports the results.
Reducing the skeleton to 16 keypoints lowers the overall success rate by 1.5 percentage points (95.2\%), whereas 11 and 6 keypoints reduce it by 7.3 and 8.8 points (89.4\% and 87.9\%).
The complete 44-link tree in Table~3 of the main paper also reduces it, to 90.6\%.
These results show that removing the end branches costs little, while removing major joints or rendering every link lowers success, so the 21-keypoint skeleton balances body coverage against a compact representation.

\begin{table}[h]
  \centering
  \caption{\textbf{Number of skeletal keypoints on SIMPLE.}
  Success rates (\%) averaged over the six tasks; $\Delta$ denotes the difference in Overall from \ours, in percentage points.}
  \label{tab:supp_nkp}
  \footnotesize
  \setlength{\tabcolsep}{3pt}
  \begin{tabular*}{\columnwidth}{@{\extracolsep{\fill}}lccccc@{}}
    \toprule
    \textbf{Keypoints} & \textbf{L0} & \textbf{L1} & \textbf{L2} & \textbf{Overall} & $\boldsymbol{\Delta}$ \\
    \midrule
    21 (\ours)   & 98.7 & 97.7 & 93.8 & 96.7 & -- \\
    16           & 97.2 & 97.3 & 91.2 & 95.2 & $-$1.5 \\
    11           & 93.8 & 89.5 & 84.8 & 89.4 & $-$7.3 \\
    6            & 91.0 & 86.2 & 86.7 & 87.9 & $-$8.8 \\
    \bottomrule
  \end{tabular*}
\end{table}

\subsection{Effect of Relation-Code Slot Prediction and Entry Ordering}
\label{sec:supp_ablcode}
We next turn from skeletal representations to relation code, examining how slot prediction and entry ordering affect downstream performance.

\noindent\textbf{Experimental Setup.}
We evaluate two variants introduced in Sec.~4.3 of the main paper.
\emph{Structure without slot values} processes the image, instruction, and complete relation-code template, with all 60 value slots masked, in a single forward pass of the coding expert. The action expert attends to the resulting features. This variant jointly removes slot prediction, the code loss, and the second coding pass that re-encodes the filled template.
\emph{Shuffled relations} randomly reorders body-part entries within the lower-body and upper-body groups. For example, the right-hand entry may appear before the right-elbow entry. Each entry retains its original body-part identity and relation annotations, so only the ordering changes. The same shuffled entry order is used during training and evaluation and shared across both coding-expert passes. Slot prediction and the code loss are retained.
This variant evaluates the contribution of consistent entry ordering while preserving the semantic content of the relation code.

\noindent\textbf{Results and Analysis.}
\cref{tab:supp_ablcode} reports the results.
Structure without slot values reaches 89.3\%, 7.4 percentage points below \ours and 2.7 points above removing the relation code (86.6\%, Table~3 of the main paper).
Shuffled relations reach 89.9\%, 6.8 points below \ours, although every entry keeps its body part, object, and mode.
These results suggest that the full slot-prediction pipeline and a consistent ordering of code entries based on the body's kinematic structure help the action expert use relational information more effectively.

\begin{table}[h]
  \centering
  \caption{\textbf{Relation-code structure on SIMPLE.}
  Success rates (\%) averaged over the six tasks; $\Delta$ denotes the difference in Overall from \ours, in percentage points.}
  \label{tab:supp_ablcode}
  \footnotesize
  \setlength{\tabcolsep}{3pt}
  \begin{tabular*}{\columnwidth}{@{\extracolsep{\fill}}lccccc@{}}
    \toprule
    \textbf{Variant} & \textbf{L0} & \textbf{L1} & \textbf{L2} & \textbf{Overall} & $\boldsymbol{\Delta}$ \\
    \midrule
    \ours                           & 98.7 & 97.7 & 93.8 & 96.7 & -- \\
    Structure without slot values   & 92.3 & 91.5 & 84.0 & 89.3 & $-$7.4 \\
    Shuffled relations              & 94.0 & 86.7 & 89.0 & 89.9 & $-$6.8 \\
    \bottomrule
  \end{tabular*}
\end{table}

\subsection{Effect of Humanoid Data Pretraining}
\label{sec:supp_ablmore}
To evaluate the contribution of humanoid pretraining, we omit pretraining on the 796-hour humanoid dataset and proceed directly to downstream fine-tuning from the original pretrained backbone checkpoints. All other model, fine-tuning, and evaluation settings remain unchanged.
Without humanoid pretraining, the overall success rate decreases from 96.7\% to 93.1\% (\cref{tab:supp_ablation}).
Even without pretraining, \ours stays above every baseline in Table~1 of the main paper, including GPT-6 Astra with ICL (84.6\%).

\begin{table}[h]
  \centering
  \caption{\textbf{Pretraining ablation on SIMPLE.}
  Success rates (\%) averaged over the six tasks; $\Delta$ denotes the difference in Overall from \ours, in percentage points.}
  \label{tab:supp_ablation}
  \footnotesize
  \setlength{\tabcolsep}{3pt}
  \begin{tabular*}{\columnwidth}{@{\extracolsep{\fill}}lccccc@{}}
    \toprule
    \textbf{Variant} & \textbf{L0} & \textbf{L1} & \textbf{L2} & \textbf{Overall} & $\boldsymbol{\Delta}$ \\
    \midrule
    \ours                          & 98.7 & 97.7 & 93.8 & 96.7 & -- \\
    w/o pretraining                & 93.7 & 96.3 & 89.2 & 93.1 & $-$3.6 \\
    \bottomrule
  \end{tabular*}
\end{table}

\section{Prediction Quality}
\label{sec:supp_pred}

We evaluate the quality of the skeletal maps and relation code predicted by \ours.
Reference skeletal maps are rendered from recorded robot states, while reference relation code is obtained using our annotation pipeline.
The evaluation covers twelve task-specific checkpoints fine-tuned on six SIMPLE tasks and six real-world tasks, using 2,652 prediction windows from closed-loop simulation rollouts and real-world validation splits.
Each window corresponds to a control step at which the model predicts future skeletal maps and relation code.

\subsection{Metrics}
\label{sec:supp_predmetrics}

\noindent\textbf{Skeletal Maps.}
We report PCK@10px separately for the ego and back views.
On each $224\times224$ map, this metric measures the fraction of the 21 predicted keypoints that lie within 10 pixels of their reference positions.
Each keypoint is localized as the center of its corresponding colored disc in the generated map (\cref{sec:supp_kp}).

\noindent\textbf{Relation Code.}
Slot accuracy measures the fraction of the 60 predicted slots that exactly match their annotations.
To assess contact prediction separately from empty entries, we also report non-empty contact F1, excluding slots where both the prediction and annotation are \texttt{none}.
A predicted contact is correct only if both its object and interaction mode match the annotation.

\subsection{SIMPLE Benchmark}
\label{sec:supp_predsim}

We evaluate 144 prediction windows from 36 closed-loop rollouts of \ours, with six rollouts per task.
Reference skeletal maps are rendered from the recorded simulator states, and relation-code annotations are generated afterward using the same pipeline as the training data (\cref{sec:supp_annot}).

As shown in \cref{tab:supp_pred_sim}, PCK@10px averages 96.7\% for the ego view and 96.3\% for the back view, with all task--view combinations exceeding 91\%.
Relation-code slot accuracy averages 97.6\%, while non-empty contact F1 averages 90.1\%.
BendPick has the lowest back-view PCK (91.8\%) and contact F1 (83.9\%), indicating greater difficulty in predicting its body configuration and contacts.
Overall, the intermediate predictions remain accurate on states encountered during closed-loop execution.

\subsection{Real-World Tasks}
\label{sec:supp_predreal}

We evaluate each real-world checkpoint on the validation split of its corresponding task (\cref{tab:supp_pred_real}).
Skeletal-map predictions achieve average PCK@10px scores of 95.5\% and 95.0\% for the ego and back views, respectively, with a narrow range of 93.9--96.6\% across tasks and views.
Relation-code slot accuracy exceeds 97\% on every task and averages 98.5\%.
Non-empty contact F1 averages 93.9\%, with lower scores on Carry Box (88.2\%) and Wipe Table (90.5\%).
These results indicate consistently accurate body-pose predictions and structured interaction descriptions, while identifying contact prediction as a remaining source of error.

\begin{table}[h]
  \centering
  \caption{\textbf{Prediction quality on SIMPLE.}
  Results from 36 closed-loop rollouts with 144 prediction windows.
  We report skeletal-map PCK@10px (ego / back), relation-code slot accuracy, and non-empty contact F1, all in \%.}
  \label{tab:supp_pred_sim}
  \footnotesize
  \setlength{\tabcolsep}{3pt}
  \begin{tabular*}{\columnwidth}{@{\extracolsep{\fill}}lccc@{}}
    \toprule
    \textbf{Task} & \textbf{PCK@10px} & \textbf{Slot acc.} & \textbf{Contact F1} \\
    \midrule
    XMovePick     & 94.9 / 98.2 & 99.4 & 91.7 \\
    BendPick      & 96.9 / 91.8 & 96.7 & 83.9 \\
    Handover      & 96.1 / 99.2 & 96.9 & 86.5 \\
    Mobile P\&P   & 97.7 / 95.2 & 98.2 & 95.0 \\
    Grasp         & 98.3 / 99.3 & 97.2 & 95.7 \\
    XMoveBendPick & 96.2 / 94.2 & 96.9 & 87.7 \\
    \midrule
    Average       & 96.7 / 96.3 & 97.6 & 90.1 \\
    \bottomrule
  \end{tabular*}
\end{table}

\begin{table}[h]
  \centering
  \caption{\textbf{Prediction quality on real-world tasks.}
  Results on task-specific validation splits.
  We report skeletal-map PCK@10px (ego / back), relation-code slot accuracy, and non-empty contact F1, all in \%.}
  \label{tab:supp_pred_real}
  \footnotesize
  \setlength{\tabcolsep}{3pt}
  \begin{tabular*}{\columnwidth}{@{\extracolsep{\fill}}lccc@{}}
    \toprule
    \textbf{Task} & \textbf{PCK@10px} & \textbf{Slot acc.} & \textbf{Contact F1} \\
    \midrule
    Push Cart        & 95.8 / 94.8 & 99.1 & 95.0 \\
    Cabinet to Table & 94.7 / 95.0 & 98.6 & 94.8 \\
    Throw Trash      & 95.6 / 94.8 & 99.3 & 97.8 \\
    Wipe Table       & 96.6 / 95.8 & 97.4 & 90.5 \\
    Tidy Clothes     & 95.2 / 95.7 & 99.0 & 96.9 \\
    Carry Box        & 94.9 / 93.9 & 97.8 & 88.2 \\
    \midrule
    Average          & 95.5 / 95.0 & 98.5 & 93.9 \\
    \bottomrule
  \end{tabular*}
\end{table}

\section{Qualitative Results}
\label{sec:supp_qual}

We visualize the future RGB frames, multi-view skeletal maps, and relation code predicted by \ours, comparing them with recorded observations, state-rendered maps, and code annotations.

\subsection{Simulation}
\label{sec:supp_qualsim}

\cref{fig:supp_qual_sim} presents two decision steps from successful closed-loop rollouts on three SIMPLE tasks under L2 domain randomization.
For each step, we show the current head-camera image alongside the predicted RGB frame and two skeletal maps 0.32\,s (16 frames) into the future, together with their ground-truth counterparts.

\cref{fig:supp_code_sim} additionally compares the complete predicted relation code with its annotation at one selected step.
The annotations are generated after rollout collection using the procedure described in \cref{sec:supp_predsim}.
To visualize all three streams, we use the world expert's joint RGB and skeletal-map prediction configuration from training, with 20 denoising steps.
During policy execution, \ours instead uses the RGB-only pass described in \cref{sec:supp_train}.

\subsection{Real-World Tasks}
\label{sec:supp_qualreal}

\cref{fig:supp_qual_real} presents one decision step from a validation demonstration of each real-world task, following the same format as \cref{fig:supp_qual_sim}.
The predicted skeletal maps closely follow the recorded body configurations and torque-dependent bone colors.
For example, during Carry Box, the arm-bone colors reflect the joint torques associated with holding the box.

\cref{fig:supp_code_real} compares the complete predicted relation code with its annotation at two selected steps.
For Carry Box, the prediction matches the annotation, including the right knee's \texttt{\_next} entry, which anticipates support contact with the floor before the robot kneels.
For Wipe Table, the prediction differs from the annotation in two entries: it describes the cloth as resting on the table and being touched next, whereas the annotation indicates that the cloth remains held.
This example illustrates a remaining ambiguity in identifying contact states despite otherwise consistent relation predictions.
Further failure cases are analyzed in \cref{sec:supp_fail}.

\newcommand{\qimg}[1]{\raisebox{-0.5\height}{\includegraphics[width=0.122\textwidth]{figures/supp_qual/#1.jpg}}}
\newcommand{\qlabel}[1]{\raisebox{-0.5\height}{\rotatebox{90}{\parbox{0.122\textwidth}{\centering\textbf{#1}}}}}
\newlength{\qtile}\setlength{\qtile}{0.122\textwidth}
\newcommand{\qlabelII}[1]{\raisebox{-1.5\qtile}[0pt][0pt]{\rotatebox{90}{\parbox{2\qtile}{\centering\textbf{#1}}}}}
\newcommand{\qhead}[1]{\textbf{#1}}
\newcommand{\qcode}[1]{\parbox[c]{0.36\textwidth}{\ttfamily\fontsize{7}{8.2}\selectfont\raggedright #1}}
\begin{figure*}[t]
  \centering
  \scriptsize
  \setlength{\tabcolsep}{0.8pt}
  \renewcommand{\arraystretch}{1.0}
  \begin{tabular}{@{}c@{\hspace{3pt}}ccccccc@{}}
    & \qhead{Input} & \qhead{RGB, pred.} & \qhead{RGB, GT} & \qhead{Ego, pred.} & \qhead{Ego, GT} & \qhead{Back, pred.} & \qhead{Back, GT} \\
    \qlabelII{BendPick} & \qimg{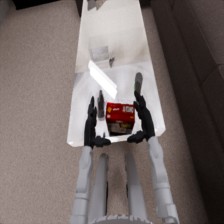} & \qimg{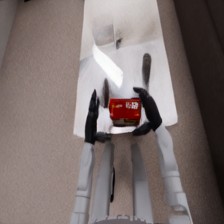} & \qimg{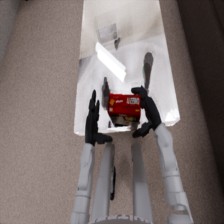} & \qimg{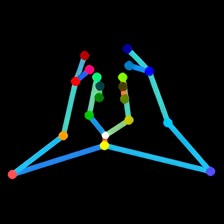} & \qimg{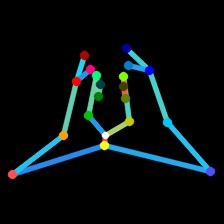} & \qimg{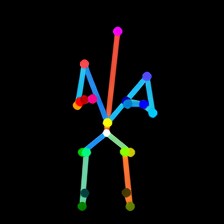} & \qimg{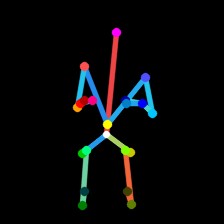} \\[1pt]
     & \qimg{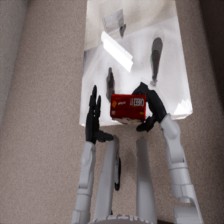} & \qimg{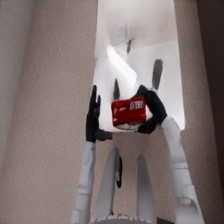} & \qimg{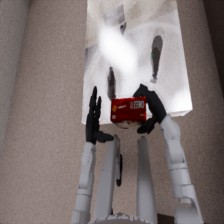} & \qimg{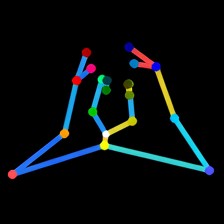} & \qimg{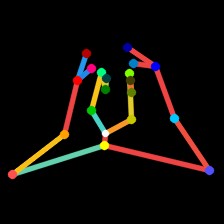} & \qimg{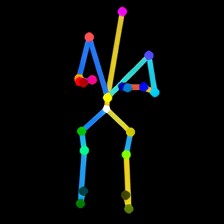} & \qimg{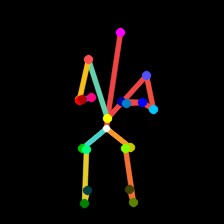} \\[1pt]
    \qlabelII{Mobile P\&P} & \qimg{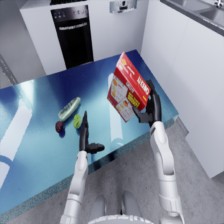} & \qimg{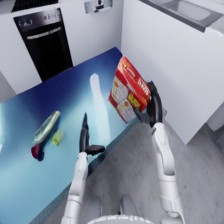} & \qimg{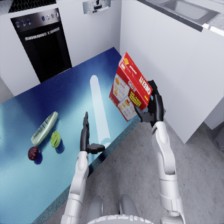} & \qimg{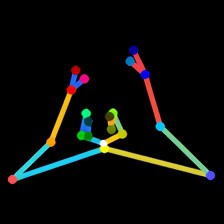} & \qimg{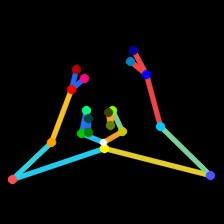} & \qimg{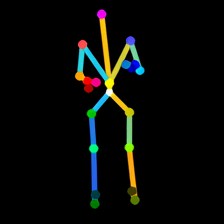} & \qimg{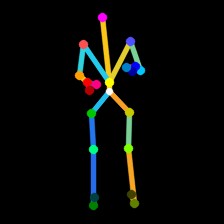} \\[1pt]
     & \qimg{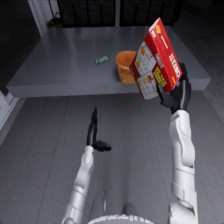} & \qimg{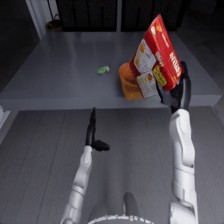} & \qimg{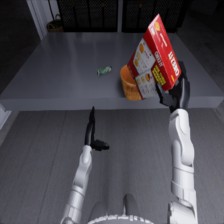} & \qimg{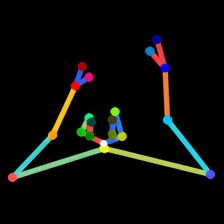} & \qimg{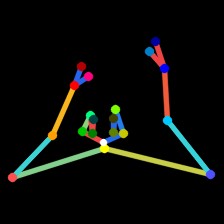} & \qimg{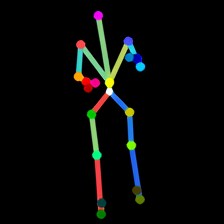} & \qimg{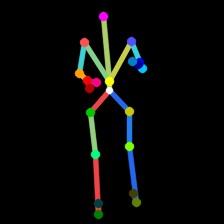} \\[1pt]
    \qlabelII{XMoveBendPick} & \qimg{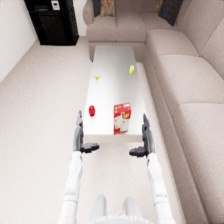} & \qimg{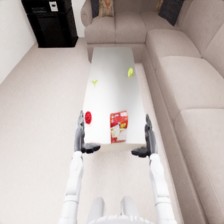} & \qimg{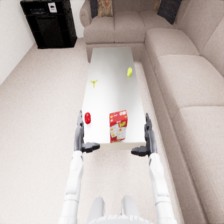} & \qimg{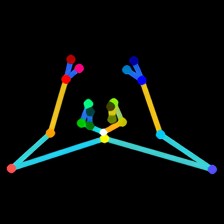} & \qimg{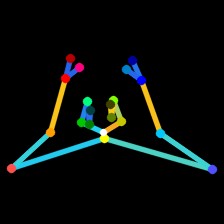} & \qimg{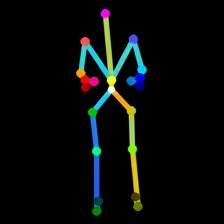} & \qimg{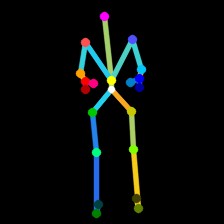} \\[1pt]
     & \qimg{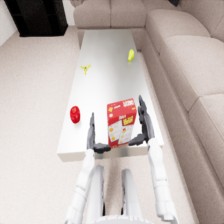} & \qimg{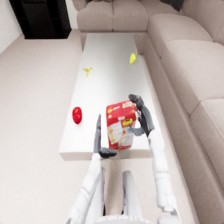} & \qimg{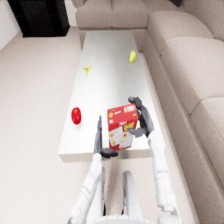} & \qimg{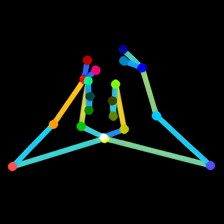} & \qimg{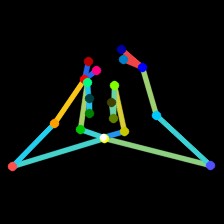} & \qimg{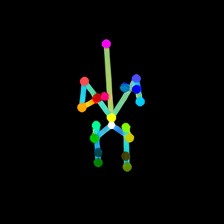} & \qimg{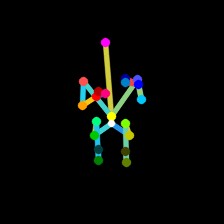} \\[1pt]
  \end{tabular}
  \caption{\textbf{Predictions on SIMPLE}, two decision steps per task from successful closed-loop L2 rollouts. Predicted frames and maps are 0.32\,s ahead of the input. GT denotes the ground truth: the recorded RGB frame and the skeletal maps rendered from the recorded robot state.}
  \label{fig:supp_qual_sim}
\end{figure*}

\definecolor{exok}{HTML}{26936B}\definecolor{exdiff}{HTML}{C0392B}
\newcommand{\exhead}[2]{\makebox[0.94\textwidth]{\textbf{#1}\hfill#2}}
\newcommand{\exok}[1]{\colorbox{exok!12}{\scriptsize\textcolor{exok}{#1}}}
\newcommand{\exdiff}[1]{\colorbox{exdiff!10}{\scriptsize\textcolor{exdiff}{#1}}}
\newcommand{\exnone}[1]{\colorbox{codegray!15}{\scriptsize\textcolor{codegray!60!black}{#1}}}
\newcommand{\eximg}[2]{\begin{tabular}[t]{@{}c@{}}\includegraphics[width=0.16\textwidth]{figures/supp_qual/#1.jpg}\\[-1pt]\scriptsize #2\end{tabular}}
\newcommand{\excode}[2]{{\setlength{\fboxsep}{5pt}\colorbox{codegray!9}{\begin{minipage}[t]{0.44\textwidth}\small\textbf{#1}\\[3pt]\codefont #2\end{minipage}}}}

\begin{figure*}[t]
  \centering
  \exhead{(a) Mobile P\&P: carrying the box while walking}{\exok{Prediction matches the annotation}}\\[2pt]
  \begin{tabular}{@{}cccc@{}}\eximg{sim/mobile_pick_place_192_in}{Input} & \eximg{sim/mobile_pick_place_192_prgb}{RGB, +0.32\,s} & \eximg{sim/mobile_pick_place_192_pego}{Ego map, +0.32\,s} & \eximg{sim/mobile_pick_place_192_pback}{Back map, +0.32\,s}\end{tabular}\\[3pt]
  \begin{tabular}{@{}l@{\hspace{8pt}}l@{}}\excode{Annotated relation code}{\textcolor{codegray}{\# current $\rightarrow$ next}\\def lower\_body():\\\hspace*{2.2ex}posture = walk $\rightarrow$ walk\\\hspace*{2.2ex}pelvis = touch(none, none) $\rightarrow$ touch(none, none)\\\hspace*{2.2ex}l\_knee = touch(none, none) $\rightarrow$ touch(none, none)\\\hspace*{2.2ex}r\_knee = touch(none, none) $\rightarrow$ touch(none, none)\\\hspace*{2.2ex}l\_foot = touch(floor, support) $\rightarrow$ touch(floor, support)\\\hspace*{2.2ex}r\_foot = touch(floor, support) $\rightarrow$ touch(floor, support)\\def upper\_body():\\\hspace*{2.2ex}torso = touch(none, none) $\rightarrow$ touch(none, none)\\\hspace*{2.2ex}head = touch(none, none) $\rightarrow$ touch(none, none)\\\hspace*{2.2ex}l\_shoulder = touch(none, none) $\rightarrow$ touch(none, none)\\\hspace*{2.2ex}r\_shoulder = touch(none, none) $\rightarrow$ touch(none, none)\\\hspace*{2.2ex}l\_elbow = touch(none, none) $\rightarrow$ touch(none, none)\\\hspace*{2.2ex}r\_elbow = touch(none, none) $\rightarrow$ touch(none, none)\\\hspace*{2.2ex}l\_hand = touch(none, none) $\rightarrow$ touch(none, none)\\\hspace*{2.2ex}r\_hand = touch(box, grasp) $\rightarrow$ touch(box, grasp)\\scene: box held none; none none none} & \excode{Predicted relation code}{\textcolor{codegray}{\# current $\rightarrow$ next}\\def lower\_body():\\\hspace*{2.2ex}posture = walk $\rightarrow$ walk\\\hspace*{2.2ex}pelvis = touch(none, none) $\rightarrow$ touch(none, none)\\\hspace*{2.2ex}l\_knee = touch(none, none) $\rightarrow$ touch(none, none)\\\hspace*{2.2ex}r\_knee = touch(none, none) $\rightarrow$ touch(none, none)\\\hspace*{2.2ex}l\_foot = touch(floor, support) $\rightarrow$ touch(floor, support)\\\hspace*{2.2ex}r\_foot = touch(floor, support) $\rightarrow$ touch(floor, support)\\def upper\_body():\\\hspace*{2.2ex}torso = touch(none, none) $\rightarrow$ touch(none, none)\\\hspace*{2.2ex}head = touch(none, none) $\rightarrow$ touch(none, none)\\\hspace*{2.2ex}l\_shoulder = touch(none, none) $\rightarrow$ touch(none, none)\\\hspace*{2.2ex}r\_shoulder = touch(none, none) $\rightarrow$ touch(none, none)\\\hspace*{2.2ex}l\_elbow = touch(none, none) $\rightarrow$ touch(none, none)\\\hspace*{2.2ex}r\_elbow = touch(none, none) $\rightarrow$ touch(none, none)\\\hspace*{2.2ex}l\_hand = touch(none, none) $\rightarrow$ touch(none, none)\\\hspace*{2.2ex}r\_hand = touch(box, grasp) $\rightarrow$ touch(box, grasp)\\scene: box held none; none none none}\end{tabular}
  \caption{\textbf{Predicted and annotated relation code on SIMPLE.} One decision step of the closed-loop Mobile P\&P rollout of \cref{fig:supp_qual_sim}: the input head image, the RGB frame and skeletal maps predicted 0.32\,s ahead, and the full relation code annotated and predicted at that step.}
  \label{fig:supp_code_sim}
\end{figure*}

\begin{figure*}[t]
  \centering
  \scriptsize
  \setlength{\tabcolsep}{0.8pt}
  \renewcommand{\arraystretch}{1.0}
  \begin{tabular}{@{}c@{\hspace{3pt}}ccccccc@{}}
    & \qhead{Input} & \qhead{RGB, pred.} & \qhead{RGB, GT} & \qhead{Ego, pred.} & \qhead{Ego, GT} & \qhead{Back, pred.} & \qhead{Back, GT} \\
    \qlabel{Cabinet\\to Table} & \qimg{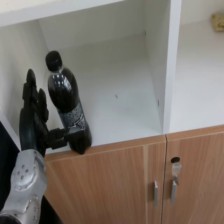} & \qimg{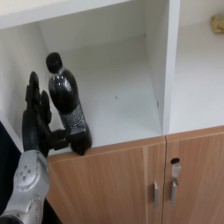} & \qimg{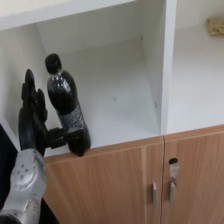} & \qimg{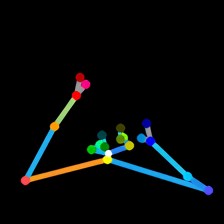} & \qimg{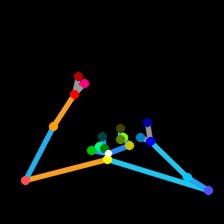} & \qimg{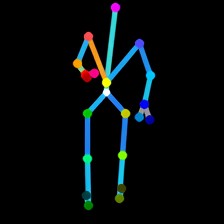} & \qimg{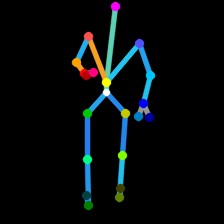} \\[1pt]
    \qlabel{Push Cart} & \qimg{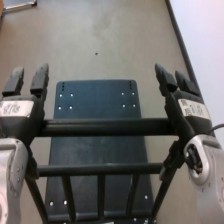} & \qimg{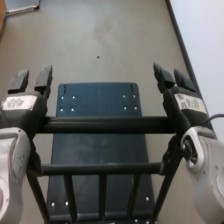} & \qimg{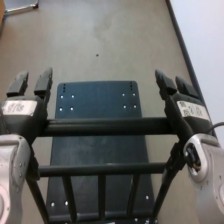} & \qimg{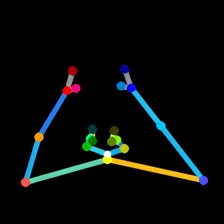} & \qimg{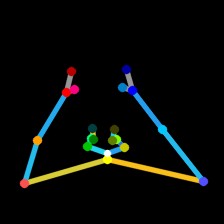} & \qimg{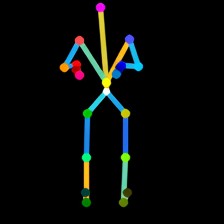} & \qimg{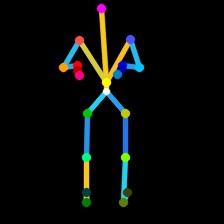} \\[1pt]
    \qlabel{Wipe Table} & \qimg{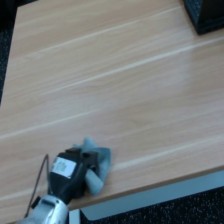} & \qimg{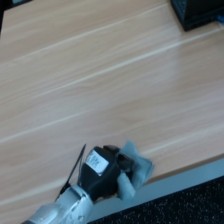} & \qimg{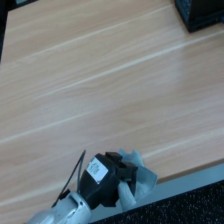} & \qimg{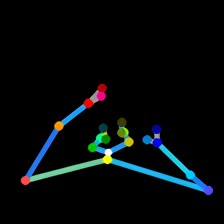} & \qimg{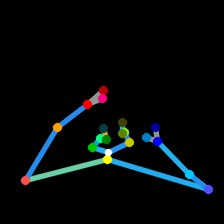} & \qimg{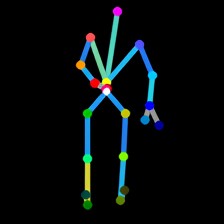} & \qimg{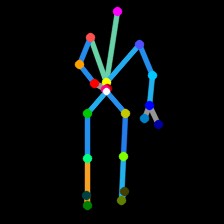} \\[1pt]
    \qlabel{Throw Trash} & \qimg{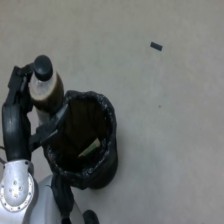} & \qimg{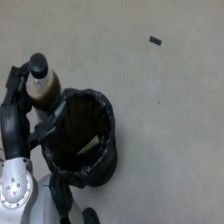} & \qimg{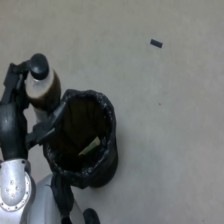} & \qimg{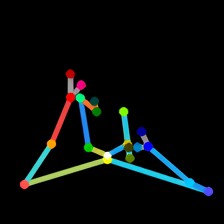} & \qimg{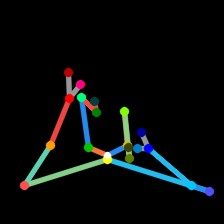} & \qimg{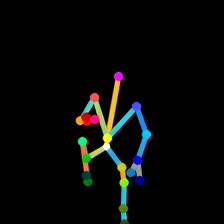} & \qimg{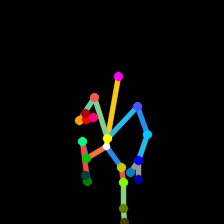} \\[1pt]
    \qlabel{Tidy Clothes} & \qimg{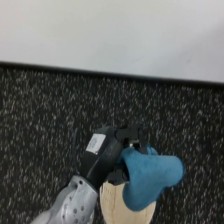} & \qimg{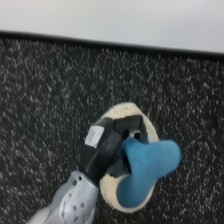} & \qimg{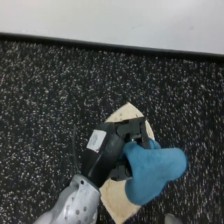} & \qimg{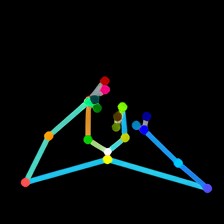} & \qimg{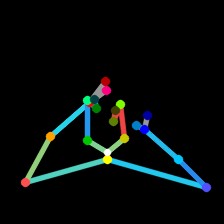} & \qimg{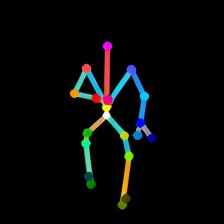} & \qimg{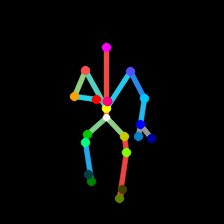} \\[1pt]
    \qlabel{Carry Box} & \qimg{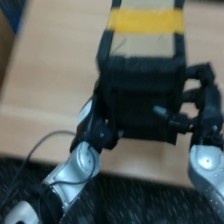} & \qimg{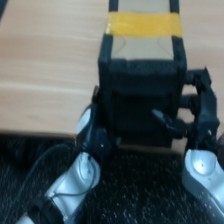} & \qimg{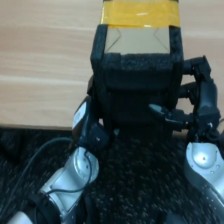} & \qimg{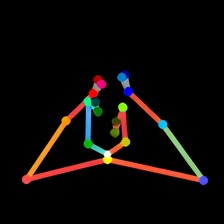} & \qimg{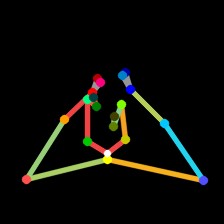} & \qimg{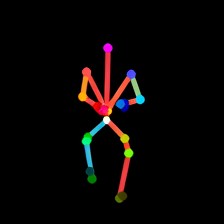} & \qimg{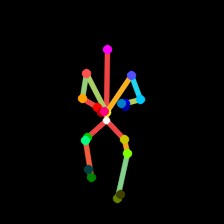} \\[1pt]
  \end{tabular}
  \caption{\textbf{Predictions on the real-world tasks}, one decision step from a validation demonstration of each task. Predicted frames and maps are 0.32\,s ahead of the input. GT denotes the ground truth: the recorded RGB frame and the skeletal maps rendered from the recorded robot state.}
  \label{fig:supp_qual_real}
\end{figure*}

\begin{figure*}[t]
  \centering
  \exhead{(a) Carry Box: lowering the box toward the low table}{\exok{Prediction matches the annotation}}\\[2pt]
  \begin{tabular}{@{}cccc@{}}\eximg{real/carry_box_950_in}{Input} & \eximg{real/carry_box_950_prgb}{RGB, +0.32\,s} & \eximg{real/carry_box_950_pego}{Ego map, +0.32\,s} & \eximg{real/carry_box_950_pback}{Back map, +0.32\,s}\end{tabular}\\[3pt]
  \begin{tabular}{@{}l@{\hspace{8pt}}l@{}}\excode{Annotated relation code}{\textcolor{codegray}{\# current $\rightarrow$ next}\\def lower\_body():\\\textcolor{kfC!80!black}{\hspace*{2.2ex}posture = squat $\rightarrow$ kneeling}\\\hspace*{2.2ex}pelvis = touch(none, none) $\rightarrow$ touch(none, none)\\\hspace*{2.2ex}l\_knee = touch(none, none) $\rightarrow$ touch(none, none)\\\textcolor{kfC!80!black}{\hspace*{2.2ex}r\_knee = touch(none, none) $\rightarrow$ touch(floor, support)}\\\hspace*{2.2ex}l\_foot = touch(floor, support) $\rightarrow$ touch(floor, support)\\\hspace*{2.2ex}r\_foot = touch(floor, support) $\rightarrow$ touch(floor, support)\\def upper\_body():\\\hspace*{2.2ex}torso = touch(none, none) $\rightarrow$ touch(none, none)\\\hspace*{2.2ex}head = touch(none, none) $\rightarrow$ touch(none, none)\\\hspace*{2.2ex}l\_shoulder = touch(none, none) $\rightarrow$ touch(none, none)\\\hspace*{2.2ex}r\_shoulder = touch(none, none) $\rightarrow$ touch(none, none)\\\hspace*{2.2ex}l\_elbow = touch(none, none) $\rightarrow$ touch(none, none)\\\hspace*{2.2ex}r\_elbow = touch(none, none) $\rightarrow$ touch(none, none)\\\hspace*{2.2ex}l\_hand = touch(box, grasp) $\rightarrow$ touch(box, grasp)\\\hspace*{2.2ex}r\_hand = touch(box, grasp) $\rightarrow$ touch(box, grasp)\\scene: box held none; none none none} & \excode{Predicted relation code}{\textcolor{codegray}{\# current $\rightarrow$ next}\\def lower\_body():\\\textcolor{kfC!80!black}{\hspace*{2.2ex}posture = squat $\rightarrow$ kneeling}\\\hspace*{2.2ex}pelvis = touch(none, none) $\rightarrow$ touch(none, none)\\\hspace*{2.2ex}l\_knee = touch(none, none) $\rightarrow$ touch(none, none)\\\textcolor{kfC!80!black}{\hspace*{2.2ex}r\_knee = touch(none, none) $\rightarrow$ touch(floor, support)}\\\hspace*{2.2ex}l\_foot = touch(floor, support) $\rightarrow$ touch(floor, support)\\\hspace*{2.2ex}r\_foot = touch(floor, support) $\rightarrow$ touch(floor, support)\\def upper\_body():\\\hspace*{2.2ex}torso = touch(none, none) $\rightarrow$ touch(none, none)\\\hspace*{2.2ex}head = touch(none, none) $\rightarrow$ touch(none, none)\\\hspace*{2.2ex}l\_shoulder = touch(none, none) $\rightarrow$ touch(none, none)\\\hspace*{2.2ex}r\_shoulder = touch(none, none) $\rightarrow$ touch(none, none)\\\hspace*{2.2ex}l\_elbow = touch(none, none) $\rightarrow$ touch(none, none)\\\hspace*{2.2ex}r\_elbow = touch(none, none) $\rightarrow$ touch(none, none)\\\hspace*{2.2ex}l\_hand = touch(box, grasp) $\rightarrow$ touch(box, grasp)\\\hspace*{2.2ex}r\_hand = touch(box, grasp) $\rightarrow$ touch(box, grasp)\\scene: box held none; none none none}\end{tabular}
  \\[10pt]
  \exhead{(b) Wipe Table: wiping the table}{\exdiff{Prediction differs from the annotation in \texttt{l\_hand\_next} and the scene relation}}\\[2pt]
  \begin{tabular}{@{}cccc@{}}\eximg{real/wipe_table_325_in}{Input} & \eximg{real/wipe_table_325_prgb}{RGB, +0.32\,s} & \eximg{real/wipe_table_325_pego}{Ego map, +0.32\,s} & \eximg{real/wipe_table_325_pback}{Back map, +0.32\,s}\end{tabular}\\[3pt]
  \begin{tabular}{@{}l@{\hspace{8pt}}l@{}}\excode{Annotated relation code}{\textcolor{codegray}{\# current $\rightarrow$ next}\\def lower\_body():\\\hspace*{2.2ex}posture = stand $\rightarrow$ stand\\\hspace*{2.2ex}pelvis = touch(none, none) $\rightarrow$ touch(none, none)\\\hspace*{2.2ex}l\_knee = touch(none, none) $\rightarrow$ touch(none, none)\\\hspace*{2.2ex}r\_knee = touch(none, none) $\rightarrow$ touch(none, none)\\\hspace*{2.2ex}l\_foot = touch(floor, support) $\rightarrow$ touch(floor, support)\\\hspace*{2.2ex}r\_foot = touch(floor, support) $\rightarrow$ touch(floor, support)\\def upper\_body():\\\hspace*{2.2ex}torso = touch(none, none) $\rightarrow$ touch(none, none)\\\hspace*{2.2ex}head = touch(none, none) $\rightarrow$ touch(none, none)\\\hspace*{2.2ex}l\_shoulder = touch(none, none) $\rightarrow$ touch(none, none)\\\hspace*{2.2ex}r\_shoulder = touch(none, none) $\rightarrow$ touch(none, none)\\\hspace*{2.2ex}l\_elbow = touch(none, none) $\rightarrow$ touch(none, none)\\\hspace*{2.2ex}r\_elbow = touch(none, none) $\rightarrow$ touch(none, none)\\\hspace*{2.2ex}l\_hand = touch(cloth, grasp) $\rightarrow$ touch(cloth, grasp)\\\hspace*{2.2ex}r\_hand = touch(none, none) $\rightarrow$ touch(none, none)\\scene: cloth held none; none none none} & \excode{Predicted relation code}{\textcolor{codegray}{\# current $\rightarrow$ next}\\def lower\_body():\\\hspace*{2.2ex}posture = stand $\rightarrow$ stand\\\hspace*{2.2ex}pelvis = touch(none, none) $\rightarrow$ touch(none, none)\\\hspace*{2.2ex}l\_knee = touch(none, none) $\rightarrow$ touch(none, none)\\\hspace*{2.2ex}r\_knee = touch(none, none) $\rightarrow$ touch(none, none)\\\hspace*{2.2ex}l\_foot = touch(floor, support) $\rightarrow$ touch(floor, support)\\\hspace*{2.2ex}r\_foot = touch(floor, support) $\rightarrow$ touch(floor, support)\\def upper\_body():\\\hspace*{2.2ex}torso = touch(none, none) $\rightarrow$ touch(none, none)\\\hspace*{2.2ex}head = touch(none, none) $\rightarrow$ touch(none, none)\\\hspace*{2.2ex}l\_shoulder = touch(none, none) $\rightarrow$ touch(none, none)\\\hspace*{2.2ex}r\_shoulder = touch(none, none) $\rightarrow$ touch(none, none)\\\hspace*{2.2ex}l\_elbow = touch(none, none) $\rightarrow$ touch(none, none)\\\hspace*{2.2ex}r\_elbow = touch(none, none) $\rightarrow$ touch(none, none)\\\textcolor{kfC!80!black}{\hspace*{2.2ex}l\_hand = touch(cloth, grasp) $\rightarrow$ touch(cloth, touch)}\\\hspace*{2.2ex}r\_hand = touch(none, none) $\rightarrow$ touch(none, none)\\scene: cloth on table; none none none}\end{tabular}
  \caption{\textbf{Predicted and annotated relation code on the real robot.} Two decision steps of \cref{fig:supp_qual_real}: the input head image, the RGB frame and skeletal maps predicted 0.32\,s ahead, and the full relation code annotated and predicted at that step. Lines whose next state differs from the current state are shown in orange; the label above each step compares the prediction with the annotation.}
  \label{fig:supp_code_real}
\end{figure*}

\section{More Analysis of Related Humanoid WAMs}
\label{sec:supp_wam}
The Related Work section in the main paper provides an overview of recent humanoid WAMs.
Here, we examine the three most closely related methods in greater detail to clarify the conceptual differences and novelty of \ours: MotionWAM~\cite{zheng2026motionwam} and two methods named WholeBodyWAM~\cite{li2026wholebodywam,zhang2026wholebodywam}, distinguished below by their first authors.
Our discussion focuses on how these methods represent and predict the robot's body, and how they model its interactions with the environment.
These comparisons clarify the motivation for jointly predicting body motion and actuation, and for explicitly representing body--environment relations to guide action generation.
Since code and model weights are unavailable for these methods at the time of writing, our analysis follows their published papers.

\noindent\textbf{MotionWAM \cite{zheng2026motionwam}.}
MotionWAM connects visual world modeling to whole-body control through a learned motion representation.
Its video diffusion transformer, initialized from Cosmos-Predict2.5-2B, extracts predictive scene features in a single forward pass without denoising future frames.
A motion transformer combines these features with proprioceptive state to produce a SONIC motion token and continuous gripper commands.
Body motion is thus represented through a compact control latent, while body--environment relationships remain implicit and joint actuation is not explicitly predicted.

\noindent\textbf{WholeBodyWAM (Li \etal) \cite{li2026wholebodywam}.}
This method extends joint video--action prediction through a unified interface to whole-body controllers.
Initialized from DreamZero-14B~\cite{ye2026world}, it predicts future video, arm and finger joint targets, and a 56-dimensional command compatible with SONIC, AMO, and the GEAR whole-body controller.
Proprioceptive tokens provide body-state information, while downstream controllers handle low-level balance, gait, and contact execution.
Its SIMPLE evaluation uses SONIC after post-training on 15K whole-body demonstrations collected in SIMPLE.
Our evaluation uses the official controllers and only the 100 official demonstrations per task; these differences in controllers and training data preclude a direct numerical comparison.

\noindent\textbf{WholeBodyWAM (Zhang \etal) \cite{zhang2026wholebodywam}.}
This method explicitly incorporates future body-motion prediction through a dedicated motion expert.
A Wan2.2-TI2V-5B video expert, a motion expert, and an action expert exchange features through mixture-of-transformers attention.
Body motion is represented by local rotations of 21 joints, excluding root translation and body shape.
Future motion is predicted during inference, while future video is used as a training target.
The policy generates 34-dimensional commands, with lower-body execution handled by an RL-based whole-body controller.
The \emph{scalar pose \& torque} ablation in Table~3 of the main paper examines a related vector-based pose representation; it is not a reproduction of this method.

\noindent\textbf{Our Design: Joint Prediction of Scene, Body Motion, and Actuation.}
These methods incorporate body information through proprioceptive inputs, motion latents, or explicit joint-motion prediction.
\ours~extends this modeling scope to jointly predict body motion and actuation alongside the scene.
Two-view skeletal maps represent whole-body configuration, with bone colors encoding joint-torque magnitudes.
Their spatial, video-compatible structure allows scene evolution, body movement, and actuation cues to be learned together within the world expert.
The distinction therefore concerns both what the world model predicts and how body information is represented.

\noindent\textbf{Our Design: Explicit Body--Environment Relations.}
Predicting body motion does not itself specify which body parts interact with which environmental entities, or how those interactions change.
\ours~introduces a coding expert that uses body dynamics and environmental context to produce structured relation code describing posture, body contacts, scene relations, and their anticipated changes.
This makes interaction structure an explicit prediction target and a source of conditioning for action generation.
Together, the world and coding experts connect predictions of the robot's motion and actuation with an explicit account of its interactions, providing complementary information for whole-body control.

\end{document}